\documentclass[10pt,twocolumn,letterpaper]{article}

\usepackage[pagenumbers]{cvpr} 

\usepackage{bm}

\usepackage{stfloats}
\usepackage{placeins}
\usepackage{tabularray}

\makeatletter
\newcommand{\cvprLongTableCaption}[1]{%
  \begingroup
  \normalfont\normalsize
  \captionsetup{type*=table,position=top}%
  \caption@makecaption{\fnum@table}{#1}%
  \endgroup
}
\makeatother
\DefTblrTemplate{caption}{cvpr}{%
  \cvprLongTableCaption{\InsertTblrText{caption}}%
}
\DefTblrTemplate{capcont}{cvpr}{%
  \cvprLongTableCaption{%
    \InsertTblrText{caption}%
    \UseTblrTemplate{conthead-pre}{default}%
    \UseTblrTemplate{conthead-text}{default}}%
}
\SetTblrTemplate{caption}{cvpr}
\SetTblrTemplate{capcont}{cvpr}
\SetTblrOuter[longtblr]{headsep=0pt}

\usepackage{xeCJK}
\usepackage{fontspec}
\definecolor{cvprblue}{rgb}{0.21,0.49,0.74}
\usepackage[breaklinks,colorlinks,allcolors=cvprblue]{hyperref}

\def\confName{CVPR}
\def\confYear{2027}

\title{EMBER: Benchmarking EEG-to-Multimodal Retrieval and Reconstruction}

\author{
\textbf{Yingfan Wu\(^{1*}\), Zijie Yuan\(^{1,2*}\), Zhihong Jiang\(^{1}\), Jiaxin Qi\(^{3}\), Fuli Feng\(^{1}\), Xinting Hu\(^{1}\)}\\
\(^{1}\)University of Science and Technology of China\\
\(^{2}\)University of Electronic Science and Technology of China\\
\(^{3}\)Computer Network Information Center, Chinese Academy of Sciences\\
\(^{*}\)Equal contribution.
}

\begin{document}
\crefname{table}{Supplementary Table}{Supplementary Tables}
\maketitle
\begin{abstract}
EEG-to-multimodal decoding aims to retrieve or reconstruct images, videos, and text from electroencephalography (EEG) signals. However, the transferability of pretrained EEG representations to these tasks remains unclear, while inconsistent evaluation protocols and strong generative priors complicate comparisons. We introduce EMBER, a unified benchmark covering six retrieval and reconstruction tasks across image, video, and text over 11 datasets and 468 hours of EEG recordings. EMBER evaluates 16 task-specific architectures and three EEG foundation models under standardized task splits and shared evaluation protocols. Retrieval uses a common alignment and ranking framework. Reconstruction pairs \emph{original} system evaluations with \emph{unified} pipelines that compare EEG encoders using a shared linear adapter and frozen generators, complemented by Gaussian-noise and input-independent \emph{dummy} controls. Together, EMBER provides a standardized framework for characterizing pretrained and task-specific EEG representations across multimodal decoding tasks. Code is available at \url{https://github.com/nimingwu/EMBER}.
\end{abstract}    
\section{Introduction}

\begin{figure}[t]
    \centering
    \includegraphics[width=\linewidth]{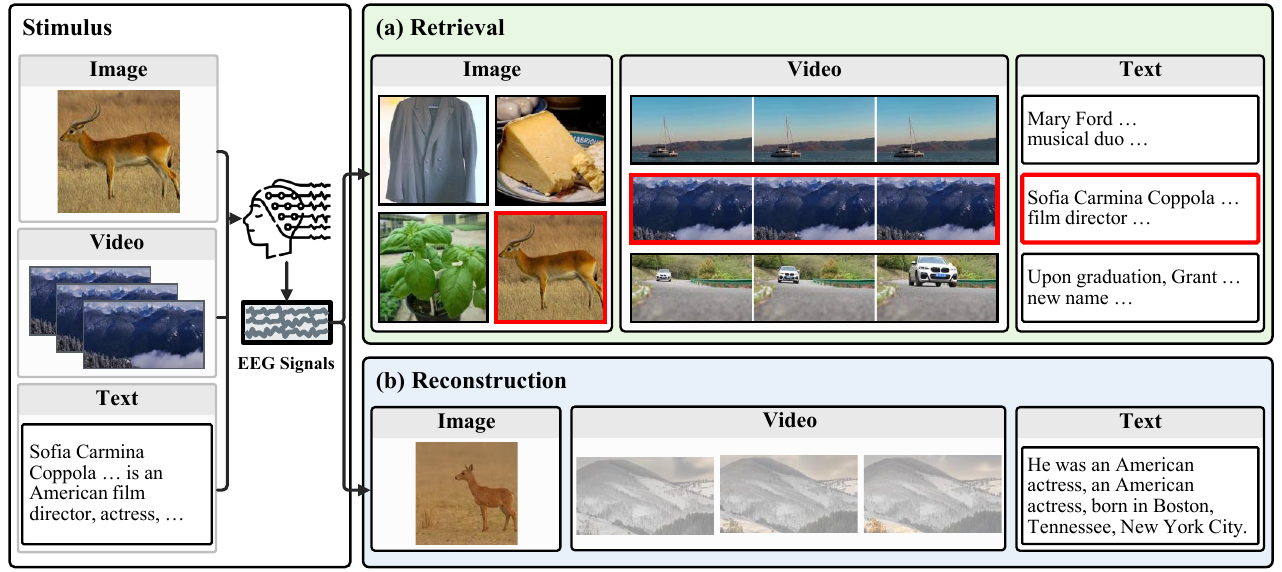}
    \caption{\textbf{Overview of the six representative EEG-to-multimodal tasks.} Given an EEG response, retrieval selects the matched stimulus from a candidate gallery and reconstruction recovers the target content across image, video, and text.}
    \label{fig:teaser_tasks}
\end{figure}

Brain-signal decoding aims to recover perceptual and semantic information from neural activity and translate it into interpretable outputs~\citep{Tang2023Semantic,Benchetrit2024BrainDecoding,ATM,GLIM}.
As an accessible and non-invasive recording modality, electroencephalography (EEG) has long been used for brain-computer communication and control~\citep{wolpaw2002,farwell1988}.
With recent advances in deep learning, EEG-to-multimodal decoding has emerged to link EEG signals with multimodal stimuli, either by retrieving the matched candidate or by reconstructing its content~\citep{NICE,EEG2Video,EEG2TEXT}.
Decoding such visual and semantic information helps reveal how multimodal content is represented in the brain~\citep{NICE,ETER} and supports the long-term goal of content-level assistive communication.
In this work, we focus on six representative tasks formed by retrieval and reconstruction across the three common modalities of image, video, and text, as illustrated in Figure~\ref{fig:teaser_tasks}.

\begin{figure}[t]
    \centering
    \includegraphics[width=\linewidth]{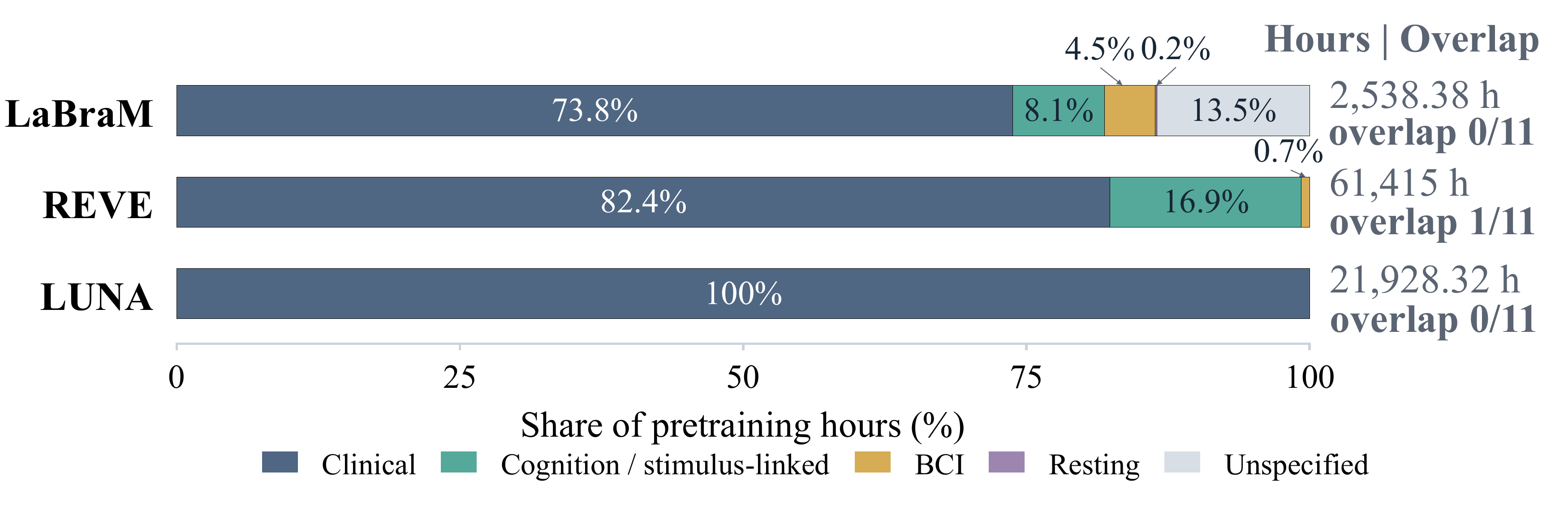}
    \caption{\textbf{Pretraining data composition.} Pretraining hours of LaBraM~\citep{LaBraM}, REVE~\citep{REVE}, and LUNA~\citep{LUNA} across clinical, cognition/stimulus-linked, BCI, resting-state, and unspecified recordings, reported with total hours and the number of matched sources among our 11 EMBER datasets.}
    \label{fig:pretrain_composition}
\end{figure}

To tackle these EEG-to-multimodal tasks, existing studies generally follow two modeling paradigms.
Task-specific models are trained from scratch on individual datasets for a single retrieval~\citep{NICE,ye2022see,ETER} or reconstruction task~\citep{ATM,EEG2Video,GLIM}, learning EEG representations tailored to a specific task objective and target modality.
In contrast, EEG foundation models such as LaBraM~\citep{LaBraM}, REVE~\citep{REVE}, and LUNA~\citep{LUNA} learn general EEG representations through large-scale self-supervised pretraining and adapt them to downstream tasks across modalities.
However, the effectiveness of these pretrained representations for multimodal decoding remains unclear.
As shown in Figure~\ref{fig:pretrain_composition}, the pretraining corpora consist largely of clinical recordings, which capture pathological or physiological brain states rather than stimulus-evoked visual and semantic responses. The data also differ from multimodal EEG datasets in populations, acquisition setups, and experimental paradigms~\citep{shi2026eegregistry,REVE}.
A recent study~\citep{NeuralBench} only shows that stimulus decoding remains challenging for pretrained models on retrieval tasks.
Since global candidate matching in retrieval and fine-grained content recovery in reconstruction place different demands on EEG representations, comparing where pretrained foundation models succeed or fall short relative to task-specific models requires evaluating both tasks.

However, existing reconstruction studies do not support such a direct comparison.
As these methods couple different EEG encoders with method-specific adapters, pretrained generators, and training procedures~\citep{ATM,AVDE,EEG2Video,GLIM}, differences in reported scores cannot be attributed to the EEG encoders alone.
Moreover, these pretrained generators carry strong content priors and can produce plausible images, videos, or sentences with weak dependence on the EEG input~\citep{jo2025evaluating}.
Therefore, assessing the contribution of EEG representations in reconstruction requires comparing complete systems against encoders placed in a shared downstream pipeline, while verifying whether EEG-conditioned outputs genuinely improve over noisy inputs and input-independent baselines.

\begin{figure*}[t]
    \centering
    \includegraphics[
        width=\linewidth,
         keepaspectratio
    ]{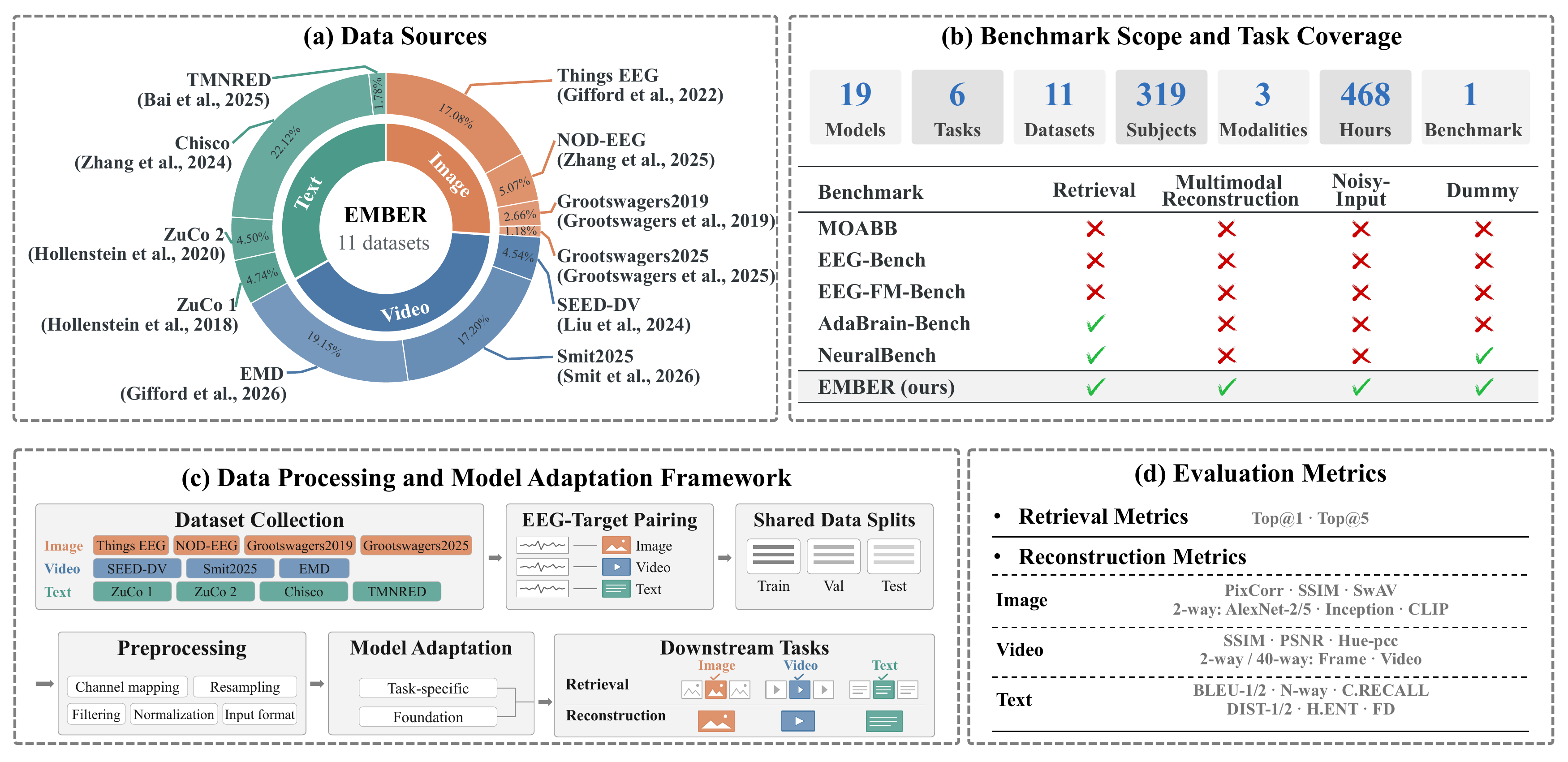}
    \caption{\textbf{Overview of EMBER.} Our benchmark integrates 11 EEG datasets paired with image, video, and text stimuli under consistent processing and evaluation protocols for cross-modal retrieval and reconstruction.}
    \label{fig:overview_intro}
\end{figure*}

To this end, we propose \textbf{EMBER}, an \textbf{E}EG-to-\textbf{M}ultimodal \textbf{B}enchmark for \textbf{E}valuating \textbf{R}etrieval and \textbf{R}econstruction, as overviewed in Figure~\ref{fig:overview_intro}.
EMBER evaluates EEG foundation models and task-specific models on retrieval and reconstruction across image, video, and text under standardized task splits shared by all evaluated models and common evaluation protocols.
For reconstruction, we pair two evaluation settings: the \emph{original} setting evaluates each method as a complete system with its native design, whereas the \emph{unified} setting connects different EEG encoders to a shared adapter and frozen generator within each modality.
To verify whether model outputs genuinely rely on EEG signals, we further compare each model under clean and noisy EEG inputs and against a fixed \emph{dummy} reference derived solely from training targets.

Overall, EMBER integrates 11 existing datasets totaling 468 hours of EEG recordings from 319 subjects, on which we benchmark 3 EEG foundation models and 16 task-specific architectures.
Our study yields three takeaways for the community.
First, for model selection and pretraining, current EEG foundation models transfer well to retrieval but do not consistently outperform task-specific encoders in reconstruction, indicating that unimodal pretraining on largely clinical EEG is insufficient for fine-grained content recovery.
Second, for method design and attribution, comparing the \emph{original} and \emph{unified} settings shows that reconstruction performance depends heavily on the overall reconstruction pipeline including encoder-adapter compatibility, rather than on EEG encoder choice alone.
Third, for evaluation reliability, several datasets and common reconstruction metrics show minimal separation from noisy inputs or fail to surpass the \emph{dummy} reference, underscoring the need to report noise and input-independent controls to verify genuine EEG-driven decoding beyond generator priors.

\section{Related Work}
\paragraph{EEG representation learning.}
EEG representation learning spans handcrafted spectral features, spatial filters, and covariance-based representations~\citep{pfurtscheller1999,ramoser2000,barachant2012}, neural networks trained for specific downstream tasks, and models pretrained on large-scale EEG corpora. Task-specific models learn spatio-temporal patterns from labeled EEG using convolutional architectures or convolution-attention hybrids and are commonly applied to tasks such as motor imagery and event-related potential decoding~\citep{Deep4Net,EEGNet,EEGConformer}. To obtain transferable representations, some pretrained methods predict masked latent features or discrete neural tokens~\citep{BENDR,LaBraM}, whereas others reconstruct masked EEG patches using architectures designed to model spatio-temporal structure or accommodate heterogeneous channel configurations~\citep{CBraMod,LUNA,REVE}. EEGPT further combines masked signal reconstruction with representation-level alignment~\citep{EEGPT}. EMBER evaluates how well these pretrained representations transfer to multimodal retrieval and reconstruction relative to task-specific models.

\paragraph{EEG-to-multimodal decoding.}
EEG-to-multimodal decoding includes retrieval and reconstruction. Retrieval methods align EEG and stimulus representations in a shared space or aggregate word-level semantic predictions to identify the corresponding stimulus~\citep{NICE,ye2022see,ETER}. Reconstruction methods instead convert EEG representations into conditioning signals for modality-specific generative models across image, video, and text~\citep{NeuroImagen,ATM,ENIGMA,BrainVis,AVDE,EEG2Video,MindCine,DynaMind,EEGVid,EEG2TEXT,DeWave,GLIM,BrainECHO}. Some studies compare recorded EEG with noisy inputs~\citep{GLIM,BrainECHO}, while others analyze which spatial and temporal signal components support decoding~\citep{EEGVid}. Because existing systems differ in their encoders, adapters, generators, and training procedures, their reported scores cannot directly isolate the contribution of EEG representations. EMBER therefore evaluates selected methods as complete systems in the \emph{original} setting and separately compares their EEG encoders in the \emph{unified} setting for each reconstruction task.

\paragraph{EEG benchmarks.}
Existing EEG benchmarks address standardized brain-computer interface (BCI) evaluation, transfer across subjects and datasets, clinical applications, and the transferability of pretrained EEG representations. MOABB standardizes evaluation across EEG datasets and BCI paradigms~\citep{MOABB}, while BEETL focuses on cross-subject and cross-dataset transfer~\citep{BEETL}. EEG-Bench evaluates pretrained models on clinical applications~\citep{EEGBench}, whereas EEG-FM-Bench and AdaBrain-Bench cover broader EEG tasks and adaptation settings~\citep{EEGFMBench,AdaBrainBench}. NeuralBench further evaluates heterogeneous EEG tasks and documents overlap between pretraining corpora and downstream datasets, but formulates stimulus-content decoding as retrieval rather than reconstruction~\citep{NeuralBench}. More focused efforts examine controlled EEG-image retrieval, joint EEG-fMRI audiovisual reconstruction, and teacher-forcing-free EEG-to-text evaluation~\citep{EEGEditBench,CineBrain,COFETT}. Complementary work further investigates how noise inputs and teacher-forced evaluation affect reported EEG-to-text scores~\citep{jo2025evaluating}. However, existing benchmarks evaluate retrieval and reconstruction in isolation or restrict analysis to a single output modality. EMBER addresses this limitation by benchmarking all six retrieval and reconstruction tasks across image, video, and text under standardized task splits and unified evaluation protocols. For reconstruction, the \emph{unified} setting uses a common downstream pipeline within each modality to enable controlled comparisons of EEG representations, while noisy-input comparisons and input-independent \emph{dummy} references assess whether performance genuinely benefits from recorded EEG beyond generator priors.

\begin{figure*}[t]
\centering
\begin{subfigure}[t]{0.495\linewidth}
\centering
\includegraphics[width=\linewidth, page=1,
  trim={0.26cm 18.11cm 29.89cm 0.36cm}, clip]{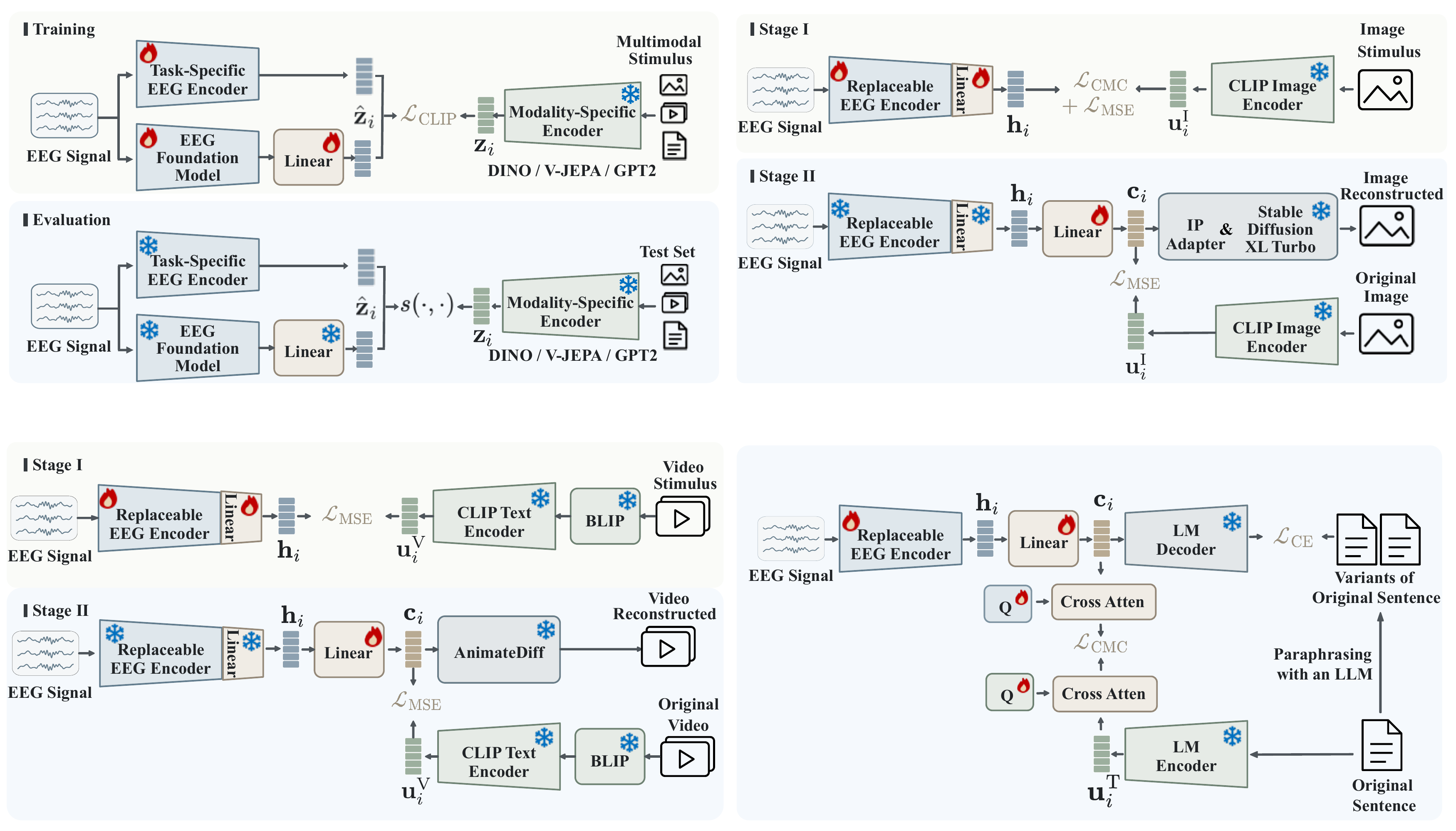}
\caption{Retrieval}
\label{fig:pipeline_retrieval}
\end{subfigure}\hfill
\begin{subfigure}[t]{0.495\linewidth}
\centering
\includegraphics[width=\linewidth, page=1,
  trim={29.87cm 18.11cm 0.26cm 0.47cm}, clip]{figures/pipelines.pdf}
\caption{Image reconstruction}
\label{fig:pipeline_recon_image}
\end{subfigure}

\vspace{0.2em}
\begin{subfigure}[t]{0.495\linewidth}
    \centering
    \includegraphics[width=\linewidth, page=1,
      trim={0.17cm 0.32cm 29.71cm 17.89cm}, clip]{figures/pipelines.pdf}
    \caption{Video reconstruction}
    \label{fig:pipeline_recon_video}
\end{subfigure}\hfill
\begin{subfigure}[t]{0.495\linewidth}
    \centering
    \includegraphics[width=\linewidth, page=1,
      trim={29.88cm 0.32cm 0.46cm 18.02cm}, clip]{figures/pipelines.pdf}
    \caption{Text reconstruction}
    \label{fig:pipeline_recon_text}
\end{subfigure}
\caption{\textbf{Retrieval and \emph{unified} reconstruction pipelines.} Retrieval aligns EEG embeddings with frozen stimulus embeddings using
an adapted final layer for task-specific models or an additional
linear projection layer for foundation models. Reconstruction links a replaceable EEG encoder to a linear adapter and frozen generator via two-stage training for images and videos and single-stage joint training for text.}
\label{fig:downstream_pipelines}
\end{figure*}

\section{EMBER Benchmark}
\label{sec:benchmark}

EMBER evaluates EEG-to-multimodal retrieval and reconstruction across 11 datasets using standardized task splits shared by all evaluated models and a common evaluation framework.
We first formulate the tasks and evaluation settings in Section~\ref{sec:task_definition}, and then describe the dataset collection, preprocessing, and splitting strategies in Section~\ref{sec:datasets_processing}.
Finally, we detail the retrieval and reconstruction pipelines along with the diagnostic baselines in Section~\ref{sec:evaluation}, followed by the evaluation metrics in Section~\ref{sec:evaluation_metrics}.

\subsection{Task Definition and Evaluation Settings}
\label{sec:task_definition}

\noindent\textbf{Task formulation.}
Each dataset in EMBER records EEG signals from multiple human participants, referred to as subjects, while they view, read or imagine multimodal stimuli across experimental trials.
Across the image, video, and text modalities, let $(\bm{x}_i,\bm{y}_i)$ be a trial-level EEG-target pair from a subject, where $\bm{x}_i$ is the preprocessed EEG input and $\bm{y}_i$ is the associated image, video clip, or text span.
At test time, models receive only the EEG input $\bm{x}_i$, while the reference target $\bm{y}_i$ is withheld for scoring.
Given $\bm{x}_i$, retrieval ranks a candidate gallery $\mathcal{G}=\{\bm{y}^{(j)}\}_{j=1}^{N_{\mathrm{c}}}$ of $N_{\mathrm{c}}$ test targets according to their correspondence with the EEG input.
Reconstruction instead generates a modality-specific output $\hat{\bm{y}}_i$ conditioned on $\bm{x}_i$ in the form of an RGB image, a sequence of video frames, or a text sequence.

\noindent\textbf{Evaluation settings.}
To enable controlled cross-model comparisons, all retrieval baselines are evaluated under a unified alignment and ranking protocol. For reconstruction, we adopt two evaluation settings. The \emph{original} setting evaluates each method as a complete system with its native architecture and training procedure. The \emph{unified} setting connects different EEG encoders to a shared adapter and frozen generator within each modality. In addition, we include test-time \emph{Gaussian-noise} and input-independent \emph{dummy} diagnostic controls to verify whether model outputs genuinely rely on EEG inputs, as detailed in Section~\ref{sec:evaluation}.

\subsection{Datasets and Processing}
\label{sec:datasets_processing}

\noindent\textbf{Dataset selection.}
EMBER comprises 11 public EEG datasets across image, video, and text, including Things EEG, NOD-EEG, Grootswagers2019, and Grootswagers2025 for images, SEED-DV, Smit2025, and EMD for videos, and ZuCo 1, ZuCo 2, Chisco, and TMNRED for text.
Their sources, acquisition setups, and task assignments are summarized in Supplementary Table~\ref{tab:dataset_source_statistics}.

\noindent\textbf{Sample construction and preprocessing.}
Each sample pairs an EEG time window with an image, a video segment, or an annotated text span.
All task-specific models evaluated on the same dataset use identical preprocessing, as detailed in Supplementary Table~\ref{tab:data_preprocessing}.
For foundation models, preprocessing follows the pretraining configuration of each released checkpoint by applying the required channel mapping, resampling, filtering, normalization, and input formatting, while retaining EEG-target pairings and splits.

\noindent\textbf{Data splits and statistics.}
We use the official train, validation, and test splits for datasets that provide them and apply a standardized held-out splitting policy otherwise, as detailed in Supplementary Table~\ref{tab:dataset_splitting} and \ref{tab:retrieval_splitting}.
Across nearly all tasks and datasets, the training and test splits use non-overlapping stimuli so that test targets remain unseen during training.
The only exception is video reconstruction on Smit2025, which splits trials by recording blocks and therefore evaluates on videos that also appear in the training blocks.
In addition, retrieval and text reconstruction train a shared model across subjects within each dataset, whereas image and video reconstruction train models separately for each subject, following the standard single-subject protocol of existing EEG-to-image and EEG-to-video systems~\citep{ATM,EEG2Video}.

\subsection{Evaluation Paradigms}
\label{sec:evaluation}

\noindent\textbf{Retrieval.}
Following NeuralBench~\citep{NeuralBench}, we extract fixed stimulus embeddings using frozen DINOv2-Giant~\citep{DINOv2} for images, V-JEPA2~\citep{VJEPA2} for videos, and GPT-2~\citep{GPT2} for text. We train the EEG encoder with an adapted final layer for task-specific models or an additional linear projection layer for foundation models to align predicted EEG embeddings with paired stimulus embeddings via a directional CLIP contrastive loss $\mathcal{L}_{\mathrm{CLIP}}$~\citep{CLIP} (see Figure~\ref{fig:pipeline_retrieval}). At test time, predictions from repeated trials of the same subject-target pair are averaged into one query embedding, ranked against the test gallery $\mathcal{G}$ by cosine similarity, and averaged across subjects.

\noindent\textbf{Reconstruction.}
We evaluate reconstruction under two paradigms: the \emph{original} setting retains each method's native encoder, adapter, generator, and training stages, whereas the \emph{unified} setting connects each replaceable EEG encoder to a lightweight linear adapter and a frozen generator within each modality (Figure~\ref{fig:downstream_pipelines}, Supplementary Table~\ref{tab:training_recipes}). Specifically, our \emph{unified} pipelines adopt the frozen generators of ATM~\citep{ATM}, EEG2Video~\citep{EEG2Video}, and GLIM~\citep{GLIM} while removing method-specific modules (such as the diffusion prior in ATM and domain prompts in GLIM), and are instantiated across the three modalities as follows:

\noindent\textbf{1) Unified image reconstruction.}
Target embeddings are extracted by a frozen CLIP image encoder~\citep{CLIP}, and the adapted EEG condition is fed through a frozen IP-Adapter~\citep{IP-adapter} into Stable Diffusion XL Turbo~\citep{SDXLTurbo}, as shown in Figure~\ref{fig:pipeline_recon_image}. Stage I trains the EEG encoder and a linear projection layer to match the CLIP image embedding using cross-modal contrastive loss $\mathcal{L}_{\mathrm{CMC}}$
and mean squared error $\mathcal{L}_{\mathrm{MSE}}$. Stage II freezes Stage I and trains only the linear adapter via mean squared error regression.

\noindent\textbf{2) Unified video reconstruction.}
Each video is captioned by frozen BLIP~\citep{BLIP} and encoded by a frozen CLIP text encoder~\citep{CLIP} as the target embedding, while the adapted EEG condition guides frozen AnimateDiff~\citep{AnimateDiff}, as shown in Figure~\ref{fig:pipeline_recon_video}. Stage I trains the EEG encoder and a linear projection layer toward the CLIP text embedding using a mean squared error loss $\mathcal{L}_{\mathrm{MSE}}$. Stage II freezes Stage I and trains only the linear adapter via mean squared error regression.

\noindent\textbf{3) Unified text reconstruction.}
The linear adapter maps EEG features to a conditioning sequence for a frozen Flan-T5-Large~\citep{FlanT5} decoder on English datasets or mT0-Large~\citep{mt0} on Chinese datasets, as shown in Figure~\ref{fig:pipeline_recon_text}. Following GLIM~\citep{GLIM}, we jointly train the EEG encoder,
linear adapter, and cross-attention query aligners using symmetric
in-batch cross-modal contrastive loss $\mathcal{L}_{\mathrm{CMC}}$
and teacher-forced language modeling cross-entropy
$\mathcal{L}_{\mathrm{CE}}$.
For the latter, we adopt GLIM's multiple text variants (MTV)
strategy, using eight rewritten targets per training sentence
to encourage robustness to wording variation
(Supplementary Table~\ref{tab:dataset_splitting}).
Inference is autoregressive without teacher forcing.

\noindent\textbf{Noisy-input and \emph{dummy} baselines.}
Following \citet{jo2025evaluating}, the Gaussian-noise baseline replaces test EEG inputs with $\mathcal{N}(0,1)$ noise while keeping trained weights fixed to test whether outputs rely on recorded EEG beyond generator priors. The input-independent \emph{dummy} baseline ranks $\mathcal{G}$ using the mean training-and-validation target embedding for retrieval, outputs the pixelwise mean training image or video frame for visual reconstruction, and selects the training sentence closest in cosine similarity to the mean training-sentence embedding for text reconstruction.

\subsection{Evaluation Metrics}
\label{sec:evaluation_metrics}

\noindent\textbf{Retrieval metrics.}
We report Top@1 and Top@5 accuracy, which measure the percentage of test queries whose ground-truth target ranks within the top one or top five gallery candidates, averaged across subjects.

\noindent\textbf{Reconstruction metrics.}
We evaluate reconstruction across low-level fidelity, semantic identification, and generation diversity (full mathematical definitions in Supplementary Section~\ref{sec:metrics}). Across all three modalities, $N$-way identification accuracy measures how often a generated output is closer to its ground-truth target than to $N-1$ distractors in a pretrained feature or classifier space (with a theoretical chance level of $1/N$, \ie, $0.500$ for standard 2-way matching). Modality-specific metrics are organized as follows:

\noindent\textbf{1) Image reconstruction:} PixCorr and SSIM~\citep{SSIM} for low-level visual similarity, SwAV~\citep{SwAV} correlation distance, and 2-way identification accuracy in AlexNet-2, AlexNet-5~\citep{AlexNet}, Inception~\citep{Inception}, and CLIP~\citep{CLIP} feature spaces.

\noindent\textbf{2) Video reconstruction:} SSIM, PSNR, and hue cosine similarity (Hue-pcc) for pixel-level fidelity, together with frame-level and video-level 2-way and 40-way identification accuracy using frozen ViT~\citep{ViT} and VideoMAE~\citep{VideoMAE} classifiers (following standard top-three reference class matching, which yields theoretical chance levels of $3/(N+2)$, \ie, $0.750$ for 2-way and $0.071$ for 40-way).

\noindent\textbf{3) Text reconstruction:} BLEU-1 and BLEU-2~\citep{BLEU} against the eight LLM-paraphrased variants of each original stimulus sentence as multiple references (the protocol of GLIM~\citep{GLIM}), and content-word recall (C.RECALL) for lexical overlap, sentence-embedding 2-way, 4-way, 10-way, and 24-way identification accuracy for semantic matching, and distinct-1/2 (DIST-1/2), sentence-head entropy (H.ENT), and Fr\'echet distance (FD) for generation diversity and distributional alignment.
\section{Experiments}
\label{sec:experiments}

\subsection{Experimental Setup}
\label{sec:exp_setup}

\noindent\textbf{Evaluated Models.}
EMBER evaluates 19 models across all six tasks: three EEG foundation models, namely LaBraM~\citep{LaBraM}, REVE~\citep{REVE}, and LUNA~\citep{LUNA} (among our 11 datasets, only REVE's pretraining corpus overlaps with Things EEG), and 16 task-specific architectures.
Retrieval compares the three foundation models with 8 task-specific encoders: ShallowFBCSPNet~\citep{Deep4Net}, Deep4Net~\citep{Deep4Net}, EEGNet~\citep{EEGNet}, BDTCN~\citep{BDTCN}, ATCNet~\citep{ATCNet}, EEGConformer~\citep{EEGConformer}, SimpleConvTimeAgg~\citep{SimpleConvTimeAgg}, and CTNet~\citep{CTNet}.
Reconstruction compares the three foundation models with 8 task-specific systems across their target modalities: ATM~\citep{ATM}, ENIGMA~\citep{ENIGMA}, and AVDE~\citep{AVDE} for images; EEG2Video~\citep{EEG2Video} and EEGVid~\citep{EEGVid} for videos; and EEG2Text~\citep{EEG2TEXT}, R-EEG2Text~\citep{R-EEG2Text}, and GLIM~\citep{GLIM} for text.

\noindent\textbf{Initialization and Training Protocol.}
Across retrieval and \emph{unified} reconstruction, foundation models are initialized from released pretrained checkpoints, whereas task-specific models are randomly initialized.
In the \emph{unified} setting, 6 task-specific encoder backbones (denoted as ATM-Enc., ENIGMA-Enc., EEG2Video-Enc., EEGVid-Enc., EEG2Text-Enc., and GLIM-Enc.) are extracted and connected to the same frozen generator via the shared adapter used for foundation models.
In the \emph{original} setting, all 8 task-specific systems are trained with their complete published architectures and native objectives (AVDE and R-EEG2Text are evaluated exclusively in \emph{original}, as AVDE already builds on a pretrained foundation encoder and R-EEG2Text relies on external retrieval-augmented prompts).
All models share data splits and metrics within each task–dataset setting, with model-specific preprocessing and training details provided in the Supplementary Material.

\begin{figure*}[t]
    \centering
    \includegraphics[width=\textwidth]{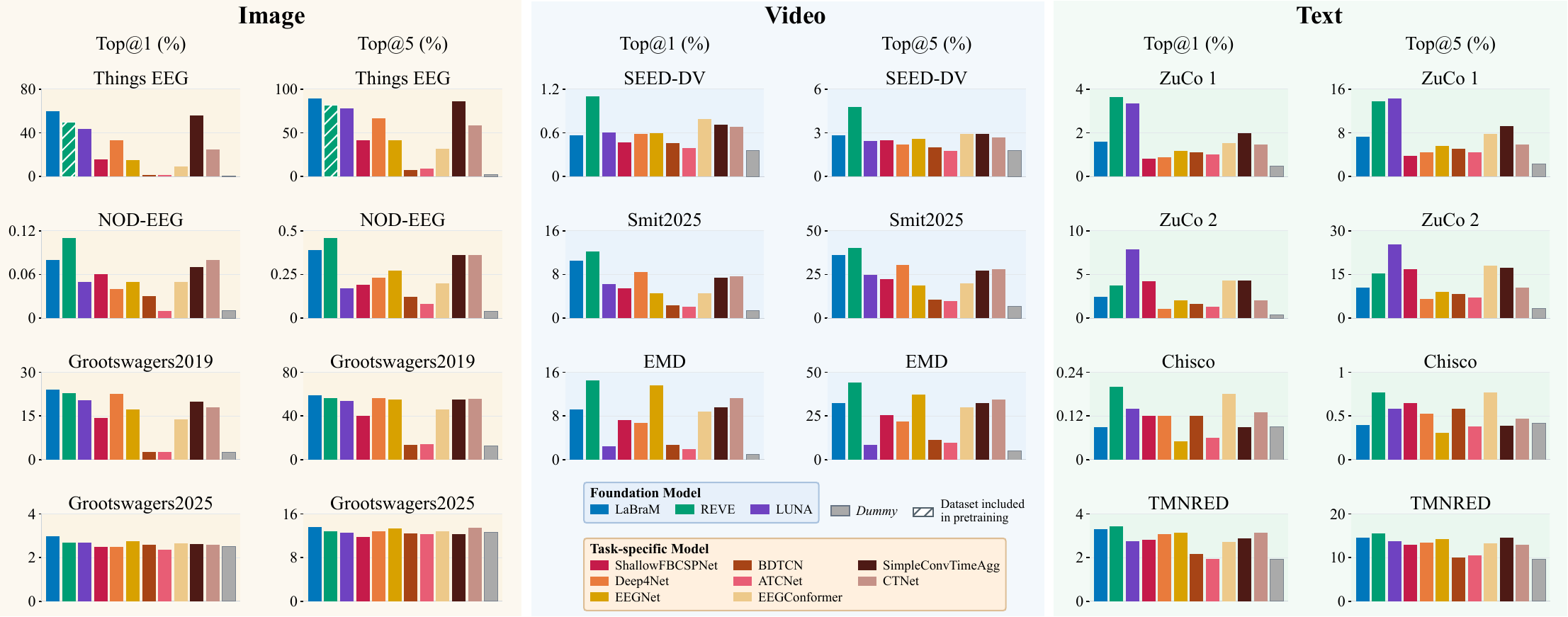}
    \caption{\textbf{Retrieval performance across all 11 datasets.} Dataset-wise Top@1 and Top@5 accuracy comparing three EEG foundation models, 8 task-specific encoders, and the \emph{dummy} reference across image, video, and text retrieval.}
    \label{fig:retrieval}
\end{figure*}

\begin{figure*}[t]
    \centering
    \includegraphics[width=\textwidth]{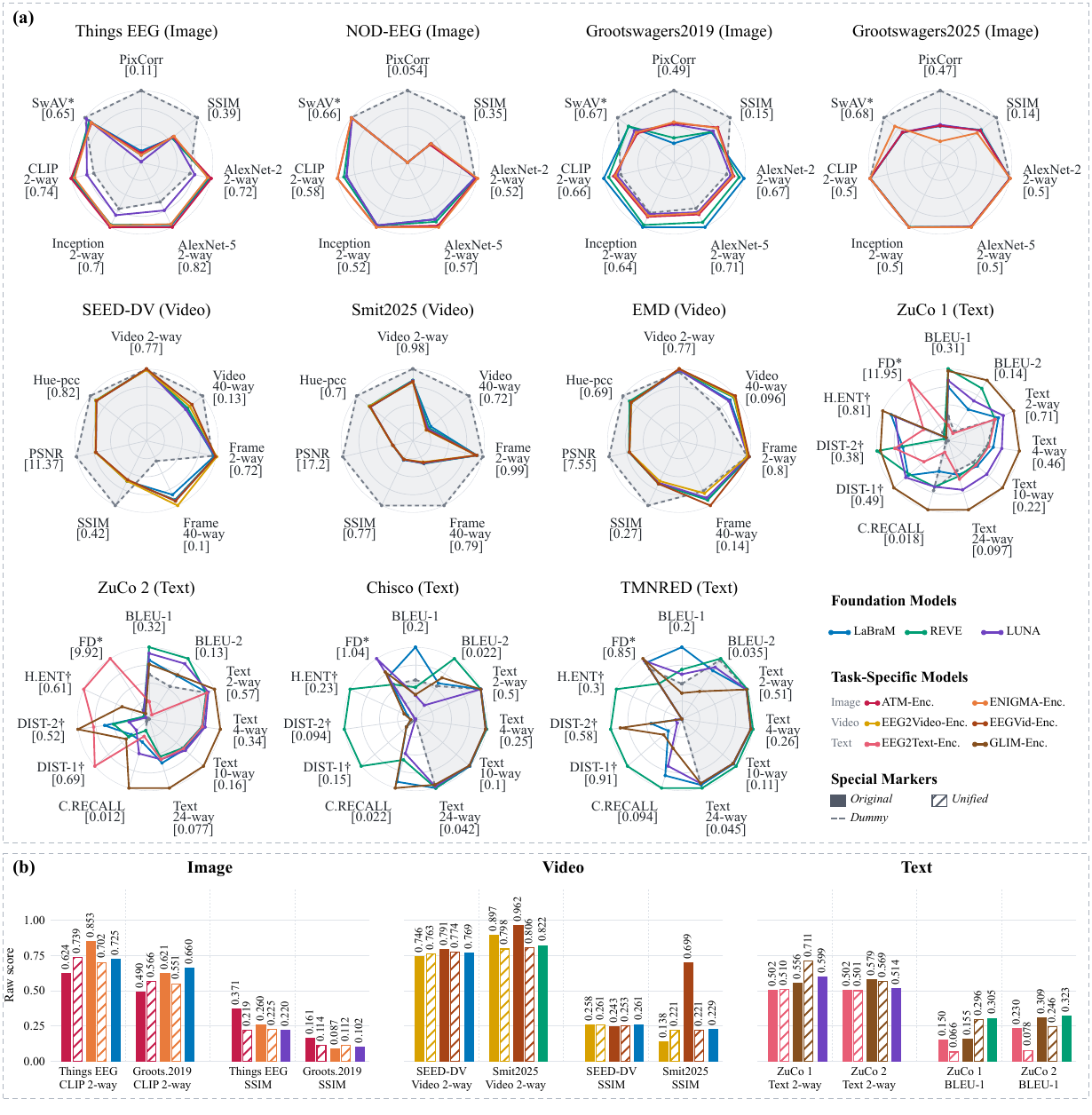}
    \caption{\textbf{Reconstruction performance across \emph{unified} and \emph{original} settings.} \textbf{(a)} \emph{Unified} encoder results and the \emph{dummy} reference across all 11 datasets, scaled by per-metric maxima (in brackets) with negative values clipped to zero. Metrics marked with $^*$ (SwAV and FD) are lower-is-better. Because excessive diversity can arise from random generation, metrics marked with $^\dagger$ (DIST-1, DIST-2, and H.ENT) are plotted by their closeness to the ground-truth test statistic $x_{\mathrm{GT}}$ via $S(x) = \min(x/x_{\mathrm{GT}}, x_{\mathrm{GT}}/x)$. \textbf{(b)} Raw-score comparisons between complete \emph{original} systems (solid bars) and their \emph{unified} encoders (hatched bars), alongside the best \emph{unified} foundation model in each setting. All results use clean EEG inputs, and REVE was pretrained on Things EEG.}
    \label{fig:recon}
\end{figure*}

\begin{figure*}[t]
    \centering
    \includegraphics[width=\textwidth]{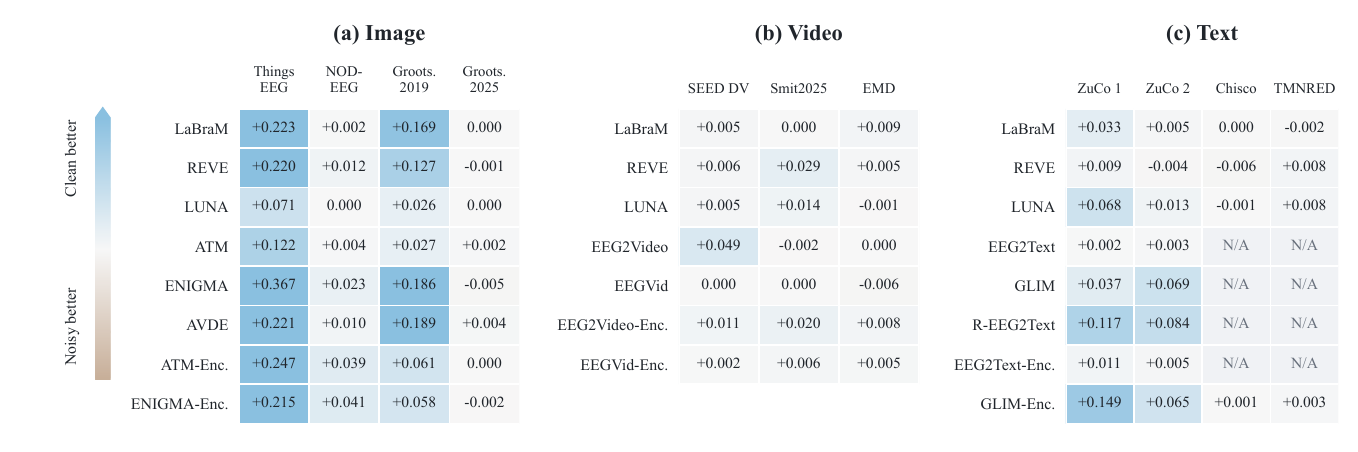}
    \caption{\textbf{Comparison of reconstruction performance between clean and noisy inputs.}
Each cell reports the mean clean-minus-noisy difference in identification accuracy per model--dataset pair, averaged over the modality's metrics: 2-way accuracy in AlexNet-2, AlexNet-5, Inception, and CLIP feature spaces (image); frame-level and video-level 2-way and 40-way accuracy (video); and sentence-embedding 2-, 4-, 10-, and 24-way accuracy (text).
Positive values (blue) favor clean inputs; negative values (brown) favor noisy inputs.
N/A denotes missing or incomplete metric pairs.}
    \label{fig:noise_diff}
\end{figure*}

\subsection{Comparisons and Results}
\label{subsec:results}

\noindent\textbf{Cross-Modal Retrieval Benchmarking.}
Pretrained EEG foundation models achieve the highest Top@1 accuracy on every dataset, yet no single foundation model dominates across modalities and lightweight task-specific encoders remain highly competitive (Figure~\ref{fig:retrieval}, Supplementary Table~\ref{tab:raw_retrieval}).
Specifically, LaBraM leads image retrieval at $60.120\%$ Top@1 on Things EEG and $24.040\%$ on Grootswagers2019, REVE leads video retrieval at $12.230\%$ on Smit2025 and $14.540\%$ on EMD, and LUNA leads text retrieval at $7.830\%$ on ZuCo~2 (with REVE leading ZuCo~1 at $3.640\%$).
Across the seven datasets with clear above-chance decoding (Things EEG, Grootswagers2019, SEED-DV, Smit2025, EMD, ZuCo~1, and ZuCo~2), scratch-trained encoders form a strong second tier that frequently surpasses the remaining two foundation models, led by SimpleConvTimeAgg ($55.980\%$ on Things EEG) and Deep4Net ($22.600\%$ on Grootswagers2019) on images, EEGNet ($13.560\%$ on EMD), Deep4Net ($8.500\%$ on Smit2025), and CTNet on videos, and SimpleConvTimeAgg and EEGConformer on text.
Conversely, on NOD-EEG, Grootswagers2025, Chisco, and TMNRED, all 11 evaluated EEG models stay near chance level (within $0.10$--$1.50$ percentage points of \emph{dummy} in Top@1). Future retrieval studies should therefore benchmark against both foundation models and strong modality-matched task-specific baselines, while focusing evaluation on the seven high-separation datasets.

\noindent\textbf{Encoder Transfer in Unified Reconstruction.}
Under the \emph{unified} setting, however, the clear retrieval lead of EEG foundation models does not translate into a consistent advantage over task-specific encoders in image, video, or text reconstruction (Figure~\ref{fig:recon}a, Supplementary Tables~\ref{tab:raw_image_recon}--\ref{tab:raw_text_recon}).

On Things EEG image reconstruction, ATM-Enc.\ reaches $0.739$ CLIP 2-way identification, edging out LaBraM ($0.725$), REVE ($0.716$, despite pretraining overlap), and LUNA ($0.572$), while LaBraM leads on Grootswagers2019 ($0.660$ vs.\ $0.566$ for ATM-Enc.).
Across SEED-DV, Smit2025, and EMD video reconstruction, all three foundation models cluster tightly with EEG2Video-Enc.\ and EEGVid-Enc.\ (within $0.01$--$0.02$ on Video 2-way).
In text reconstruction, REVE achieves the highest lexical overlap on ZuCo~1 and ZuCo~2 ($0.305$ and $0.323$ BLEU-1) and LUNA reaches $0.599$ 2-way accuracy on ZuCo~1 (surpassing EEG2Text-Enc.\ at $0.510$), yet GLIM-Enc.\ leads semantic 2-way identification on both ZuCo~1 ($0.711$) and ZuCo~2 ($0.569$, where all three foundation models hover near $0.495$--$0.514$).
While retrieval only requires coarse trial-level ranking, reconstruction demands fine-grained projections into a frozen generator's conditioning space. Because LaBraM, REVE, and LUNA rely solely on unimodal masked pretraining~\citep{LUNA,REVE,LaBraM}, pretraining with multimodal EEG-stimulus alignment may benefit conditional generation.

\noindent\textbf{\emph{Original} Systems vs.\ \emph{Unified} Adaptation.}
Figure~\ref{fig:recon}b and Supplementary Tables~\ref{tab:raw_image_recon}--\ref{tab:raw_text_recon} compare complete \emph{original} systems with their corresponding encoders under our \emph{unified} pipeline, alongside the top foundation model in each setting.
First, despite simplifying the downstream modules, the \emph{unified} setting achieves semantic performance comparable to or slightly better than the \emph{original} systems across most models (\emph{e.g.}, ATM on Things EEG, EEG2Video on SEED-DV, and GLIM on ZuCo~1), confirming that our \emph{unified} pipeline provides a reliable benchmark baseline.
Second, the remaining differences between \emph{original} and \emph{unified} results mainly arise from method-specific downstream modules and adapter compatibility. Specifically, some \emph{original} systems include extra components tailored to certain metrics, such as low-level VAE branches in ATM and EEGVid that boost pixel-level SSIM ($0.371$ vs.\ $0.219$ on Things EEG and $0.699$ vs.\ $0.221$ on Smit2025), or multi-stage alignment in ENIGMA ($0.853$ vs.\ $0.702$). Meanwhile, because each \emph{unified} pipeline is built upon a base framework (ATM, EEG2Video, or GLIM), its native encoder pairs more naturally with the shared adapter than transplanted encoders (\emph{e.g.}, in text, GLIM-Enc.\ improves under the \emph{unified} adapter, whereas EEG2Text-Enc.\ drops in BLEU-1 from $0.150$ to $0.066$ on ZuCo~1).
Third, under \emph{unified} adaptation, similar performance across task-specific and foundation encoders suggests that downstream pipeline design, rather than encoder choice alone, substantially contributes to reconstruction performance gaps.

\noindent\textbf{Noise Sensitivity and \emph{Dummy} Diagnostic Controls.}
Jointly evaluating Gaussian-noise replacement on semantic identification in Figure~\ref{fig:noise_diff} and the \emph{dummy} reference in Figure~\ref{fig:recon}a and Supplementary Tables~~\ref{tab:raw_image_recon}--\ref{tab:raw_text_recon} shows that high-level semantic metrics on unseen stimuli capture genuine neural decoding, whereas low-level structural metrics, surface lexical metrics, and seen-stimulus splits largely reflect generator priors and dataset artifacts.
Replacing clean EEG with noise on Things EEG, Grootswagers2019, and ZuCo~1 collapses image CLIP and text 2-way identification toward the $0.500$ chance level across most \emph{original} and \emph{unified} models, confirming real EEG recovery, whereas NOD-EEG, Grootswagers2025, Chisco, and TMNRED show near-zero or negative clean-minus-noisy differences and fail to beat \emph{dummy}.
Across metric families, \emph{dummy} outperforms every \emph{unified} encoder on image SSIM (and mean PixCorr), on video SSIM, PSNR, and Hue-pcc across all three video datasets, and on BLEU-1/2 over low-signal models (\emph{e.g.}, surpassing EEG2Text-Enc.\ on ZuCo~1/2 and most models on Chisco and TMNRED), while noisy inputs yield similar or higher SSIM, PixCorr, and BLEU-1 than clean EEG (with EEGVid showing near-zero clean-minus-noisy differences across all seven metrics).
Furthermore, because Smit2025 uses a block-splitting protocol with seen test stimuli where averaging the training targets directly averages the test ground truth, \emph{dummy} substantially outperforms all EEG models across all seven metrics on Smit2025. Future benchmarks should therefore prioritize high-level semantic metrics, enforce strict unseen-stimulus splits, and mandatorily report noise and \emph{dummy} controls.

\section{Conclusion}
\label{sec:conclusion}
We presented EMBER, a unified benchmark covering six retrieval and reconstruction tasks across image, video, and text over 11 datasets and 468 hours of EEG recordings. EMBER evaluates 16 task-specific architectures and three EEG foundation models under consistent protocols. Retrieval and reconstruction provide complementary assessments of stimulus matching and content recovery, where the \emph{original} setting evaluates complete decoding systems and the \emph{unified} setting compares EEG encoders under controlled downstream conditions. Gaussian-noise and input-independent \emph{dummy} baselines further characterize sensitivity to EEG replacement and performance without EEG conditioning. Our results show that EEG foundation models excel in retrieval but do not consistently outperform task-specific encoders in reconstruction. Future work could extend EMBER to broader cross-subject and cross-dataset settings and explore multimodal-aligned EEG pretraining strategies.

\section*{LLM Usage Statement}
We used ChatGPT to refine author-prepared manuscript text, related-work discussions, implementation code, visual materials, and materials for experimental design, execution, and analysis. For text reconstruction, we followed GLIM~\citep{GLIM} and used Llama-3.1-70B Instruct and Flan-T5-Large to augment the English-language datasets. We used Qwen2.5-72B-Instruct and mT0-Large to augment the Chinese-language datasets. In both cases, we generated eight paraphrases per training stimulus sentence as alternative supervision targets for the decoder. We shared the full manuscript with OpenAI (ChatGPT/GPT) to obtain reviewer-style feedback. The authors developed the research ideas, hypotheses, claims, and conclusions without LLM or generative AI assistance. The authors take full responsibility for all submitted content.

\FloatBarrier
{
    \small
    \bibliographystyle{ieeenat_fullname}
    \bibliography{main}
}

\clearpage
\appendix

\clearpage
\onecolumn

\begin{center}
  {\Large\bfseries \thetitle}\\[0.5em]
  {\Large\bfseries Appendix}
\end{center}
\vspace{1.5em}

\counterwithin{table}{section}

\section*{Overview}
This supplement provides the dataset sources and statistics in Appendix~\ref{sec:dataset_references}, the retrieval and reconstruction metrics in Appendix~\ref{sec:metrics}, and the split, preprocessing, and training protocols in Appendix~\ref{sec:benchmark_setup}. Appendix~\ref{sec:experimental_results} presents per-dataset scores, subject-level bootstrap estimates, shuffled-EEG controls, and a video Stage I contrastive-loss ablation. It also includes an additional retrieval comparison with four task-specific EEG encoder architectures borrowed from reconstruction methods.

\section{Dataset Sources and Statistics}
\label{sec:dataset_references}

Table~\ref{tab:dataset_source_statistics} summarizes the source references,
supported tasks, and statistics of all selected datasets, including the
numbers of EEG channels and participants and the recording duration in hours.

\begin{table}[htbp]

\caption{
\textbf{Datasets included in the benchmark, their task assignments, and dataset statistics.}
Recon. denotes reconstruction, and Retr. denotes retrieval; paired with the modality column, these specify six tasks.
Channels describe the reported acquisition setup; subjects count EEG contributors in the cited studies.
}
\label{tab:dataset_source_statistics}

\centering
\vspace{1em}
\small

\begin{tblr}{
    width = \linewidth,
    colspec = {l X[l] l c c c},
    hline{1,13} = {-}{0.08em},
    hline{2,6,9} = {-}{},
    row{1} = {font=\bfseries},
    rows = {valign=m},
    colsep = 4pt,
}

Modality & Dataset & Tasks & Channels & Subjects & Hours \\

\SetCell[r=4]{m} Image
    & Things EEG \citep{gifford2022things}
    & \SetCell[r=4]{m} Recon., Retr.
    & 63 & 10 & 79.910 \\

    & NOD-EEG \citep{zhang2025nod}
    &
    & 62 & 80 & 23.700 \\

    & Grootswagers2019 \citep{grootswagers2019rsvp}
    &
    & 63 & 16 & 12.440 \\

    & Grootswagers2025 \citep{grootswagers2025infant}
    &
    & 32 & 42 & 5.520 \\

\SetCell[r=3]{m} Video
    & SEED-DV \citep{EEG2Video}
    & \SetCell[r=3]{m} Recon., Retr.
    & 62 & 20 & 21.230 \\

    & Smit2025 \citep{smit2026visualtouch}
    &
    & 64 & 80 & 80.470 \\

    & EMD \citep{EMD}
    &
    & 127 & 6 & 89.600 \\

\SetCell[r=4]{m} Text
    & ZuCo 1 \citep{hollenstein2018zuco}
    & \SetCell[r=4]{m} Recon., Retr.
    & 105 & 12 & 22.160 \\

    & ZuCo 2 \citep{hollenstein2020zuco2}
    &
    & 105 & 18 & 21.050 \\

    & Chisco \citep{zhang2024chisco}
    &
    & 122 & 5 & 103.500 \\

    & TMNRED \citep{bai2025tmnred}
    &
    & 30 & 30 & 8.330 \\

\end{tblr}

\end{table}

\section{Evaluation Metrics}
\label{sec:metrics}

This appendix defines all the metrics used in our experiments.
For ease of exposition, we slightly abuse notation in this appendix by reusing
symbols with metric-specific meanings, as defined locally.

\subsection{Stimulus retrieval}
Let $\hat{\bm z}_i$ be the predicted embedding for EEG query $i$, $\bm z_j$ the
embedding of gallery target $j\in\mathcal G$, and $g(i)$ its paired target ID.
Ranking the gallery by cosine similarity gives
\begin{equation}
\mathrm{Top@}K=\frac{1}{Q}\sum_{i=1}^{Q}
\mathbf{1}\!\left[g(i)\in\mathrm{TopK}_{j\in\mathcal G}
\cos(\hat{\bm z}_i,\bm z_j)\right],\quad K\in\{1,5\}.
\label{eq:metric_retrieval}
\end{equation}
$Q$ is the number of evaluated queries; $|\mathcal G|$ is the number of distinct
candidate IDs. The retrieval table multiplies these fractions by 100.
The metric checks membership in a supplied ranked list without fractional tie credit.
The subject-aggregated implementation computes accuracy within each subject and
averages subjects equally. The full-retrieval evaluator first averages predictions
within subject-target groups; its global gallery averages target embeddings over
all test rows sharing a target ID. Both means are L2-normalized before ranking.
This differs from evaluating repeated trials independently.

\subsection{Image reconstruction}
\noindent\textbf{Pearson correlation and PixCorr.}
For vectors $a,b$ of length $d$, define
\begin{equation}
\rho(a,b)=\frac{\sum_{k=1}^{d}(a_k-\bar a)(b_k-\bar b)}
{\sqrt{\sum_{k=1}^{d}(a_k-\bar a)^2}\sqrt{\sum_{k=1}^{d}(b_k-\bar b)^2}}.
\label{eq:metric_pearson}
\end{equation}
PixCorr converts each image pair to grayscale, resizes both to $425\times425$
with bilinear interpolation, and averages correlations of flattened images.
RGB arrays use luminance weights $(0.299,0.587,0.114)$; file inputs use PIL
grayscale conversion. Undefined constant-image correlations receive zero.

\noindent\textbf{SSIM.}
For corresponding local windows $x,y$,
\begin{equation}
\mathrm{SSIM}(x,y)=
\frac{(2\mu_x\mu_y+C_1)(2\sigma_{xy}+C_2)}
{(\mu_x^2+\mu_y^2+C_1)(\sigma_x^2+\sigma_y^2+C_2)},
\label{eq:metric_ssim}
\end{equation}
where $\mu$ is a local mean, $\sigma^2$ a local variance, and $\sigma_{xy}$
covariance~\citep{SSIM}. The image implementation uses skimage structural
similarity with an $11\times11$ uniform window, sample covariance,
$L=255$, $C_1=(0.01L)^2$, and $C_2=(0.03L)^2$. Both images are resized to
$425\times425$. File inputs use grayscale conversion; RGB arrays use a channel
mean. Spatial-window scores are averaged, then image pairs are averaged.

\noindent\textbf{AlexNet(2), AlexNet(5), Inception, and CLIP identification.}
For frozen features $f$, let $R_{ji}=\rho(f(I_j),f(\hat I_i))$. Each
reconstruction's paired-reference score is compared with every other reference:
\begin{equation}
\mathrm{2way}_{f}=\frac{1}{N(N-1)}
\sum_{i=1}^{N}\sum_{j\ne i}\mathbf{1}[R_{ii}>R_{ji}].
\label{eq:metric_image_identification}
\end{equation}
This full-set pairwise identification differs from paired cosine similarity or
one sampled distractor. Ties receive zero credit. Centered feature vectors are
L2-normalized with a norm floor of $10^{-12}$; fewer than two pairs is undefined.
AlexNet(2/5) uses flattened torchvision \texttt{features.4}/\texttt{features.11}
outputs~\citep{AlexNet}; Inception uses pooled 2,048-dimensional Inception-v3
features~\citep{Inception}. These extractors resize the shorter side to 256,
center-crop to 224 pixels (299 for Inception), and use ImageNet normalization.
CLIP uses \texttt{openai/clip-vit-large-patch14} image embeddings and its own
processor~\citep{CLIP}, followed by the same batch identification rule.

\noindent\textbf{SwAV.}
A frozen SwAV ResNet-50 without its classification head provides pooled
features~\citep{SwAV}, with the 224-pixel preprocessing above:
\begin{equation}
\mathrm{SwAV}=\frac{1}{N}\sum_{i=1}^{N}
[1-\rho(f_{\mathrm{SwAV}}(\hat I_i),f_{\mathrm{SwAV}}(I_i))].
\end{equation}
The centered-norm product is floored at $10^{-12}$. This is a paired distance,
not 2-way identification.

\subsection{Video reconstruction}
Videos are evaluated as 8-bit RGB frame arrays. Generated frames are bilinearly
resized to reference resolution when necessary. The seven columns use matched pairs.

\noindent\textbf{Frame-2-way/40-way and Video-2-way/40-way.}
Frame evaluation uses frozen \texttt{google/vit-base-patch16-224} ImageNet
classification~\citep{ImageNet}; video evaluation uses
\texttt{MCG-NJU/videomae-base-finetuned-kinetics}, configured for the evaluated
frame count~\citep{VideoMAE,kinetics}. Let $\mathcal Y_i$ be the classifier's
top-three classes on the reference frame/video. All three are accepted;
they are inferred from the reference, not a single dataset label.
For each of $R=100$ trials, sample $n-1$ distinct distractor classes uniformly
without replacement from outside $\mathcal Y_i$, as $\mathcal D_{i,r}$,
where $n\in\{2,40\}$. With reconstruction scores $p_i(c)$, the hit is
\begin{equation}
h_{i,r}=\mathbf{1}\!\left[\exists y\in\mathcal Y_i:
y=\operatorname*{arg\,max}_{c\in\{y\}\cup\mathcal D_{i,r}}p_i(c)\right].
\label{eq:metric_video_identification}
\end{equation}
Accepted classes are tested separately against the same distractors until a hit.
Ties follow NumPy sorting without fractional credit. Trial scores are averaged,
then all evaluated videos for Video scores or all frames for Frame scores are
averaged. The default sampling seed is 2000. The historical 2-way/40-way names
count one accepted class plus distractors in each comparison. With three accepted
classes, exchangeable-score chance is $3/(n+2)$: $0.75$ and $3/42$, not $1/n$.

\noindent\textbf{Video SSIM and PSNR.}
Video SSIM applies Eq.~(\ref{eq:metric_ssim}) to RGB frames using a $7\times7$
uniform window, sample covariance, \texttt{channel\_axis=-1}, and range 255.
It averages channels and spatial windows within a frame, then all evaluated frames.
For corresponding frames with $d$ scalar RGB values,
\begin{equation}
e(a,b)=\frac{1}{d}\sum_{k=1}^{d}(a_k-b_k)^2,\quad
\mathrm{PSNR}(a,b)=
\begin{cases}
100, & e(a,b)<10^{-10},\\
20\log_{10}(255/\sqrt{e(a,b)}), & \text{otherwise}.
\end{cases}
\end{equation}
Squared errors use float64. PSNR is averaged over frames in decibels, rather
than computed from a pooled corpus squared error.

\noindent\textbf{Hue-pcc.}
The historical name is retained, but the implementation computes cosine
similarity, not centered Pearson correlation. Let $u(a)$ be the flattened hue
plane obtained by applying OpenCV \texttt{COLOR\_BGR2HSV} directly to the stored
RGB array and dividing hue values by 360, preserving the released channel-order
convention. The frame-pair score is
\begin{equation}
\mathrm{Hue\mbox{-}pcc}(a,b)=
\begin{cases}
\dfrac{u(a)^\top u(b)}{\|u(a)\|_2\|u(b)\|_2},
& \|u(a)\|_2\|u(b)\|_2>0,\\
0, & \text{otherwise}.
\end{cases}
\label{eq:metric_hue}
\end{equation}
Scores are averaged over evaluated frames. Zero hue norms, including black or
grayscale frames, receive zero. No mean subtraction is performed.

\subsection{Text reconstruction}
Let $h_i$ be a generated sentence and $r_i$ its original stimulus sentence.
These metrics evaluate generated text, not EEG embeddings.

\noindent\textbf{BLEU-1 and BLEU-2.}
We use the MTV protocol: each generated sentence is scored against the eight
rewritten variants of its original stimulus sentence. The SemKey implementation
uses torchmetrics' unsmoothed sentence BLEU.
Non-CJK text is lowercased and whitespace-tokenized. Strings containing CJK
characters are split into non-whitespace characters; punctuation is retained.
For the eight-reference set $\mathcal R_i=\{r_i^{(1)},\ldots,r_i^{(8)}\}$
and generated $k$-gram counts $c_i(g)$,
\begin{equation}
p_{i,k}=\frac{\sum_g\min\{c_i(g),\max_{r\in\mathcal R_i}c_r(g)\}}
{\sum_g c_i(g)},\qquad k\in\{1,2\}.
\end{equation}
Let $\ell_i$ be generated length and $\ell_i^*$ the closest reference length,
choosing the first reference in the supplied list on a length-distance tie. Then
\begin{equation}
\mathrm{BP}_i=
\begin{cases}
1, & \ell_i\geq\ell_i^*,\\
\exp(1-\ell_i^*/\ell_i), & 0<\ell_i<\ell_i^*,
\end{cases}\quad
\mathrm{BLEU}\mbox{-}n_i=
\mathrm{BP}_i\exp\!\left(\frac{1}{n}\sum_{k=1}^{n}\log p_{i,k}\right).
\label{eq:metric_bleu}
\end{equation}
Empty outputs or a zero required precision score zero. The result is mean
sentence BLEU on $[0,1]$~\citep{BLEU}. These are the MTV BLEU-1/2 scores
reported in Table~\ref{tab:raw_text_recon}. The other reference-based text
metrics below use the original stimulus sentences.

\noindent\textbf{2/4/10/24-way identification.}
Generated and reference sentences share the frozen encoder
\texttt{sentence-transformers/paraphrase-multilingual-mpnet-base-v2}.
Let $e(h)$ be its L2-normalized embedding. In each of $R=10{,}000$ trials,
sample $n$ paired examples uniformly without replacement as $S_r$,
for $n\in\{2,4,10,24\}$. Each generation queries the $n$ references:
\begin{equation}
\mathrm{Nway}_n=\frac{1}{Rn}\sum_{r=1}^{R}\sum_{i\in S_r}
\mathbf{1}\!\left[i=\operatorname*{arg\,max}_{j\in S_r}
e(h_i)^\top e(r_j)\right].
\label{eq:metric_text_identification}
\end{equation}
Torch's sampling seed is reset to 42. Argmax selects the first maximum in sampled
order. References are not deduplicated by sentence identity. Fewer than $n$
pairs returns zero; exchangeable-score chance is $1/n$.

\noindent\textbf{Content-word recall (C.RECALL).}
Both sentences use NLTK \texttt{word\_tokenize} for non-CJK text and are split into individual characters for CJK text. Tokens are lowercased; non-CJK tokens are retained only if alphanumeric and absent from NLTK's English stopword list, and CJK single characters are additionally removed if they appear in NLTK's Chinese stopword list. Let $a_i(w),b_i(w)$ count retained tokens
in generation and reference, and $\mathcal V=\{i:\sum_w b_i(w)>0\}$:
\begin{equation}
\mathrm{C.RECALL}=\frac{1}{|\mathcal V|}\sum_{i\in\mathcal V}
\frac{\sum_w\min\{a_i(w),b_i(w)\}}{\sum_w b_i(w)}.
\end{equation}
Empty-content references are excluded; an empty valid set scores zero.
This is multiplicity-aware lexical recall, not semantic similarity.

\noindent\textbf{Distinct n-grams (DIST-1/2).}
Lowercased generations use NLTK \texttt{word\_tokenize} for non-CJK text and individual characters for CJK text, retaining punctuation.
For the multiset $\mathcal M_n$ of all within-sentence generated $n$-grams,
\begin{equation}
\mathrm{DIST}\mbox{-}n=
\frac{|\operatorname{unique}(\mathcal M_n)|}{|\mathcal M_n|},\qquad n\in\{1,2\}.
\end{equation}
The denominator counts $n$-gram occurrences, not words. No $n$-gram crosses a
sentence boundary. This is a corpus ratio, not a mean of sentence ratios.
An empty multiset scores zero.

\noindent\textbf{Head entropy (H.ENT).}
With the same tokenization, collect the first two lowercased tokens (characters for CJK text) of each generation with at least two tokens. For empirical prefix frequencies $p(t)$,
\begin{equation}
\mathrm{H.ENT}=-\sum_t p(t)\log_2 p(t).
\end{equation}
The unit is bits; shorter generations are excluded and an empty collection
scores zero. This measures sentence-opening entropy, not all-token entropy.
C.RECALL, DIST-1/2, and H.ENT use NLTK tokenization for non-CJK text and the same character splitting as BLEU for CJK text; C.RECALL additionally removes Chinese stopword characters.

\noindent\textbf{Fr\'{e}chet distance (FD).}
The same multilingual encoder embeds both corpora without L2 normalization.
Let $\mu_h,\mu_r$ be sample means and $\Sigma_h,\Sigma_r$ unbiased sample
covariances (denominator $N-1$). With
$\widetilde\Sigma_h=\Sigma_h+10^{-6}I$ and
$\widetilde\Sigma_r=\Sigma_r+10^{-6}I$,
\begin{equation}
\mathrm{FD}=\max\!\left\{0,\|\mu_h-\mu_r\|_2^2+
\operatorname{tr}\!\left(\widetilde\Sigma_h+\widetilde\Sigma_r
-2\operatorname{Re}\sqrt{\widetilde\Sigma_h\widetilde\Sigma_r}\right)\right\}.
\label{eq:metric_text_fd}
\end{equation}
SciPy's \texttt{sqrtm} computes the matrix square root; imaginary components are
discarded and negative numerical results clipped to zero. FD is a corpus
distribution distance, not a mean of paired distances. Small evaluation sets
can yield unreliable covariance estimates.

\section{Benchmark Setup}
\label{sec:benchmark_setup}

This section records the dataset split in Table~\ref{tab:dataset_splitting} and \ref{tab:retrieval_splitting}, EEG preprocessing in Table~\ref{tab:data_preprocessing}, and the training recipes for \emph{unified} reconstruction in Table~\ref{tab:training_recipes}.


\begin{longtblr}[
  caption = {\textbf{Reconstruction Dataset splits.} Test targets are disjoint from training targets unless noted.},
  label = {tab:dataset_splitting},
]{
  width = \textwidth,
  colspec = {Q[l,wd=1.7cm] Q[l,wd=2.8cm] X[l]},
  colsep = 3pt,
  rowhead = 1,
  rows = {font=\scriptsize},
  row{1} = {font=\scriptsize\bfseries, halign=l, valign=m},
  column{1,2} = {valign=m},
  hline{1,Z} = {0.08em},
  hline{2,6,9} = {0.05em},
  rowsep = 0pt,
  stretch = 0.92,
}
Modality & Dataset & Split \\
\SetCell[r=4]{l} Image
  & Things EEG
  & Train/test on 1,654/200 concepts; concept-disjoint. Average test trials over 80 repetitions; retain all training repetitions. \\
  & NOD-EEG
  & Train/test on 800/200 classes; class-disjoint. Average test trials within class across sessions. \\
  & Grootswagers2019
  & Train/test on 180/20 stimuli; stimulus-disjoint. Average test stimuli over 80 repetitions (40 sequences $\times$ 2 speeds); retain all training repetitions. \\
  & Grootswagers2025
  & Train/test on 180/20 stimuli; stimulus-disjoint. Average test stimuli across presentation blocks; retain all training repetitions. \\
\SetCell[r=3]{l} Video
  & SEED-DV
  & Seven blocks $\times$ 200 clips (40 concepts $\times$ 5 repetitions). Train on blocks 1--6 (1,200 trials), test on block 7 (200); block-disjoint. \\
  & Smit2025
  & 90 videos; each block contains all 90 videos in four orientation variants, and only the unflipped variant is retained (90 trials per block). Train/test on 7/1 blocks (630/90 trials); block-disjoint, seen-target. \\
  & EMD
  & 1,102 videos: IDs 1--1,000 train (6 repetitions), 1,001--1,102 test (24); stimulus-disjoint. Retain all training repetitions; use the first test presentation (102 trials). \\
\SetCell[r=4]{l} Text
  & ZuCo 1
  & Sentence-disjoint; use the provided train/validation/test phase (about 8:1:1); all 12 subjects contribute. Eight paraphrases per sentence: six by Llama-3.1-70B-Instruct, two per rule, with system prompt ``You are an English language expert, and your task is to simplify English sentence according to the principle of \emph{principle}. Requirements: (1) just write one simplified sentence and do not output any other texts; (2) retain the sentence's core information according to the `Hint' if they are relevant, otherwise, output an \texttt{<ERROR>} and explain the reason.'' and user message ``\emph{hint}\textbackslash nSentence: \emph{sentence}''; \emph{principle} is one of \emph{Lexical Simplification} (focusing on the choice of words used in the sentence, such as using simpler and more common words, avoiding jargon and technical terms), \emph{Semantic Clarity} (ensuring the meaning of sentence is clear and unambiguous, such as limiting the use of pronouns, completing the missing subject or object), or \emph{Syntax Simplification} (altering the structure of sentence to make it easier to understand, such as using active voice, reducing clauses to phrases), and \emph{hint} gives the sentiment category (movie-review trials) or the true relation label (biographical trials); the remaining two by Flan-T5-Large with prefixes \texttt{To English:} and \texttt{Summarize:}. \\
  & ZuCo 2
  & Sentence-disjoint; use the provided train/validation/test phase (about 8:1:1); all 18 subjects contribute. Same variant protocol as ZuCo 1. \\
  & Chisco
  & Random sentence-disjoint train/validation/test split (about 8:1:1); all 5 subjects contribute. Eight paraphrases per sentence: six by Qwen2.5-72B-Instruct, two per rule, with system prompt ``你是一名中文语言专家。你的任务是根据给定的原则改写中文句子。要求：1. 只输出一句改写后的句子，不要输出任何其它内容；2. 保持原句的核心信息；3. 不要添加原文没有的信息；4. 不要使用引号、编号或任何标记。'' and user message ``请根据「\emph{principle}」的原则改写下面这句话：\textbackslash n\emph{sentence}''; \emph{principle} is one of 词汇简化（关注句子用词，使用更简单、更常见的词，避免术语和生僻词）, 语义清晰化（确保句意清晰无歧义，例如减少代词使用、补全缺失的主语或宾语） or 句法简化（调整句子结构使其更容易理解，例如使用主动语态、把从句简化为短语）; the remaining two by mT0-Large with prefixes ``请改写下面这句话，保持原意不变：'' and ``请简化下面这句话：''. No label hints. \\
  & TMNRED
  & Random sentence-disjoint train/validation/test split (about 8:1:1); all 30 subjects contribute. Same variant protocol as Chisco. \\
\end{longtblr}


\begin{longtblr}[
  caption = {\textbf{Retrieval splits.} Test candidates are held out from training and validation.},
  label = {tab:retrieval_splitting},
]{
  width = \textwidth,
  colspec = {Q[l,wd=1.7cm] Q[l,wd=2.8cm] X[l]},
  colsep = 3pt,
  rowhead = 1,
  rows = {font=\scriptsize},
  row{1} = {font=\scriptsize\bfseries, halign=l, valign=m},
  column{1,2} = {valign=m},
  hline{1,Z} = {0.08em},
  hline{2,6,9} = {0.05em},
  rowsep = 0pt,
  stretch = 0.92,
}
Modality & Dataset & Split \\
\SetCell[r=4]{l} Image
  & Things EEG
  & 1,654/200 concepts, official train/test; 8/40 training subject-session recordings for validation, with train/validation image overlap (529,280/132,320/160,000 epochs; 10 subjects, 80 test reps per subject-image); 2,000 test queries. \\
  & NOD-EEG
  & 700/100/200 ImageNet classes (39,033/5,574/11,154 images; 39,201/5,593/11,206 epochs; 80 subjects, 1--2 test reps per subject-image); class-disjoint; 11,154 test queries. \\
  & Grootswagers2019
  & 200 images: 140/20/40 (89,600/12,800/25,600 epochs per condition; 16 subjects, 40 test reps per subject-image); stimulus-disjoint; 640 test queries per condition; the 5 and 20 Hz conditions share the split. \\
  & Grootswagers2025
  & 200 images: 140/20/40 (28,831/4,122/8,236 epochs; 42 subjects, 1--12 test reps per subject-image); stimulus-disjoint; 1,669 test queries. \\
\SetCell[r=3]{l} Video
  & SEED-DV
  & 40 concepts: 24/8/8 (840/280/280 of 1,400 clips; 17,640/5,880/5,880 epochs; 20 subjects, 21 recordings, 1--2 test reps per subject-clip); concept-disjoint; 5,600 test queries. \\
  & Smit2025
  & 90 original videos: 63/9/18 video families (252/36/72 of 360 clips; 161,280/23,040/46,080 epochs; 80 subjects, 8 test reps per subject-clip); flipped variants grouped; 5,760 test queries. \\
  & EMD
  & Published 1,000/102 train/test videos: 800/200/102 train/val/test (27,032/6,737/13,830 epochs; 6 subjects, 19--24 test reps per subject-video); 612 test queries. \\
\SetCell[r=4]{l} Text
  & ZuCo 1
  & 726/104/208 sentences (7,759/1,117/2,237 epochs; 12 subjects, 1--2 test reps per subject-sentence); sentence-disjoint; 2,125 test queries. \\
  & ZuCo 2
  & 462/67/133 sentences (7,781/1,149/2,292 epochs; 18 subjects, 1--3 test reps per subject-sentence); sentence-disjoint; 2,038 test queries. \\
  & Chisco
  & 4,595/657/1,314 sentences (20,523/2,931/5,882 epochs; 5 subjects, 1--4 test reps per subject-sentence); sentence-disjoint; 5,779 test queries. \\
  & TMNRED
  & 180/26/52 sentences (8,240/1,255/2,446 epochs; 30 subjects, 1--2 test reps per subject-sentence); sentence-disjoint; 1,556 test queries. \\
\end{longtblr}

\begin{longtblr}[
  caption = {\textbf{EEG preprocessing.} Image statistics are fitted on the training split. All EEG-to-video datasets share encoder-specific normalization: EEGNet/EEGVid use a train-split z-score in the model; REVE uses a train-split z-score and $\pm15$ clamp in the model; LaBraM uses the released $\mu$V$/100$ input, implemented as volts scaled by $10^4$; LUNA applies a stateless per-trial, per-channel z-score over time in the encoder.},
  label = {tab:data_preprocessing},
]{
  width = \textwidth,
  colspec = {Q[l,wd=1.7cm] Q[l,wd=2.8cm] X[l]},
  colsep = 3pt,
  rowhead = 1,
  rows = {font=\scriptsize},
  row{1} = {font=\scriptsize\bfseries, halign=l, valign=m},
  column{1,2} = {valign=m},
  hline{1,Z} = {0.08em},
  hline{2,6,9} = {0.05em},
  rowsep = 0pt,
  stretch = 0.92,
}
Modality & Dataset & Preprocessing \\
\SetCell[r=4]{l} Image
  & Things EEG
  & 0.1--100 Hz band-pass; keep 63 electrodes. Epoch 0--1000 ms and baseline-correct over 200 ms pre-stimulus. Downsample to 250 Hz. Fit multivariate noise normalization on train; apply to train/test. \\
  & NOD-EEG
  & Use released cleaned continuous signal; no re-filtering. Drop HEO/VEO. Epoch $[-100,800]$ ms and baseline-correct over 100 ms pre-stimulus. Fit multivariate noise normalization on train; apply to train/test. \\
  & Grootswagers2019
  & Keep the online Cz reference. Apply a 0.1--100 Hz Hamming-window FIR band-pass. Epoch $[-100,1000]$ ms after the non-target and downsample to 250 Hz. Fit multivariate noise normalization on train; apply to train/test. \\
  & Grootswagers2025
  & Apply a 0.5--40 Hz band-pass and average reference. Interpolate flat channels and log-variance outliers with spherical splines; reject the 2\% largest peak-to-peak trials. Epoch $[-100,800]$ ms, downsample to 250 Hz, and fit multivariate noise normalization on train. \\
\SetCell[r=3]{l} Video
  & SEED-DV
  & Use the released continuous signal with its original reference. Keep 200 Hz and take 2 s from onset. \\
  & Smit2025
  & Apply a 0.1--100 Hz band-pass to the released 180-point epochs, which span $[-0.1,0.795]$ s relative to onset. Keep the full epoch at 200 Hz and zero-pad to 200 points; LUNA resamples to 256 Hz and zero-pads to 240 points. \\
  & EMD
  & Use upstream 0.1--40 Hz signal with Fz reference. Downsample to 200 Hz and take $[0.5,2.5]$ s relative to onset, aligned with the six target frames. \\
\SetCell[r=4]{l} Text
  & ZuCo 1
  & Use released artifact-cleaned continuous signal. GLIM: 128 Hz, truncate/zero-pad to 1,280 points (10 s); LUNA: resample to 256 Hz, truncate/zero-pad to 2,560 points (10 s); LaBraM/REVE: resample to 200 Hz, truncate/zero-pad to 2,000 points. Because the EEG encoder in EEG2Text is designed to consume one EEG feature vector per word, both EEG2Text-Enc. and the original EEG2Text system use a separate sequence of word-level EEG features. \\
  & ZuCo 2
  & Same preprocessing, acquisition, and cleaning pipeline as ZuCo 1, including encoder-specific rates and lengths. \\
  & Chisco
  & Use the released PREP/AutoReject/ICA derivative (1--250 Hz); apply an additional 100 Hz zero-phase low-pass before resampling, giving an effective 1--100 Hz band. Drop VEO/HEO/Trigger; retain 122 EEG channels; GLIM pads 122 to 128, other branches retain 122. GLIM: downsample to 128 Hz with polyphase anti-aliasing, truncate/zero-pad to 1,280 points; LUNA: downsample to 256 Hz with polyphase anti-aliasing, truncate/zero-pad to 2,560 points; LaBraM/REVE: 200 Hz, 2,000 points. \\
  & TMNRED
  & Reprocess from the raw BIDS EDFs rather than the released preprocessed derivatives: remove A1/A2, perform bad-channel rejection/interpolation, average reference, 0.5--80 Hz band-pass with a 50 Hz notch, ICA with ICLabel, and bad-trial rejection. Keep 30 EEG channels; GLIM pads 30 to 32, other branches retain 30. GLIM: downsample to 128 Hz with polyphase anti-aliasing, truncate/zero-pad to 1,280 points; LUNA: resample to 256 Hz with polyphase anti-aliasing, truncate/zero-pad to 2,560 points; LaBraM/REVE: 200 Hz, 2,000 points. \\
\end{longtblr}

\begin{longtblr}[
  caption = {\textbf{\emph{Unified} training recipes.} Complete systems evaluated in the \emph{original} setting are not included.},
  label = {tab:training_recipes},
]{
  width = \textwidth,
  colspec = {Q[l,wd=1.7cm] Q[l,wd=2.8cm] X[l]},
  colsep = 3pt,
  rowhead = 1,
  rows = {font=\scriptsize},
  row{1} = {font=\scriptsize\bfseries, halign=l, valign=m},
  column{1,2} = {valign=m},
  hline{1,Z} = {0.08em},
  hline{2,6,10} = {0.05em},
  rowsep = 0pt,
  stretch = 0.92,
}
Modality & Stage & Recipe \\
\SetCell[r=4]{l} Image
  & EEG encoder
  & 
  Train ATM-Enc. and ENIGMA-Enc. from scratch; initialize LaBraM/REVE/LUNA from official weights and fine-tune end to end. Regress to frozen CLIP ViT-H/14 embeddings with $0.9\,\mathcal{L}_{\mathrm{MSE}}+0.1\,\mathcal{L}_{\mathrm{CMC}}$, scaling the total loss by 10. AdamW, lr $3\times10^{-4}$ ($1\times10^{-4}$ for LUNA on Things EEG), batch 64, 40 epochs. \\
  & CLIP projection
  & Replace ATM's Diffusion Prior with $\mathrm{Linear}(1024,1024)$ into frozen CLIP image space. Optimize $\mathcal{L}_{\mathrm{MSE}}$ with Adam, lr $1\times10^{-3}$, batch 1024, 150 epochs; cosine decay with 500-step warmup. \\
  & Image generation
  & Frozen SDXL-Turbo + IP-Adapter (ViT-H), conditioned on the predicted CLIP embedding. Use 4 sampling steps, guidance 0, IP-Adapter scale 1, and 1 image/test condition. \\
  & Global setting
  & One global seed for splitting, initialization, data order, and generation noise. Retrieval reuses the encoder with a contrastive objective. \\
\SetCell[r=4]{l} Video
  & EEG encoder
  & Replace only the EEG2Video encoder (default EEG2Video-Enc.; alternatives LaBraM/REVE/LUNA/EEGVid temporal encoders); share other stages. Train encoder + projection head end to end toward frozen CLIP text embeddings; output $[B,77,768]$. Temporal features from encoder-specific windows are mean-pooled per clip before the projection head. $\mathcal{L}_{\mathrm{MSE}}$ with Adam, lr $5\times10^{-4}$, batch 32, 200 epochs, cosine annealing. \\
  & Latent adapter
  & Freeze stage-1 parameters; train only a per-token $\mathrm{Linear}(768,768)$ adapter. Adam, lr $5\times10^{-4}$, 150 epochs, 500-step warmup followed by cosine decay. \\
  & Video generation
  & Frozen SD 1.5 + AnimateDiff v2, conditioned on $[B,77,768]$. Use 25 steps, guidance 7.5, generate 16 frames, return 6. \\
  & Global setting
  & Train one parameter set per subject. Use one global seed for splitting, initialization, data order, and generation noise. \\
\SetCell[r=4]{l} Text
  & EEG encoder
  & 
GLIM with domain prompts disabled.
Use GLIM-Enc. as the default EEG encoder, with
EEG2Text-Enc., LaBraM, REVE, and LUNA as alternatives. GLIM-Enc. and EEG2Text-Enc. are randomly initialized, whereas LaBraM, REVE, and LUNA are initialized from released pretrained checkpoints. All EEG encoders are trained end to end. LaBraM applies a trainable linear projection and adaptive average pooling to 96 tokens. LUNA applies backbone LayerNorm, a trainable linear projection, and adaptive average pooling to 96 tokens. REVE applies a trainable linear projection, adaptive average pooling to 96 tokens, and, when enabled by the checkpoint, tokenwise L2 normalization scaled by 3. \\
  & EEG-text alignment
  & Cross-attention pooling compresses EEG and frozen text hidden states to single embeddings. Use symmetric in-batch contrastive alignment: mean cross-entropy over the cosine matrix in both directions. \\
  & Text decoder
  & Frozen encoder-decoder LM: Flan-T5-Large (English), mT0-Large (Chinese). Train with LM cross-entropy while freezing LM weights. Expand each trial to 8 rewritten variants; use at most 1 variant/sentence per batch. \\
  & Global setting
  & Joint training includes all subjects within each dataset under the fixed splits. Optimize equal-weight alignment + LM cross-entropy. Adam, zero weight decay, no schedule, effective batch 576, maximum 200 epochs; learning rate $1\times10^{-4}$, except REVE, which uses
$1\times10^{-5}$ across all four  EEG-to-text datasets. Select the lowest validation total loss; stop after 15 epochs without improvement greater than $1\times10^{-4}$. Use one global seed for splitting, initialization, data order, and noise realization. \\
\end{longtblr}

\raggedbottom
\section{Experimental Results}
\label{sec:experimental_results}

Tables~\ref{tab:raw_retrieval}--\ref{tab:raw_text_recon} give per-dataset retrieval and reconstruction results; Tables~\ref{tab:bootstrap_retrieval}--\ref{tab:bootstrap_text_lexical} report subject-level bootstrap estimates. Tables~\ref{tab:raw_retrieval_shuffled}--\ref{tab:raw_text_recon_shuffled} test whether predictions depend on correctly paired EEG, and Table~\ref{tab:raw_video_cmc} compares two Stage~I objectives for video reconstruction.

\subsection{Expanded Retrieval Results}
\label{subsec:expanded_retrieval_results}
The main-paper retrieval analysis and Figure~\ref{fig:retrieval} compare three checkpoint-initialized EEG foundation models with eight task-specific retrieval architectures. As a supplementary extension, we broaden the task-specific baseline pool by borrowing four encoder architectures from reconstruction methods: ATM-Enc., ENIGMA-Enc., EEGVid-Enc., and GLIM-Enc. All four are randomly initialized and trained for retrieval alongside the original models in Table~\ref{tab:raw_retrieval}. In the expanded comparison, a reconstruction-derived task-specific encoder exceeds the best foundation model in Top@1 on six of eleven datasets. The six datasets are Things EEG (ENIGMA-Enc., $62.000\%$ vs. LaBraM, $60.120\%$), NOD-EEG (ATM-Enc., $0.140\%$ vs. REVE, $0.110\%$), Grootswagers2019 (ATM-Enc., $35.495\%$ vs. LaBraM, $24.040\%$), ZuCo~1 (GLIM-Enc., $4.350\%$ vs. REVE, $3.640\%$), ZuCo~2 (GLIM-Enc., $8.180\%$ vs. LUNA, $7.830\%$), and TMNRED (GLIM-Enc., $3.470\%$ vs. REVE, $3.430\%$). Chisco is a Top@1 tie ($0.200\%$ for GLIM-Enc. and REVE), although GLIM-Enc. leads Top@5 ($1.190\%$ vs. $0.770\%$). These results show that pretraining does not guarantee that EEG foundation models outperform a broader set of task-specific encoders trained for retrieval.


\begin{longtblr}[
caption = {\textbf{Results for image, video, and text retrieval across all
datasets.} The three checkpoint-initialized EEG foundation models (\texttt{FM})
are compared with eight task-specific retrieval architectures from the
main-paper comparison and four additional task-specific encoder architectures
borrowed from reconstruction methods (ATM-Enc., ENIGMA-Enc., EEGVid-Enc.,
and GLIM-Enc.). All task-specific encoders are initialized from scratch
and trained for retrieval. Values are clean-input Top@1/Top@5 percentages. \emph{Dummy} ranks test
candidates by cosine similarity to the mean target embedding over the
training and validation sets, using the same ranking for every query.},
label = {tab:raw_retrieval},
]{
  width = \textwidth,
  colspec = {Q[l,wd=2.5cm] Q[l,wd=4.0cm] *{2}{X[c]}},
  colsep = 2pt,
  rowhead = 1,
  rows = {font=\scriptsize},
  row{1} = {font=\scriptsize\bfseries, halign=c, valign=m, abovesep=0.8pt, belowsep=0.8pt},
  column{1,2} = {valign=m},
  hline{1,Z} = {0.08em},
  hline{2} = {0.05em},
  rowsep = 0pt,
  stretch = 0.90,
}
Dataset & Baseline & \mbox{Top@1 $\uparrow$} & \mbox{Top@5 $\uparrow$} \\

\SetCell[r=16]{l} Things EEG & LaBraM (FM) & 60.120 & 89.500 \\*
 & REVE (FM) & 49.930 & 81.830 \\*
 & LUNA (FM) & 43.370 & 78.280 \\*
 & ShallowFBCSPNet & 15.680 & 41.820 \\*
 & Deep4Net & 33.200 & 66.330 \\*
 & EEGNet & 15.030 & 41.650 \\*
 & BDTCN & 1.600 & 7.770 \\*
 & ATCNet & 1.730 & 8.970 \\*
 & EEGConformer & 9.280 & 31.720 \\*
 & SimpleConvTimeAgg & 55.980 & 85.950 \\*
 & CTNet & 24.930 & 58.220 \\*
 & ATM-Enc. & 61.380 & 89.680 \\*
 & ENIGMA-Enc. & 62.000 & 90.100 \\*
 & GLIM-Enc. & 61.020 & 89.650 \\*
 & EEGVid-Enc. & 38.500 & 72.530 \\*
 & \emph{Dummy} & 0.500 & 2.500 \\
\hline

\SetCell[r=16]{l} NOD-EEG & LaBraM (FM) & 0.080 & 0.390 \\*
 & REVE (FM) & 0.110 & 0.460 \\*
 & LUNA (FM) & 0.050 & 0.170 \\*
 & ShallowFBCSPNet & 0.060 & 0.190 \\*
 & Deep4Net & 0.040 & 0.230 \\*
 & EEGNet & 0.050 & 0.270 \\*
 & BDTCN & 0.030 & 0.120 \\*
 & ATCNet & 0.010 & 0.080 \\*
 & EEGConformer & 0.050 & 0.200 \\*
 & SimpleConvTimeAgg & 0.070 & 0.360 \\*
 & CTNet & 0.080 & 0.360 \\*
 & ATM-Enc. & 0.140 & 0.600 \\*
 & ENIGMA-Enc. & 0.060 & 0.310 \\*
 & GLIM-Enc. & 0.090 & 0.430 \\*
 & EEGVid-Enc. & 0.060 & 0.360 \\*
 & \emph{Dummy} & 0.010 & 0.040 \\
\hline

\SetCell[r=16]{l} Grootswagers2019 & LaBraM (FM) & 24.040 & 58.830 \\*
 & REVE (FM) & 22.730 & 56.090 \\*
 & LUNA (FM) & 20.310 & 53.700 \\*
 & ShallowFBCSPNet & 14.220 & 40.100 \\*
 & Deep4Net & 22.600 & 56.560 \\*
 & EEGNet & 17.240 & 55.230 \\*
 & BDTCN & 2.730 & 13.850 \\*
 & ATCNet & 2.790 & 14.300 \\*
 & EEGConformer & 13.750 & 45.830 \\*
 & SimpleConvTimeAgg & 19.950 & 55.130 \\*
 & CTNet & 17.940 & 55.890 \\*
 & ATM-Enc. & 35.495 & 70.935 \\*
 & ENIGMA-Enc. & 27.945 & 64.400 \\*
 & GLIM-Enc. & 23.960 & 60.105 \\*
 & EEGVid-Enc. & 22.265 & 59.530 \\*
 & \emph{Dummy} & 2.500 & 12.500 \\
\hline

\SetCell[r=16]{l} Grootswagers2025 & LaBraM (FM) & 2.980 & 13.660 \\*
 & REVE (FM) & 2.680 & 12.760 \\*
 & LUNA (FM) & 2.680 & 12.500 \\*
 & ShallowFBCSPNet & 2.480 & 11.800 \\*
 & Deep4Net & 2.500 & 12.820 \\*
 & EEGNet & 2.740 & 13.340 \\*
 & BDTCN & 2.600 & 12.420 \\*
 & ATCNet & 2.360 & 12.360 \\*
 & EEGConformer & 2.640 & 12.820 \\*
 & SimpleConvTimeAgg & 2.620 & 12.340 \\*
 & CTNet & 2.600 & 13.520 \\*
 & ATM-Enc. & 2.280 & 12.760 \\*
 & ENIGMA-Enc. & 2.940 & 13.340 \\*
 & GLIM-Enc. & 2.580 & 12.960 \\*
 & EEGVid-Enc. & 2.560 & 13.040 \\*
 & \emph{Dummy} & 2.520 & 12.580 \\
\hline

\SetCell[r=16]{l} SEED-DV & LaBraM (FM) & 0.570 & 2.850 \\*
 & REVE (FM) & 1.100 & 4.800 \\*
 & LUNA (FM) & 0.610 & 2.460 \\*
 & ShallowFBCSPNet & 0.470 & 2.510 \\*
 & Deep4Net & 0.590 & 2.210 \\*
 & EEGNet & 0.600 & 2.570 \\*
 & BDTCN & 0.460 & 1.990 \\*
 & ATCNet & 0.390 & 1.770 \\*
 & EEGConformer & 0.790 & 2.950 \\*
 & SimpleConvTimeAgg & 0.710 & 2.950 \\*
 & CTNet & 0.680 & 2.690 \\*
 & ATM-Enc. & 0.580 & 2.880 \\*
 & ENIGMA-Enc. & 0.520 & 2.420 \\*
 & GLIM-Enc. & 0.730 & 3.230 \\*
 & EEGVid-Enc. & 0.670 & 2.920 \\*
 & \emph{Dummy} & 0.360 & 1.790 \\
\hline

\SetCell[r=16]{l} Smit2025 & LaBraM (FM) & 10.560 & 35.980 \\*
 & REVE (FM) & 12.230 & 40.030 \\*
 & LUNA (FM) & 6.250 & 24.620 \\*
 & ShallowFBCSPNet & 5.440 & 22.290 \\*
 & Deep4Net & 8.500 & 30.420 \\*
 & EEGNet & 4.550 & 18.570 \\*
 & BDTCN & 2.380 & 10.380 \\*
 & ATCNet & 2.080 & 9.620 \\*
 & EEGConformer & 4.610 & 19.760 \\*
 & SimpleConvTimeAgg & 7.440 & 27.030 \\*
 & CTNet & 7.620 & 27.830 \\*
 & ATM-Enc. & 12.090 & 39.370 \\*
 & ENIGMA-Enc. & 8.590 & 31.720 \\*
 & GLIM-Enc. & 9.240 & 33.140 \\*
 & EEGVid-Enc. & 8.350 & 28.040 \\*
 & \emph{Dummy} & 1.390 & 6.940 \\
\hline

\SetCell[r=16]{l} EMD & LaBraM (FM) & 9.260 & 32.350 \\*
 & REVE (FM) & 14.540 & 44.340 \\*
 & LUNA (FM) & 2.400 & 8.330 \\*
 & ShallowFBCSPNet & 7.240 & 25.490 \\*
 & Deep4Net & 6.750 & 22.060 \\*
 & EEGNet & 13.560 & 37.090 \\*
 & BDTCN & 2.720 & 11.490 \\*
 & ATCNet & 1.960 & 9.590 \\*
 & EEGConformer & 8.770 & 30.170 \\*
 & SimpleConvTimeAgg & 9.590 & 32.350 \\*
 & CTNet & 11.220 & 34.420 \\*
 & ATM-Enc. & 10.020 & 33.010 \\*
 & ENIGMA-Enc. & 10.350 & 30.940 \\*
 & GLIM-Enc. & 10.350 & 34.370 \\*
 & EEGVid-Enc. & 12.910 & 36.060 \\*
 & \emph{Dummy} & 0.980 & 4.900 \\
\hline

\SetCell[r=16]{l} ZuCo 1 & LaBraM (FM) & 1.600 & 7.330 \\*
 & REVE (FM) & 3.640 & 13.770 \\*
 & LUNA (FM) & 3.340 & 14.270 \\*
 & ShallowFBCSPNet & 0.820 & 3.840 \\*
 & Deep4Net & 0.880 & 4.450 \\*
 & EEGNet & 1.160 & 5.620 \\*
 & BDTCN & 1.110 & 5.040 \\*
 & ATCNet & 1.000 & 4.410 \\*
 & EEGConformer & 1.520 & 7.810 \\*
 & SimpleConvTimeAgg & 1.980 & 9.210 \\*
 & CTNet & 1.460 & 5.900 \\*
 & ATM-Enc. & 1.020 & 4.640 \\*
 & ENIGMA-Enc. & 1.070 & 4.600 \\*
 & GLIM-Enc. & 4.350 & 17.820 \\*
 & EEGVid-Enc. & 0.880 & 4.170 \\*
 & \emph{Dummy} & 0.470 & 2.310 \\
\hline

\SetCell[r=16]{l} ZuCo 2 & LaBraM (FM) & 2.420 & 10.550 \\*
 & REVE (FM) & 3.750 & 15.370 \\*
 & LUNA (FM) & 7.830 & 25.400 \\*
 & ShallowFBCSPNet & 4.250 & 16.900 \\*
 & Deep4Net & 1.060 & 6.530 \\*
 & EEGNet & 2.000 & 8.930 \\*
 & BDTCN & 1.600 & 8.190 \\*
 & ATCNet & 1.280 & 7.020 \\*
 & EEGConformer & 4.300 & 18.060 \\*
 & SimpleConvTimeAgg & 4.330 & 17.190 \\*
 & CTNet & 2.060 & 10.570 \\*
 & ATM-Enc. & 1.440 & 6.430 \\*
 & ENIGMA-Enc. & 1.600 & 6.220 \\*
 & GLIM-Enc. & 8.180 & 28.490 \\*
 & EEGVid-Enc. & 1.230 & 6.120 \\*
 & \emph{Dummy} & 0.340 & 3.240 \\
\hline

\SetCell[r=16]{l} Chisco & LaBraM (FM) & 0.090 & 0.400 \\*
 & REVE (FM) & 0.200 & 0.770 \\*
 & LUNA (FM) & 0.140 & 0.580 \\*
 & ShallowFBCSPNet & 0.120 & 0.650 \\*
 & Deep4Net & 0.120 & 0.530 \\*
 & EEGNet & 0.050 & 0.310 \\*
 & BDTCN & 0.120 & 0.580 \\*
 & ATCNet & 0.060 & 0.380 \\*
 & EEGConformer & 0.180 & 0.770 \\*
 & SimpleConvTimeAgg & 0.090 & 0.390 \\*
 & CTNet & 0.130 & 0.470 \\*
 & ATM-Enc. & 0.090 & 0.400 \\*
 & ENIGMA-Enc. & 0.070 & 0.400 \\*
 & GLIM-Enc. & 0.200 & 1.190 \\*
 & EEGVid-Enc. & 0.050 & 0.350 \\*
 & \emph{Dummy} & 0.090 & 0.420 \\
\hline

\SetCell[r=16]{l} TMNRED & LaBraM (FM) & 3.300 & 14.630 \\*
 & REVE (FM) & 3.430 & 15.470 \\*
 & LUNA (FM) & 2.740 & 13.690 \\*
 & ShallowFBCSPNet & 2.810 & 13.020 \\*
 & Deep4Net & 3.060 & 13.450 \\*
 & EEGNet & 3.130 & 14.290 \\*
 & BDTCN & 2.160 & 10.000 \\*
 & ATCNet & 1.950 & 10.580 \\*
 & EEGConformer & 2.720 & 13.280 \\*
 & SimpleConvTimeAgg & 2.890 & 14.500 \\*
 & CTNet & 3.150 & 12.900 \\*
 & ATM-Enc. & 2.930 & 15.250 \\*
 & ENIGMA-Enc. & 2.570 & 12.640 \\*
 & GLIM-Enc. & 3.470 & 15.300 \\*
 & EEGVid-Enc. & 3.340 & 14.890 \\*
 & \emph{Dummy} & 1.930 & 9.640 \\

\end{longtblr}

\subsection{Reconstruction Results}
\label{subsec:reconstruction_results}
Tables~\ref{tab:raw_image_recon}--\ref{tab:raw_text_recon} report
image, video, and text reconstruction under the \emph{original} and
\emph{unified} evaluation settings.

\begin{longtblr}[
  caption = {\textbf{Raw results for image reconstruction.} For task-specific EEG models, \texttt{Enc.} denotes the EEG encoder evaluated in \emph{unified}, while the unsuffixed name denotes the complete system evaluated in \emph{original}. EEG foundation models supply EEG encoders for \emph{unified}. Clean results are shown on the first row and noisy results on the following row. \emph{Dummy} is the pixelwise mean training image and is reported once because its output is input-independent. LUNA on Things EEG uses an encoder learning rate of $1\times10^{-4}$. Values are reported as clean/noisy.},
  label = {tab:raw_image_recon},
]{
  width = \textwidth,
  colspec = {Q[l,wd=2.5cm] Q[l,wd=2.0cm] *{7}{X[c]}},
  colsep = 2pt,
  rowhead = 2,
  rows = {font=\scriptsize},
  row{1,2} = {font=\tiny\bfseries, halign=c, valign=m, abovesep=0.8pt, belowsep=0.8pt},
  column{1,2} = {valign=m},
  hline{1,Z} = {0.08em},
  hline{3} = {0.05em},
  rowsep = 0pt,
  stretch = 0.90,
}
\SetCell[r=2]{c} Dataset & \SetCell[r=2]{c} Baseline & \SetCell[r=2]{c} \mbox{PixCorr $\uparrow$} & \SetCell[r=2]{c} \mbox{SSIM $\uparrow$} & \SetCell[c=4]{c} \mbox{2-way Identification $\uparrow$} & & & & \SetCell[r=2]{c} \mbox{SwAV $\downarrow$} \\ & & & & AlexNet-2 & AlexNet-5 & Inception & CLIP & \\
\SetCell[r=17]{l} Things EEG & \SetCell[r=2]{l} LaBraM & 0.017/ & 0.211/ & 0.707/ & 0.795/ & 0.677/ & 0.725/ & 0.590/ \\*
 &  & -0.021 & 0.281 & 0.503 & 0.501 & 0.508 & 0.501 & 0.665 \\*
 & \SetCell[r=2]{l} REVE & 0.011/ & 0.211/ & 0.693/ & 0.785/ & 0.674/ & 0.716/ & 0.600/ \\*
 &  & -0.013 & 0.276 & 0.493 & 0.496 & 0.506 & 0.495 & 0.674 \\*
 & \SetCell[r=2]{l} LUNA & 0.001/ & 0.220/ & 0.549/ & 0.608/ & 0.569/ & 0.572/ & 0.632/ \\*
 &  & 0.003 & 0.227 & 0.504 & 0.498 & 0.511 & 0.502 & 0.646 \\*
 & \SetCell[r=2]{l} ATM & 0.136/ & 0.371/ & 0.648/ & 0.676/ & 0.575/ & 0.624/ & 0.634/ \\*
 &  & 0.109 & 0.374 & 0.525 & 0.512 & 0.489 & 0.508 & 0.649 \\*
 & \SetCell[r=2]{l} ENIGMA & 0.040/ & 0.260/ & 0.852/ & 0.927/ & 0.810/ & 0.853/ & 0.541/ \\*
 &  & -0.002 & 0.256 & 0.490 & 0.502 & 0.509 & 0.475 & 0.705 \\*
 & \SetCell[r=2]{l} AVDE & 0.055/ & 0.149/ & 0.716/ & 0.815/ & 0.668/ & 0.720/ & 0.617/ \\*
 &  & 0.033 & 0.279 & 0.521 & 0.546 & 0.475 & 0.493 & 0.659 \\*
 & \SetCell[r=2]{l} ATM-Enc. & 0.014/ & 0.219/ & 0.718/ & 0.821/ & 0.699/ & 0.739/ & 0.571/ \\*
 &  & -0.024 & 0.297 & 0.493 & 0.498 & 0.500 & 0.498 & 0.651 \\*
 & \SetCell[r=2]{l} ENIGMA-Enc. & 0.011/ & 0.225/ & 0.682/ & 0.783/ & 0.679/ & 0.702/ & 0.578/ \\*
 &  & -0.018 & 0.284 & 0.496 & 0.494 & 0.497 & 0.500 & 0.661 \\*
 & \emph{Dummy} & 0.107 & 0.385 & 0.500 & 0.500 & 0.500 & 0.500 & 0.648 \\
\hline
\SetCell[r=17]{l} NOD-EEG & \SetCell[r=2]{l} LaBraM & -0.022/ & 0.145/ & 0.499/ & 0.499/ & 0.501/ & 0.503/ & 0.658/ \\*
 &  & -0.024 & 0.142 & 0.501 & 0.499 & 0.499 & 0.496 & 0.660 \\*
 & \SetCell[r=2]{l} REVE & -0.022/ & 0.144/ & 0.505/ & 0.521/ & 0.504/ & 0.523/ & 0.658/ \\*
 &  & -0.023 & 0.143 & 0.501 & 0.503 & 0.499 & 0.501 & 0.660 \\*
 & \SetCell[r=2]{l} LUNA & -0.021/ & 0.147/ & 0.500/ & 0.500/ & 0.500/ & 0.500/ & 0.653/ \\*
 &  & -0.021 & 0.147 & 0.500 & 0.500 & 0.501 & 0.500 & 0.652 \\*
 & \SetCell[r=2]{l} ATM & 0.062/ & 0.336/ & 0.511/ & 0.499/ & 0.503/ & 0.498/ & 0.668/ \\*
 &  & 0.003 & 0.335 & 0.503 & 0.509 & 0.487 & 0.498 & 0.660 \\*
 & \SetCell[r=2]{l} ENIGMA & -0.004/ & 0.156/ & 0.524/ & 0.563/ & 0.486/ & 0.531/ & 0.691/ \\*
 &  & 0.009 & 0.153 & 0.517 & 0.499 & 0.495 & 0.502 & 0.725 \\*
 & \SetCell[r=2]{l} AVDE & -0.010/ & 0.154/ & 0.514/ & 0.525/ & 0.486/ & 0.506/ & 0.684/ \\*
 &  & -0.012 & 0.166 & 0.476 & 0.489 & 0.524 & 0.504 & 0.669 \\*
 & \SetCell[r=2]{l} ATM-Enc. & -0.023/ & 0.138/ & 0.512/ & 0.555/ & 0.514/ & 0.574/ & 0.659/ \\*
 &  & -0.028 & 0.144 & 0.500 & 0.503 & 0.501 & 0.497 & 0.674 \\*
 & \SetCell[r=2]{l} ENIGMA-Enc. & -0.021/ & 0.146/ & 0.519/ & 0.569/ & 0.515/ & 0.576/ & 0.660/ \\*
 &  & -0.004 & 0.157 & 0.505 & 0.507 & 0.498 & 0.504 & 0.713 \\*
 & \emph{Dummy} & 0.054 & 0.348 & 0.500 & 0.500 & 0.500 & 0.500 & 0.663 \\
\hline
\SetCell[r=17]{l} Grootswagers2019 & \SetCell[r=2]{l} LaBraM & 0.131/ & 0.098/ & 0.665/ & 0.705/ & 0.642/ & 0.660/ & 0.534/ \\*
 &  & 0.161 & 0.094 & 0.482 & 0.491 & 0.525 & 0.498 & 0.565 \\*
 & \SetCell[r=2]{l} REVE & 0.168/ & 0.100/ & 0.619/ & 0.651/ & 0.620/ & 0.613/ & 0.538/ \\*
 &  & 0.157 & 0.098 & 0.500 & 0.498 & 0.495 & 0.503 & 0.565 \\*
 & \SetCell[r=2]{l} LUNA & 0.260/ & 0.102/ & 0.540/ & 0.541/ & 0.511/ & 0.533/ & 0.468/ \\*
 &  & 0.260 & 0.103 & 0.514 & 0.506 & 0.497 & 0.504 & 0.457 \\*
 & \SetCell[r=2]{l} ATM & 0.538/ & 0.161/ & 0.713/ & 0.524/ & 0.611/ & 0.490/ & 0.650/ \\*
 &  & 0.469 & 0.161 & 0.571 & 0.511 & 0.650 & 0.497 & 0.644 \\*
 & \SetCell[r=2]{l} ENIGMA & 0.106/ & 0.087/ & 0.687/ & 0.716/ & 0.682/ & 0.621/ & 0.588/ \\*
 &  & 0.061 & 0.060 & 0.508 & 0.553 & 0.445 & 0.455 & 0.761 \\*
 & \SetCell[r=2]{l} AVDE & 0.215/ & 0.311/ & 0.692/ & 0.758/ & 0.640/ & 0.666/ & 0.455/ \\*
 &  & 0.194 & 0.384 & 0.558 & 0.526 & 0.426 & 0.490 & 0.509 \\*
 & \SetCell[r=2]{l} ATM-Enc. & 0.268/ & 0.114/ & 0.568/ & 0.566/ & 0.539/ & 0.566/ & 0.432/ \\*
 &  & 0.241 & 0.104 & 0.491 & 0.503 & 0.514 & 0.487 & 0.476 \\*
 & \SetCell[r=2]{l} ENIGMA-Enc. & 0.276/ & 0.112/ & 0.559/ & 0.552/ & 0.529/ & 0.551/ & 0.445/ \\*
 &  & 0.140 & 0.092 & 0.482 & 0.501 & 0.482 & 0.495 & 0.575 \\*
 & \emph{Dummy} & 0.492 & 0.146 & 0.500 & 0.500 & 0.500 & 0.500 & 0.667 \\
\hline
\SetCell[r=17]{l} Grootswagers2025 & \SetCell[r=2]{l} LaBraM & 0.236/ & 0.104/ & 0.500/ & 0.501/ & 0.499/ & 0.500/ & 0.453/ \\*
 &  & 0.240 & 0.103 & 0.501 & 0.500 & 0.499 & 0.500 & 0.451 \\*
 & \SetCell[r=2]{l} REVE & 0.241/ & 0.103/ & 0.499/ & 0.499/ & 0.498/ & 0.499/ & 0.455/ \\*
 &  & 0.252 & 0.099 & 0.499 & 0.499 & 0.498 & 0.501 & 0.457 \\*
 & \SetCell[r=2]{l} LUNA & 0.245/ & 0.102/ & 0.500/ & 0.500/ & 0.500/ & 0.500/ & 0.457/ \\*
 &  & 0.244 & 0.103 & 0.500 & 0.500 & 0.500 & 0.500 & 0.457 \\*
 & \SetCell[r=2]{l} ATM & 0.412/ & 0.119/ & 0.503/ & 0.496/ & 0.502/ & 0.506/ & 0.656/ \\*
 &  & 0.414 & 0.119 & 0.498 & 0.496 & 0.507 & 0.497 & 0.657 \\*
 & \SetCell[r=2]{l} ENIGMA & 0.051/ & 0.060/ & 0.519/ & 0.497/ & 0.466/ & 0.496/ & 0.746/ \\*
 &  & 0.103 & 0.070 & 0.509 & 0.500 & 0.491 & 0.499 & 0.722 \\*
 & \SetCell[r=2]{l} AVDE & 0.145/ & 0.340/ & 0.502/ & 0.487/ & 0.473/ & 0.500/ & 0.504/ \\*
 &  & 0.166 & 0.372 & 0.476 & 0.497 & 0.478 & 0.494 & 0.490 \\*
 & \SetCell[r=2]{l} ATM-Enc. & 0.238/ & 0.102/ & 0.500/ & 0.499/ & 0.500/ & 0.501/ & 0.456/ \\*
 &  & 0.244 & 0.102 & 0.502 & 0.500 & 0.501 & 0.496 & 0.453 \\*
 & \SetCell[r=2]{l} ENIGMA-Enc. & 0.137/ & 0.094/ & 0.503/ & 0.503/ & 0.500/ & 0.501/ & 0.548/ \\*
 &  & 0.059 & 0.079 & 0.501 & 0.503 & 0.503 & 0.506 & 0.640 \\*
 & \emph{Dummy} & 0.467 & 0.143 & 0.500 & 0.500 & 0.500 & 0.500 & 0.680 \\
\end{longtblr}

\begin{longtblr}[
  caption = {\textbf{Raw results for video reconstruction.}
  For task-specific EEG models, \texttt{Enc.} denotes the EEG encoder evaluated in \emph{unified}, while the unsuffixed name denotes the complete system evaluated in \emph{original}. EEG foundation models supply EEG encoders for \emph{unified}. Clean results are shown on the first row and noisy results on the following row, with noisy-input evaluations covering all subjects and the full test set. \emph{Dummy} uses pixelwise training-frame averages to construct a fixed video and is reported once because its output is input-independent. Semantic scores accept the reference classifier's top-three classes; Hue-pcc uses hue cosine similarity. See Appendix~\ref{sec:metrics} for the exact computation and chance rates. Values are reported as clean/noisy},
  label = {tab:raw_video_recon},
]{
  width = \textwidth,
  colspec = {Q[l,wd=2.0cm] Q[l,wd=2.8cm] *{7}{X[c]}},
  colsep = 2pt,
  rowhead = 1,
  rows = {font=\scriptsize},
  row{1} = {font=\tiny\bfseries, halign=c, valign=m, abovesep=0.8pt, belowsep=0.8pt},
  column{1,2} = {valign=m},
  hline{1,Z} = {0.08em},
  hline{2} = {0.05em},
  rowsep = 0pt,
  stretch = 0.90,
}
Dataset & Baseline
& \shortstack{Video\\2-way $\uparrow$}
& \shortstack{Video\\40-way $\uparrow$}
& \shortstack{Frame\\2-way $\uparrow$}
& \shortstack{Frame\\40-way $\uparrow$}
& \mbox{SSIM $\uparrow$}
& \mbox{PSNR $\uparrow$}
& \mbox{Hue-pcc $\uparrow$} \\

\SetCell[r=15]{l} SEED-DV
& \SetCell[r=2]{l} LaBraM
& 0.769/ & 0.089/ & 0.699/ & 0.085/ & 0.261/ & 8.209/ & 0.737/ \\*
& & 0.761 & 0.090 & 0.692 & 0.078 & 0.260 & 8.253 & 0.742 \\*

& \SetCell[r=2]{l} REVE
& 0.769/ & 0.092/ & 0.711/ & 0.093/ & 0.260/ & 8.214/ & 0.742/ \\*
& & 0.766 & 0.088 & 0.703 & 0.084 & 0.263 & 8.149 & 0.735 \\*

& \SetCell[r=2]{l} LUNA
& 0.766/ & 0.088/ & 0.714/ & 0.094/ & 0.258/ & 8.226/ & 0.734/ \\*
& & 0.767 & 0.094 & 0.699 & 0.081 & 0.245 & 8.045 & 0.715 \\*

& \SetCell[r=2]{l} EEG2Video
& 0.746/ & 0.126/ & 0.757/ & 0.111/ & 0.258/ & 8.287/ & 0.638/ \\*
& & 0.727 & 0.071 & 0.683 & 0.063 & 0.258 & 7.392 & 0.517 \\*

& \SetCell[r=2]{l} EEGVid
& 0.791/ & 0.141/ & 0.708/ & 0.092/ & 0.243/ & 8.628/ & 0.727/ \\*
& & 0.791 & 0.142 & 0.708 & 0.092 & 0.243 & 8.628 & 0.727 \\*

& \SetCell[r=2]{l} EEG2Video-Enc.
& 0.763/ & 0.097/ & 0.723/ & 0.102/ & 0.261/ & 8.277/ & 0.740/ \\*
& & 0.760 & 0.089 & 0.707 & 0.084 & 0.262 & 8.270 & 0.765 \\*

& \SetCell[r=2]{l} EEGVid-Enc.
& 0.774/ & 0.102/ & 0.712/ & 0.095/ & 0.253/ & 8.208/ & 0.731/ \\*
& & 0.772 & 0.104 & 0.709 & 0.090 & 0.251 & 8.205 & 0.731 \\*
 & \emph{Dummy} & 0.771 & 0.126 & 0.682 & 0.032 & 0.420 & 11.372 & 0.823 \\
\hline

\SetCell[r=15]{l} Smit2025
& \SetCell[r=2]{l} LaBraM
& 0.812/ & 0.230/ & 0.906/ & 0.270/ & 0.229/ & 4.896/ & 0.528/ \\*
& & 0.824 & 0.229 & 0.903 & 0.262 & 0.228 & 4.896 & 0.527 \\*

& \SetCell[r=2]{l} REVE
& 0.822/ & 0.206/ & 0.904/ & 0.278/ & 0.221/ & 4.895/ & 0.541/ \\*
& & 0.794 & 0.176 & 0.886 & 0.236 & 0.208 & 4.866 & 0.526 \\*

& \SetCell[r=2]{l} LUNA
& 0.815/ & 0.192/ & 0.902/ & 0.273/ & 0.224/ & 4.880/ & 0.527/ \\*
& & 0.799 & 0.168 & 0.897 & 0.263 & 0.226 & 4.884 & 0.516 \\*

& \SetCell[r=2]{l} EEG2Video
& 0.897/ & 0.308/ & 0.889/ & 0.284/ & 0.138/ & 12.584/ & 0.561/ \\*
& & 0.898 & 0.313 & 0.889 & 0.286 & 0.138 & 12.584 & 0.561 \\*

& \SetCell[r=2]{l} EEGVid
& 0.962/ & 0.569/ & 0.977/ & 0.643/ & 0.699/ & 14.409/ & 0.627/ \\*
& & 0.961 & 0.571 & 0.977 & 0.643 & 0.699 & 14.409 & 0.627 \\*

& \SetCell[r=2]{l} EEG2Video-Enc.
& 0.798/ & 0.172/ & 0.898/ & 0.259/ & 0.221/ & 4.911/ & 0.539/ \\*
& & 0.784 & 0.145 & 0.883 & 0.234 & 0.210 & 4.919 & 0.538 \\*

& \SetCell[r=2]{l} EEGVid-Enc.
& 0.806/ & 0.177/ & 0.899/ & 0.264/ & 0.221/ & 4.903/ & 0.530/ \\*
& & 0.798 & 0.159 & 0.897 & 0.266 & 0.219 & 4.909 & 0.531 \\*
 & \emph{Dummy} & 0.978 & 0.720 & 0.988 & 0.786 & 0.768 & 17.202 & 0.699 \\
\hline

\SetCell[r=15]{l} EMD
& \SetCell[r=2]{l} LaBraM
& 0.749/ & 0.087/ & 0.795/ & 0.130/ & 0.174/ & 5.366/ & 0.585/ \\*
& & 0.753 & 0.077 & 0.783 & 0.113 & 0.175 & 5.364 & 0.582 \\*

& \SetCell[r=2]{l} REVE
& 0.747/ & 0.093/ & 0.782/ & 0.131/ & 0.176/ & 5.412/ & 0.608/ \\*
& & 0.756 & 0.083 & 0.778 & 0.114 & 0.177 & 5.421 & 0.608 \\*

& \SetCell[r=2]{l} LUNA
& 0.752/ & 0.085/ & 0.780/ & 0.126/ & 0.172/ & 5.367/ & 0.588/ \\*
& & 0.763 & 0.100 & 0.769 & 0.116 & 0.172 & 5.417 & 0.588 \\*

& \SetCell[r=2]{l} EEG2Video
& 0.710/ & 0.051/ & 0.789/ & 0.113/ & 0.226/ & 3.977/ & 0.647/ \\*
& & 0.710 & 0.051 & 0.789 & 0.113 & 0.226 & 3.977 & 0.647 \\*

& \SetCell[r=2]{l} EEGVid
& 0.788/ & 0.124/ & 0.784/ & 0.133/ & 0.168/ & 6.427/ & 0.629/ \\*
& & 0.797 & 0.137 & 0.786 & 0.133 & 0.167 & 6.429 & 0.626 \\*

& \SetCell[r=2]{l} EEG2Video-Enc.
& 0.765/ & 0.094/ & 0.776/ & 0.116/ & 0.165/ & 5.344/ & 0.587/ \\*
& & 0.753 & 0.089 & 0.765 & 0.112 & 0.165 & 5.393 & 0.608 \\*

& \SetCell[r=2]{l} EEGVid-Enc.
& 0.765/ & 0.096/ & 0.794/ & 0.143/ & 0.176/ & 5.368/ & 0.591/ \\*
& & 0.772 & 0.092 & 0.785 & 0.130 & 0.176 & 5.403 & 0.587 \\*
 & \emph{Dummy} & 0.732 & 0.068 & 0.770 & 0.111 & 0.265 & 7.554 & 0.689 \\
\end{longtblr}

\begin{longtblr}[
  caption = {\textbf{Raw results for text reconstruction.} For task-specific EEG models, \texttt{Enc.} denotes the EEG encoder evaluated in \emph{unified}, while the unsuffixed name denotes the complete system evaluated in \emph{original}. EEG foundation models supply EEG encoders for \emph{unified}. Training includes all subjects within each dataset. BLEU-1/2 use eight rewritten references per sample (MTV). Clean results are shown on the first row and noisy results on the following row. \emph{Dummy} is the training sentence nearest the mean training-sentence embedding by cosine similarity and is reported once because its output is input-independent. A dash (-) denotes an unavailable result; the \emph{original} text reconstruction systems are unavailable on the Chinese datasets because their generators do not support Chinese generation. Values are reported as clean/noisy},
  label = {tab:raw_text_recon},
]{
  width = \textwidth,
  colspec = {Q[l,wd=1.25cm] Q[l,wd=1.85cm] *{6}{X[c]} X[1.4,c] *{4}{X[c]}},
  colsep = 0pt,
  rowhead = 2,
  rows = {font=\tiny},
  row{1,2} = {font=\tiny\bfseries, halign=c, valign=m, abovesep=0.6pt, belowsep=0.6pt},
  column{1,2} = {valign=m},
  hline{1,Z} = {0.08em},
  hline{3} = {0.05em},
  rowsep = 0pt,
  stretch = 0.84,
}
\SetCell[r=2]{c} Dataset
& \SetCell[r=2]{c} Baseline
& \SetCell[c=2]{c} Lexical Overlap
&
& \SetCell[c=5]{c} N-way / Recall
&
&
&
&
& \SetCell[c=3]{c} Diversity
&
&
& \SetCell[c=1]{c} Dist. \\

&
&
\mbox{BLEU-1 $\uparrow$}
& \mbox{BLEU-2 $\uparrow$}
& \mbox{2-way $\uparrow$}
& \mbox{4-way $\uparrow$}
& \mbox{10-way $\uparrow$}
& \mbox{24-way $\uparrow$}
& \mbox{C.RECALL $\uparrow$}
& \mbox{DIST-1 $\uparrow$}
& \mbox{DIST-2 $\uparrow$}
& \mbox{H.ENT $\uparrow$}
& \mbox{FD $\downarrow$} \\

\SetCell[r=17]{l} ZuCo 1
& \SetCell[r=2]{l} LaBraM
& 0.229/
& 0.073/
& 0.546/
& 0.290/
& 0.117/
& 0.048/
& 0.008/
& 0.125/
& 0.384/
& 4.564/
& 0.596/ \\*

&
&
0.018
& 0.002
& 0.490
& 0.242
& 0.096
& 0.041
& 0.000
& 0.034
& 0.088
& 6.124
& 1.140 \\*

&
\SetCell[r=2]{l} REVE
& 0.305/
& 0.122/
& 0.509/
& 0.259/
& 0.109/
& 0.050/
& 0.012/
& 0.016/
& 0.036/
& 0.330/
& 1.189/ \\*

&
&
0.162
& 0.039
& 0.502
& 0.251
& 0.098
& 0.041
& 0.013
& 0.036
& 0.110
& 5.596
& 0.838 \\*

&
\SetCell[r=2]{l} LUNA
& 0.256/
& 0.093/
& 0.599/
& 0.345/
& 0.155/
& 0.069/
& 0.012/
& 0.118/
& 0.355/
& 4.221/
& 0.620/ \\*

&
&
0.155
& 0.026
& 0.499
& 0.250
& 0.102
& 0.043
& 0.005
& 0.057
& 0.209
& 6.648
& 0.808 \\*

&
\SetCell[r=2]{l} EEG2Text
& 0.150/
& 0.016/
& 0.502/
& 0.251/
& 0.099/
& 0.040/
& 0.004/
& 0.007/
& 0.017/
& 0.010/
& 1.470/ \\*

&
&
0.158
& 0.026
& 0.499
& 0.247
& 0.097
& 0.041
& 0.004
& 0.015
& 0.033
& 0.148
& 1.434 \\*

&
\SetCell[r=2]{l} GLIM
& 0.155/
& 0.036/
& 0.556/
& 0.306/
& 0.131/
& 0.055/
& 0.007/
& 0.106/
& 0.283/
& 6.273/
& 0.694/ \\*

&
&
0.132
& 0.019
& 0.501
& 0.252
& 0.103
& 0.046
& 0.009
& 0.043
& 0.100
& 1.520
& 1.183 \\*

&
\SetCell[r=2]{l} R-EEG2Text
& 0.128/
& 0.024/
& 0.667/
& 0.410/
& 0.191/
& 0.089/
& 0.022/
& 0.061/
& 0.183/
& 7.118/
& 0.726/ \\*

&
&
0.142
& 0.037
& 0.500
& 0.249
& 0.099
& 0.041
& 0.015
& 0.002
& 0.003
& 0.045
& 1.702 \\*

&
\SetCell[r=2]{l} EEG2Text-Enc.
& 0.066/
& 0.017/
& 0.510/
& 0.261/
& 0.112/
& 0.054/
& 0.003/
& 0.010/
& 0.027/
& 1.963/
& 11.947/ \\*

&
&
0.024
& 0.002
& 0.502
& 0.251
& 0.099
& 0.043
& 0.000
& 0.016
& 0.042
& 3.049
& 10.181 \\*

&
\SetCell[r=2]{l} GLIM-Enc.
& 0.296/
& 0.141/
& 0.711/
& 0.458/
& 0.218/
& 0.097/
& 0.018/
& 0.092/
& 0.257/
& 5.234/
& 0.624/ \\*

&
&
0.181
& 0.045
& 0.499
& 0.247
& 0.100
& 0.043
& 0.006
& 0.057
& 0.171
& 4.822
& 0.764 \\*

&
\emph{Dummy}
& 0.103
& 0.022
& 0.500
& 0.250
& 0.100
& 0.042
& 0.013
& 0.001
& 0.001
& 0.000
& 1.643 \\

\hline

\SetCell[r=17]{l} ZuCo 2
& \SetCell[r=2]{l} LaBraM
& 0.265/
& 0.093/
& 0.505/
& 0.255/
& 0.105/
& 0.049/
& 0.004/
& 0.007/
& 0.020/
& 0.283/
& 1.150/ \\*

&
&
0.000
& 0.000
& 0.500
& 0.250
& 0.100
& 0.042
& 0.000
& 0.021
& 0.024
& 0.918
& 1.973 \\*

&
\SetCell[r=2]{l} REVE
& 0.323/
& 0.130/
& 0.495/
& 0.249/
& 0.100/
& 0.042/
& 0.002/
& 0.008/
& 0.016/
& 0.294/
& 1.369/ \\*

&
&
0.188
& 0.061
& 0.508
& 0.249
& 0.101
& 0.045
& 0.010
& 0.017
& 0.043
& 3.610
& 0.191 \\*

&
\SetCell[r=2]{l} LUNA
& 0.295/
& 0.119/
& 0.514/
& 0.264/
& 0.108/
& 0.045/
& 0.006/
& 0.005/
& 0.009/
& 0.183/
& 1.348/ \\*

&
&
0.241
& 0.033
& 0.498
& 0.246
& 0.097
& 0.040
& 0.011
& 0.003
& 0.008
& 0.019
& 1.332 \\*

&
\SetCell[r=2]{l} EEG2Text
& 0.230/
& 0.065/
& 0.502/
& 0.252/
& 0.099/
& 0.042/
& 0.008/
& 0.014/
& 0.036/
& 0.929/
& 1.259/ \\*

&
&
0.221
& 0.063
& 0.500
& 0.248
& 0.098
& 0.038
& 0.008
& 0.029
& 0.071
& 1.012
& 1.220 \\*

&
\SetCell[r=2]{l} GLIM
& 0.309/
& 0.132/
& 0.579/
& 0.335/
& 0.159/
& 0.075/
& 0.024/
& 0.012/
& 0.033/
& 1.514/
& 0.946/ \\*

&
&
0.259
& 0.088
& 0.489
& 0.241
& 0.099
& 0.041
& 0.002
& 0.018
& 0.050
& 1.465
& 1.160 \\*

&
\SetCell[r=2]{l} R-EEG2Text
& 0.130/
& 0.029/
& 0.591/
& 0.357/
& 0.185/
& 0.098/
& 0.033/
& 0.055/
& 0.178/
& 7.185/
& 0.745/ \\*

&
&
0.123
& 0.023
& 0.499
& 0.253
& 0.100
& 0.042
& 0.001
& 0.002
& 0.004
& 0.624
& 1.622 \\*

&
\SetCell[r=2]{l} EEG2Text-Enc.
& 0.078/
& 0.009/
& 0.501/
& 0.251/
& 0.102/
& 0.045/
& 0.003/
& 0.045/
& 0.153/
& 3.651/
& 9.920/ \\*

&
&
0.018
& 0.004
& 0.492
& 0.246
& 0.098
& 0.042
& 0.000
& 0.021
& 0.047
& 2.383
& 14.046 \\*

&
\SetCell[r=2]{l} GLIM-Enc.
& 0.246/
& 0.095/
& 0.569/
& 0.336/
& 0.162/
& 0.077/
& 0.012/
& 0.009/
& 0.032/
& 1.510/
& 0.898/ \\*

&
&
0.219
& 0.080
& 0.497
& 0.246
& 0.099
& 0.042
& 0.003
& 0.004
& 0.012
& 0.214
& 1.177 \\*

&
\emph{Dummy}
& 0.201
& 0.070
& 0.500
& 0.250
& 0.100
& 0.042
& 0.002
& 0.001
& 0.001
& 0.000
& 1.540 \\

\hline

\SetCell[r=17]{l} Chisco
& \SetCell[r=2]{l} LaBraM
& 0.197/
& 0.013/
& 0.500/
& 0.250/
& 0.100/
& 0.042/
& 0.020/
& 0.001/
& 0.001/
& 0.236/
& 0.723/ \\*
&
&
0.147
& 0.005
& 0.500
& 0.249
& 0.100
& 0.042
& 0.012
& 0.001
& 0.002
& 0.076
& 0.752 \\*
&
\SetCell[r=2]{l} REVE
& 0.087/
& 0.022/
& 0.500/
& 0.253/
& 0.099/
& 0.042/
& 0.013/
& 0.006/
& 0.015/
& 1.902/
& 0.592/ \\*
&
&
0.062
& 0.004
& 0.512
& 0.257
& 0.104
& 0.044
& 0.009
& 0.004
& 0.015
& 4.744
& 0.454 \\*
&
\SetCell[r=2]{l} LUNA
& 0.065/
& 0.005/
& 0.501/
& 0.250/
& 0.099/
& 0.041/
& 0.011/
& 0.000/
& 0.000/
& 0.018/
& 1.036/ \\*
&
&
0.000
& 0.000
& 0.499
& 0.251
& 0.101
& 0.042
& 0.000
& 0.000
& 0.000
& 1.518
& 1.590 \\*
&
\SetCell[r=2]{l}EEG2Text
& -
& -
& -
& -
& -
& -
& -
& -
& -
& -
& - \\*
&
&
-
& -
& -
& -
& -
& -
& -
& -
& -
& -
& - \\*
&
\SetCell[r=2]{l} GLIM
& -
& -
& -
& -
& -
& -
& -
& -
& -
& -
& - \\*
&
&
-
& -
& -
& -
& -
& -
& -
& -
& -
& -
& - \\*
&
\SetCell[r=2]{l} R-EEG2Text
& -
& -
& -
& -
& -
& -
& -
& -
& -
& -
& - \\*
&
&
-
& -
& -
& -
& -
& -
& -
& -
& -
& -
& - \\*
&
\SetCell[r=2]{l}EEG2Text-Enc.
& -
& -
& -
& -
& -
& -
& -
& -
& -
& -
& - \\*
&
&
-
& -
& -
& -
& -
& -
& -
& -
& -
& -
& - \\*
&
\SetCell[r=2]{l} GLIM-Enc.
& 0.067/
& 0.015/
& 0.500/
& 0.249/
& 0.099/
& 0.040/
& 0.022/
& 0.001/
& 0.001/
& 0.330/
& 0.807/ \\*
&
&
0.141
& 0.013
& 0.500
& 0.249
& 0.098
& 0.039
& 0.024
& 0.001
& 0.002
& 1.298
& 0.545 \\*
&
\emph{Dummy}
& 0.107
& 0.012
& 0.500
& 0.250
& 0.100
& 0.042
& 0.000
& 0.001
& 0.000
& 0.000
& 0.594 \\
\hline
\SetCell[r=17]{l} TMNRED
& \SetCell[r=2]{l} LaBraM
& 0.202/
& 0.028/
& 0.501/
& 0.251/
& 0.101/
& 0.043/
& 0.077/
& 0.003/
& 0.005/
& 0.000/
& 0.790/ \\*
&
&
0.005
& 0.000
& 0.506
& 0.256
& 0.102
& 0.041
& 0.006
& 0.004
& 0.018
& 5.473
& 1.401 \\*
&
\SetCell[r=2]{l} REVE
& 0.139/
& 0.035/
& 0.506/
& 0.258/
& 0.106/
& 0.045/
& 0.094/
& 0.012/
& 0.034/
& 1.341/
& 0.499/ \\*
&
&
0.039
& 0.001
& 0.494
& 0.243
& 0.101
& 0.045
& 0.014
& 0.005
& 0.017
& 2.297
& 0.830 \\*
&
\SetCell[r=2]{l} LUNA
& 0.126/
& 0.030/
& 0.500/
& 0.250/
& 0.100/
& 0.042/
& 0.064/
& 0.001/
& 0.001/
& 0.000/
& 0.821/ \\*
&
&
0.086
& 0.025
& 0.497
& 0.242
& 0.088
& 0.032
& 0.070
& 0.002
& 0.002
& 0.000
& 0.753 \\*
&
\SetCell[r=2]{l}EEG2Text
& -
& -
& -
& -
& -
& -
& -
& -
& -
& -
& - \\*
&
&
-
& -
& -
& -
& -
& -
& -
& -
& -
& -
& - \\*
&
\SetCell[r=2]{l} GLIM
& -
& -
& -
& -
& -
& -
& -
& -
& -
& -
& - \\*
&
&
-
& -
& -
& -
& -
& -
& -
& -
& -
& -
& - \\*
&
\SetCell[r=2]{l} R-EEG2Text
& -
& -
& -
& -
& -
& -
& -
& -
& -
& -
& - \\*
&
&
-
& -
& -
& -
& -
& -
& -
& -
& -
& -
& - \\*
&
\SetCell[r=2]{l} EEG2Text-Enc.
& -
& -
& -
& -
& -
& -
& -
& -
& -
& -
& - \\*
&
&
-
& -
& -
& -
& -
& -
& -
& -
& -
& -
& - \\*
&
\SetCell[r=2]{l} GLIM-Enc.
& 0.073/
& 0.016/
& 0.501/
& 0.250/
& 0.100/
& 0.042/
& 0.040/
& 0.004/
& 0.010/
& 0.000/
& 0.852/ \\*
&
&
0.016
& 0.001
& 0.501
& 0.249
& 0.094
& 0.038
& 0.005
& 0.077
& 0.356
& 6.936
& 1.038 \\*
&
\emph{Dummy}
& 0.099
& 0.034
& 0.500
& 0.250
& 0.100
& 0.042
& 0.000
& 0.002
& 0.000
& 0.000
& 0.708 \\
\end{longtblr}

\subsection{Subject-Level Bootstrap Estimates}
\label{subsec:bootstrap_estimates}
Some model comparisons show non-overlapping intervals and substantial
point-estimate gaps. In retrieval on Grootswagers2019, ATM-Enc. reaches
$35.495\%$ Top@1 $[32.866,38.124]$ versus LaBraM's $24.040\%$
$[21.640,26.540]$; in text reconstruction on ZuCo~1, GLIM-Enc.
reaches $0.711$ $[0.695,0.726]$ in 2-way identification versus
LUNA's $0.603$ $[0.586,0.619]$. In both comparisons, the models
differ substantially in performance. Two closer comparisons have
overlapping intervals: in retrieval on Things EEG, ENIGMA-Enc. scores
$62.000\%$ $[58.450,65.083]$ versus LaBraM's $60.120\%$
$[56.400,64.050]$; in image reconstruction on Things EEG, ATM-Enc.
scores $0.739$ $[0.722,0.755]$ versus LaBraM's $0.725$
$[0.708,0.744]$ in CLIP 2-way identification. In these two comparisons,
the models perform similarly.

\begin{longtblr}[
  caption = {\textbf{Subject-level bootstrap results for image, video, and text retrieval across all datasets.} Each cell reports the mean Top@$k$ percentage followed by its 95\% percentile confidence interval [2.5th percentile, 97.5th percentile] from 10,000 subject-level bootstrap resamples (seed 2000). Top@$k$ uses zero-based ranks.},
  label = {tab:bootstrap_retrieval},
]{
  width = \textwidth,
  colspec = {Q[l,wd=2.5cm] Q[l,wd=4.0cm] *{2}{X[c]}},
  colsep = 2pt,
  rowhead = 1,
  rows = {font=\scriptsize},
  row{1} = {font=\scriptsize\bfseries, halign=c, valign=m, abovesep=0.8pt, belowsep=0.8pt},
  column{1,2} = {valign=m},
  hline{1,Z} = {0.08em},
  hline{2} = {0.05em},
  rowsep = 0pt,
  stretch = 0.90,
}
Dataset & Baseline & \mbox{Top@1 $\uparrow$} & \mbox{Top@5 $\uparrow$} \\

\SetCell[r=15]{l} Things EEG & LaBraM (FM) & 60.120 [56.400, 64.050] & 89.500 [87.420, 91.480] \\*
 & REVE (FM) & 49.930 [45.580, 54.800] & 81.830 [77.630, 86.050] \\*
 & LUNA (FM) & 43.370 [39.670, 47.020] & 78.280 [74.800, 81.480] \\*
 & ShallowFBCSPNet & 15.680 [13.320, 17.920] & 41.820 [38.470, 44.970] \\*
 & Deep4Net & 33.200 [29.770, 36.230] & 66.330 [62.330, 69.700] \\*
 & EEGNet & 15.030 [12.930, 17.350] & 41.650 [37.920, 45.600] \\*
 & BDTCN & 1.600 [1.400, 1.820] & 7.770 [7.250, 8.300] \\*
 & ATCNet & 1.730 [1.470, 2.000] & 8.970 [8.330, 9.570] \\*
 & EEGConformer & 9.280 [7.630, 10.970] & 31.720 [28.750, 34.670] \\*
 & SimpleConvTimeAgg & 55.980 [51.580, 60.570] & 85.950 [83.200, 88.570] \\*
 & CTNet & 24.930 [22.570, 27.200] & 58.220 [55.400, 60.680] \\*
 & ATM-Enc. & 61.383 [57.750, 64.883] & 89.683 [86.917, 91.917] \\*
 & ENIGMA-Enc. & 62.000 [58.450, 65.083] & 90.100 [87.767, 91.833] \\*
 & GLIM-Enc. & 61.017 [56.633, 64.983] & 89.650 [86.950, 92.083] \\*
 & EEGVid-Enc. & 38.500 [35.550, 41.100] & 72.533 [69.067, 75.500] \\
\hline

\SetCell[r=15]{l} NOD-EEG & LaBraM (FM) & 0.080 [0.040, 0.130] & 0.390 [0.300, 0.490] \\*
 & REVE (FM) & 0.110 [0.070, 0.140] & 0.460 [0.370, 0.550] \\*
 & LUNA (FM) & 0.050 [0.020, 0.070] & 0.170 [0.110, 0.230] \\*
 & ShallowFBCSPNet & 0.060 [0.030, 0.090] & 0.190 [0.120, 0.270] \\*
 & Deep4Net & 0.040 [0.020, 0.060] & 0.230 [0.160, 0.290] \\*
 & EEGNet & 0.050 [0.020, 0.080] & 0.270 [0.200, 0.340] \\*
 & BDTCN & 0.030 [0.010, 0.050] & 0.120 [0.070, 0.180] \\*
 & ATCNet & 0.010 [0.000, 0.030] & 0.080 [0.060, 0.110] \\*
 & EEGConformer & 0.050 [0.020, 0.090] & 0.200 [0.130, 0.280] \\*
 & SimpleConvTimeAgg & 0.070 [0.040, 0.110] & 0.360 [0.260, 0.480] \\*
 & CTNet & 0.080 [0.040, 0.120] & 0.360 [0.300, 0.440] \\*
 & ATM-Enc. & 0.143 [0.099, 0.188] & 0.598 [0.489, 0.693] \\*
 & ENIGMA-Enc. & 0.057 [0.032, 0.083] & 0.308 [0.256, 0.361] \\*
 & GLIM-Enc. & 0.090 [0.050, 0.136] & 0.430 [0.342, 0.520] \\*
 & EEGVid-Enc. & 0.063 [0.030, 0.097] & 0.365 [0.277, 0.460] \\
\hline

\SetCell[r=15]{l} Grootswagers2019 & LaBraM (FM) & 24.040 [21.640, 26.540] & 58.830 [55.760, 61.930] \\*
 & REVE (FM) & 22.730 [20.130, 25.360] & 56.090 [52.010, 59.900] \\*
 & LUNA (FM) & 20.310 [17.920, 22.760] & 53.700 [50.360, 56.880] \\*
 & ShallowFBCSPNet & 14.220 [12.270, 16.300] & 40.100 [37.370, 42.660] \\*
 & Deep4Net & 22.600 [19.040, 26.070] & 56.560 [51.480, 61.300] \\*
 & EEGNet & 17.240 [15.160, 19.270] & 55.230 [51.800, 58.490] \\*
 & BDTCN & 2.730 [2.500, 2.970] & 13.850 [13.180, 14.560] \\*
 & ATCNet & 2.790 [2.530, 3.020] & 14.300 [13.360, 15.230] \\*
 & EEGConformer & 13.750 [12.190, 15.310] & 45.830 [43.070, 48.440] \\*
 & SimpleConvTimeAgg & 19.950 [16.690, 23.230] & 55.130 [51.170, 58.830] \\*
 & CTNet & 17.940 [15.990, 19.870] & 55.890 [52.290, 59.140] \\*
 & ATM-Enc. & 35.495 [32.866, 38.124] & 70.938 [68.519, 73.356] \\*
 & ENIGMA-Enc. & 27.943 [25.521, 30.365] & 64.401 [62.005, 66.797] \\*
 & GLIM-Enc. & 23.958 [21.747, 26.170] & 60.104 [57.314, 62.895] \\*
 & EEGVid-Enc. & 22.266 [20.147, 24.384] & 59.531 [57.021, 62.042] \\
\hline

\SetCell[r=15]{l} Grootswagers2025 & LaBraM (FM) & 2.980 [2.540, 3.420] & 13.660 [12.610, 14.710] \\*
 & REVE (FM) & 2.680 [2.210, 3.170] & 12.760 [11.900, 13.620] \\*
 & LUNA (FM) & 2.680 [2.410, 2.970] & 12.500 [11.910, 13.100] \\*
 & ShallowFBCSPNet & 2.480 [2.030, 2.950] & 11.800 [11.020, 12.630] \\*
 & Deep4Net & 2.500 [2.080, 2.930] & 12.820 [12.010, 13.640] \\*
 & EEGNet & 2.740 [2.300, 3.220] & 13.340 [12.560, 14.130] \\*
 & BDTCN & 2.600 [2.420, 2.780] & 12.420 [12.000, 12.870] \\*
 & ATCNet & 2.360 [2.120, 2.590] & 12.360 [11.940, 12.800] \\*
 & EEGConformer & 2.640 [2.280, 3.000] & 12.820 [12.160, 13.490] \\*
 & SimpleConvTimeAgg & 2.620 [2.200, 3.020] & 12.340 [11.510, 13.200] \\*
 & CTNet & 2.600 [2.200, 3.010] & 13.520 [12.830, 14.210] \\*
 & ATM-Enc. & 2.277 [1.879, 2.682] & 12.762 [12.076, 13.493] \\*
 & ENIGMA-Enc. & 2.936 [2.450, 3.472] & 13.341 [12.321, 14.408] \\*
 & GLIM-Enc. & 2.576 [2.210, 2.938] & 12.962 [12.040, 13.900] \\*
 & EEGVid-Enc. & 2.556 [2.123, 3.030] & 13.042 [12.150, 13.948] \\
\hline

\SetCell[r=15]{l} SEED-DV & LaBraM (FM) & 0.570 [0.430, 0.710] & 2.850 [2.530, 3.170] \\*
 & REVE (FM) & 1.100 [0.910, 1.310] & 4.800 [4.450, 5.170] \\*
 & LUNA (FM) & 0.610 [0.510, 0.710] & 2.460 [2.240, 2.700] \\*
 & ShallowFBCSPNet & 0.470 [0.350, 0.600] & 2.510 [2.200, 2.830] \\*
 & Deep4Net & 0.590 [0.470, 0.700] & 2.210 [1.920, 2.490] \\*
 & EEGNet & 0.600 [0.480, 0.720] & 2.570 [2.270, 2.880] \\*
 & BDTCN & 0.460 [0.390, 0.540] & 1.990 [1.830, 2.140] \\*
 & ATCNet & 0.390 [0.320, 0.450] & 1.770 [1.640, 1.900] \\*
 & EEGConformer & 0.790 [0.630, 0.950] & 2.950 [2.630, 3.280] \\*
 & SimpleConvTimeAgg & 0.710 [0.620, 0.820] & 2.950 [2.670, 3.230] \\*
 & CTNet & 0.680 [0.520, 0.850] & 2.690 [2.400, 2.960] \\*
 & ATM-Enc. & 0.577 [0.452, 0.702] & 2.881 [2.696, 3.066] \\*
 & ENIGMA-Enc. & 0.518 [0.405, 0.643] & 2.417 [2.089, 2.756] \\*
 & GLIM-Enc. & 0.732 [0.571, 0.893] & 3.232 [2.816, 3.649] \\*
 & EEGVid-Enc. & 0.667 [0.500, 0.827] & 2.917 [2.589, 3.232] \\
\hline

\SetCell[r=15]{l} Smit2025 & LaBraM (FM) & 10.560 [9.530, 11.600] & 35.980 [33.460, 38.520] \\*
 & REVE (FM) & 12.230 [10.960, 13.500] & 40.030 [37.150, 42.850] \\*
 & LUNA (FM) & 6.250 [5.600, 6.930] & 24.620 [22.920, 26.380] \\*
 & ShallowFBCSPNet & 5.440 [4.880, 6.020] & 22.290 [20.790, 23.830] \\*
 & Deep4Net & 8.500 [7.520, 9.530] & 30.420 [28.200, 32.710] \\*
 & EEGNet & 4.550 [4.070, 5.050] & 18.570 [17.430, 19.710] \\*
 & BDTCN & 2.380 [2.110, 2.670] & 10.380 [9.740, 11.060] \\*
 & ATCNet & 2.080 [1.900, 2.280] & 9.620 [9.130, 10.130] \\*
 & EEGConformer & 4.610 [4.180, 5.050] & 19.760 [18.570, 21.010] \\*
 & SimpleConvTimeAgg & 7.440 [6.630, 8.260] & 27.030 [24.870, 29.180] \\*
 & CTNet & 7.620 [6.830, 8.450] & 27.830 [25.980, 29.730] \\*
 & ATM-Enc. & 12.095 [11.105, 13.061] & 39.369 [37.031, 41.742] \\*
 & ENIGMA-Enc. & 8.594 [7.841, 9.364] & 31.719 [29.577, 33.912] \\*
 & GLIM-Enc. & 9.236 [8.299, 10.203] & 33.137 [30.746, 35.550] \\*
 & EEGVid-Enc. & 8.351 [7.459, 9.248] & 28.044 [26.157, 29.936] \\
\hline

\SetCell[r=15]{l} EMD & LaBraM (FM) & 9.260 [7.900, 10.460] & 32.350 [30.340, 34.100] \\*
 & REVE (FM) & 14.540 [12.150, 16.670] & 44.340 [38.290, 50.160] \\*
 & LUNA (FM) & 2.400 [2.070, 2.720] & 8.330 [7.840, 8.880] \\*
 & ShallowFBCSPNet & 7.240 [6.050, 8.440] & 25.490 [22.170, 28.000] \\*
 & Deep4Net & 6.750 [5.450, 7.950] & 22.060 [20.260, 23.860] \\*
 & EEGNet & 13.560 [12.420, 14.920] & 37.090 [34.750, 39.380] \\*
 & BDTCN & 2.720 [1.470, 4.250] & 11.490 [9.150, 13.940] \\*
 & ATCNet & 1.960 [1.800, 2.120] & 9.590 [8.220, 10.950] \\*
 & EEGConformer & 8.770 [7.950, 9.640] & 30.170 [27.510, 32.900] \\*
 & SimpleConvTimeAgg & 9.590 [7.730, 11.660] & 32.350 [29.740, 34.970] \\*
 & CTNet & 11.220 [9.640, 12.750] & 34.420 [33.170, 35.400] \\*
 & ATM-Enc. & 10.022 [8.878, 11.220] & 33.007 [31.264, 34.477] \\*
 & ENIGMA-Enc. & 10.349 [8.987, 11.547] & 30.937 [28.377, 33.769] \\*
 & GLIM-Enc. & 10.349 [8.987, 11.710] & 34.368 [32.135, 35.948] \\*
 & EEGVid-Enc. & 12.909 [10.730, 15.414] & 36.057 [33.497, 38.453] \\
\hline

\SetCell[r=15]{l} ZuCo 1 & LaBraM (FM) & 1.600 [1.410, 1.810] & 7.330 [6.470, 8.210] \\*
 & REVE (FM) & 3.640 [3.160, 4.100] & 13.770 [12.570, 15.140] \\*
 & LUNA (FM) & 3.340 [2.860, 3.900] & 14.270 [13.030, 15.700] \\*
 & ShallowFBCSPNet & 0.820 [0.680, 0.940] & 3.840 [3.390, 4.250] \\*
 & Deep4Net & 0.880 [0.710, 1.050] & 4.450 [3.870, 5.020] \\*
 & EEGNet & 1.160 [0.920, 1.370] & 5.620 [4.770, 6.400] \\*
 & BDTCN & 1.110 [0.770, 1.480] & 5.040 [4.190, 5.820] \\*
 & ATCNet & 1.000 [0.860, 1.150] & 4.410 [3.820, 5.050] \\*
 & EEGConformer & 1.520 [1.270, 1.780] & 7.810 [7.200, 8.390] \\*
 & SimpleConvTimeAgg & 1.980 [1.670, 2.350] & 9.210 [8.340, 10.130] \\*
 & CTNet & 1.460 [1.220, 1.720] & 5.900 [5.270, 6.530] \\*
 & ATM-Enc. & 1.020 [0.804, 1.273] & 4.643 [4.018, 5.328] \\*
 & ENIGMA-Enc. & 1.067 [0.892, 1.242] & 4.596 [3.898, 5.307] \\*
 & GLIM-Enc. & 4.345 [3.951, 4.771] & 17.820 [16.728, 19.014] \\*
 & EEGVid-Enc. & 0.878 [0.691, 1.070] & 4.172 [3.642, 4.725] \\
\hline

\SetCell[r=15]{l} ZuCo 2 & LaBraM (FM) & 2.420 [2.070, 2.790] & 10.550 [9.770, 11.350] \\*
 & REVE (FM) & 3.750 [3.170, 4.340] & 15.370 [13.820, 17.050] \\*
 & LUNA (FM) & 7.830 [7.010, 8.740] & 25.400 [23.180, 27.710] \\*
 & ShallowFBCSPNet & 4.250 [3.410, 5.120] & 16.900 [14.360, 19.500] \\*
 & Deep4Net & 1.060 [0.890, 1.250] & 6.530 [5.910, 7.190] \\*
 & EEGNet & 2.000 [1.670, 2.320] & 8.930 [7.920, 10.010] \\*
 & BDTCN & 1.600 [1.300, 1.900] & 8.190 [7.370, 9.040] \\*
 & ATCNet & 1.280 [1.080, 1.490] & 7.020 [6.550, 7.460] \\*
 & EEGConformer & 4.300 [3.850, 4.730] & 18.060 [16.820, 19.270] \\*
 & SimpleConvTimeAgg & 4.330 [3.690, 4.990] & 17.190 [15.620, 18.770] \\*
 & CTNet & 2.060 [1.630, 2.540] & 10.570 [9.110, 12.150] \\*
 & ATM-Enc. & 1.439 [1.197, 1.675] & 6.428 [5.782, 7.034] \\*
 & ENIGMA-Enc. & 1.603 [1.346, 1.864] & 6.215 [5.778, 6.721] \\*
 & GLIM-Enc. & 8.178 [7.347, 9.090] & 28.492 [26.292, 30.865] \\*
 & EEGVid-Enc. & 1.227 [1.001, 1.452] & 6.117 [5.784, 6.454] \\
\hline

\SetCell[r=15]{l} Chisco & LaBraM (FM) & 0.090 [0.060, 0.110] & 0.400 [0.310, 0.510] \\*
 & REVE (FM) & 0.200 [0.170, 0.240] & 0.770 [0.710, 0.840] \\*
 & LUNA (FM) & 0.140 [0.080, 0.210] & 0.580 [0.510, 0.660] \\*
 & ShallowFBCSPNet & 0.120 [0.080, 0.160] & 0.650 [0.500, 0.790] \\*
 & Deep4Net & 0.120 [0.070, 0.170] & 0.530 [0.380, 0.650] \\*
 & EEGNet & 0.050 [0.020, 0.070] & 0.310 [0.220, 0.420] \\*
 & BDTCN & 0.120 [0.090, 0.160] & 0.580 [0.510, 0.620] \\*
 & ATCNet & 0.060 [0.030, 0.090] & 0.380 [0.300, 0.450] \\*
 & EEGConformer & 0.180 [0.130, 0.250] & 0.770 [0.710, 0.840] \\*
 & SimpleConvTimeAgg & 0.090 [0.070, 0.110] & 0.390 [0.340, 0.440] \\*
 & CTNet & 0.130 [0.050, 0.230] & 0.470 [0.380, 0.560] \\*
 & ATM-Enc. & 0.092 [0.070, 0.114] & 0.404 [0.365, 0.443] \\*
 & ENIGMA-Enc. & 0.069 [0.032, 0.112] & 0.404 [0.338, 0.490] \\*
 & GLIM-Enc. & 0.202 [0.128, 0.298] & 1.188 [0.938, 1.380] \\*
 & EEGVid-Enc. & 0.046 [0.030, 0.064] & 0.346 [0.275, 0.414] \\
\hline

\SetCell[r=15]{l} TMNRED & LaBraM (FM) & 3.300 [2.800, 3.790] & 14.630 [13.510, 15.790] \\*
 & REVE (FM) & 3.430 [2.850, 4.010] & 15.470 [14.260, 16.730] \\*
 & LUNA (FM) & 2.740 [2.310, 3.230] & 13.690 [12.510, 14.970] \\*
 & ShallowFBCSPNet & 2.810 [2.290, 3.360] & 13.020 [11.840, 14.260] \\*
 & Deep4Net & 3.060 [2.520, 3.650] & 13.450 [12.360, 14.570] \\*
 & EEGNet & 3.130 [2.720, 3.530] & 14.290 [13.140, 15.430] \\*
 & BDTCN & 2.160 [1.780, 2.540] & 10.000 [9.320, 10.690] \\*
 & ATCNet & 1.950 [1.670, 2.230] & 10.580 [10.030, 11.150] \\*
 & EEGConformer & 2.720 [2.270, 3.180] & 13.280 [12.320, 14.290] \\*
 & SimpleConvTimeAgg & 2.890 [2.430, 3.360] & 14.500 [13.470, 15.520] \\*
 & CTNet & 3.150 [2.740, 3.550] & 12.900 [12.040, 13.740] \\*
 & ATM-Enc. & 2.935 [2.548, 3.333] & 15.253 [14.133, 16.452] \\*
 & ENIGMA-Enc. & 2.571 [2.141, 3.048] & 12.639 [11.752, 13.582] \\*
 & GLIM-Enc. & 3.470 [2.935, 4.016] & 15.296 [14.093, 16.463] \\*
 & EEGVid-Enc. & 3.342 [2.801, 3.904] & 14.889 [13.620, 16.151] \\
\end{longtblr}

\newcommand{\bootstrapCell}[2]{\mbox{#1\,{\tiny[#2]}}}

\begin{longtblr}[
  caption = {\textbf{Subject-level bootstrap results for image reconstruction across all seven metrics.} Each cell reports the mean [95\% percentile CI] over 10,000 subject-level bootstrap resamples (seed 2000). Values are clean-input results. A dash denotes an unavailable result, including baselines with one subject, missing bootstrap output, or missing metric.},
  label = {tab:bootstrap_image_pixel},
]{
  width = \textwidth,
  colspec = {Q[l,wd=2.0cm] *{7}{X[c]}},
  colsep = 0.6pt,
  rowhead = 2,
  rows = {font=\scriptsize},
  row{1,2} = {font=\tiny\bfseries, halign=c, valign=m, abovesep=0.6pt, belowsep=0.6pt},
  column{1} = {valign=m},
  hline{1,Z} = {0.08em},
  hline{3} = {0.05em},
  rowsep = 0pt,
  stretch = 0.88,
}
\SetCell[r=2]{c} Baseline
& \SetCell[r=2]{c} \mbox{PixCorr $\uparrow$}
& \SetCell[r=2]{c} \mbox{SSIM $\uparrow$}
& \SetCell[c=4]{c} \mbox{2-way Identification $\uparrow$}
&
&
&
& \SetCell[r=2]{c} \mbox{SwAV $\downarrow$} \\
&
&
& \mbox{AlexNet-2}
& \mbox{AlexNet-5}
& \mbox{Inception}
& \mbox{CLIP}
& \\
\SetCell[c=8]{l} \textbf{Things EEG} & & & & & & & \\*
LaBraM & \bootstrapCell{0.017}{0.010, 0.024} & \bootstrapCell{0.211}{0.202, 0.220} & \bootstrapCell{0.707}{0.692, 0.723} & \bootstrapCell{0.795}{0.779, 0.813} & \bootstrapCell{0.677}{0.663, 0.692} & \bootstrapCell{0.725}{0.708, 0.744} & \bootstrapCell{0.590}{0.578, 0.602} \\*
REVE & \bootstrapCell{0.011}{0.004, 0.016} & \bootstrapCell{0.211}{0.201, 0.221} & \bootstrapCell{0.693}{0.675, 0.713} & \bootstrapCell{0.785}{0.764, 0.806} & \bootstrapCell{0.674}{0.648, 0.699} & \bootstrapCell{0.716}{0.693, 0.740} & \bootstrapCell{0.600}{0.587, 0.613} \\*
LUNA & \bootstrapCell{0.001}{-0.003, 0.003} & \bootstrapCell{0.220}{0.213, 0.225} & \bootstrapCell{0.549}{0.537, 0.561} & \bootstrapCell{0.608}{0.584, 0.635} & \bootstrapCell{0.569}{0.552, 0.587} & \bootstrapCell{0.572}{0.549, 0.600} & \bootstrapCell{0.632}{0.623, 0.642} \\*
ATM & - & - & - & - & - & - & - \\*
ENIGMA & - & - & - & - & - & - & - \\*
AVDE & - & - & - & - & - & - & - \\*
ATM-Enc. & \bootstrapCell{0.014}{0.006, 0.021} & \bootstrapCell{0.219}{0.211, 0.229} & \bootstrapCell{0.718}{0.706, 0.730} & \bootstrapCell{0.821}{0.805, 0.835} & \bootstrapCell{0.699}{0.679, 0.720} & \bootstrapCell{0.739}{0.722, 0.755} & \bootstrapCell{0.571}{0.562, 0.581} \\*
ENIGMA-Enc. & \bootstrapCell{0.011}{0.007, 0.015} & \bootstrapCell{0.225}{0.218, 0.231} & \bootstrapCell{0.682}{0.666, 0.696} & \bootstrapCell{0.783}{0.764, 0.801} & \bootstrapCell{0.679}{0.663, 0.695} & \bootstrapCell{0.702}{0.683, 0.721} & \bootstrapCell{0.578}{0.570, 0.585} \\
\hline
\SetCell[c=8]{l} \textbf{NOD-EEG} & & & & & & & \\*
LaBraM & \bootstrapCell{-0.022}{-0.027, -0.018} & \bootstrapCell{0.144}{0.142, 0.147} & \bootstrapCell{0.499}{0.498, 0.500} & \bootstrapCell{0.499}{0.496, 0.502} & \bootstrapCell{0.501}{0.497, 0.506} & \bootstrapCell{0.503}{0.501, 0.505} & \bootstrapCell{0.658}{0.654, 0.662} \\*
REVE & \bootstrapCell{-0.022}{-0.027, -0.017} & \bootstrapCell{0.144}{0.141, 0.147} & \bootstrapCell{0.505}{0.501, 0.509} & \bootstrapCell{0.521}{0.510, 0.534} & \bootstrapCell{0.504}{0.498, 0.511} & \bootstrapCell{0.523}{0.510, 0.539} & \bootstrapCell{0.658}{0.654, 0.662} \\*
LUNA & \bootstrapCell{-0.021}{-0.025, -0.016} & \bootstrapCell{0.147}{0.143, 0.150} & \bootstrapCell{0.500}{0.500, 0.500} & \bootstrapCell{0.500}{0.499, 0.500} & \bootstrapCell{0.500}{0.498, 0.501} & \bootstrapCell{0.500}{0.500, 0.500} & \bootstrapCell{0.652}{0.648, 0.657} \\*
ATM & - & - & - & - & - & - & - \\*
ENIGMA & - & - & - & - & - & - & - \\*
AVDE & - & - & - & - & - & - & - \\*
ATM-Enc. & \bootstrapCell{-0.023}{-0.028, -0.018} & \bootstrapCell{0.138}{0.135, 0.141} & \bootstrapCell{0.511}{0.508, 0.515} & \bootstrapCell{0.555}{0.539, 0.570} & \bootstrapCell{0.514}{0.508, 0.520} & \bootstrapCell{0.574}{0.556, 0.592} & \bootstrapCell{0.658}{0.655, 0.662} \\*
ENIGMA-Enc. & \bootstrapCell{-0.021}{-0.026, -0.015} & \bootstrapCell{0.146}{0.144, 0.149} & \bootstrapCell{0.519}{0.515, 0.523} & \bootstrapCell{0.569}{0.555, 0.583} & \bootstrapCell{0.515}{0.505, 0.524} & \bootstrapCell{0.576}{0.561, 0.590} & \bootstrapCell{0.660}{0.657, 0.664} \\
\hline
\SetCell[c=8]{l} \textbf{Grootswagers2019} & & & & & & & \\*
LaBraM & \bootstrapCell{0.131}{0.099, 0.159} & \bootstrapCell{0.098}{0.093, 0.104} & \bootstrapCell{0.665}{0.631, 0.701} & \bootstrapCell{0.705}{0.657, 0.751} & \bootstrapCell{0.642}{0.595, 0.690} & \bootstrapCell{0.660}{0.618, 0.701} & \bootstrapCell{0.534}{0.515, 0.550} \\*
REVE & \bootstrapCell{0.168}{0.119, 0.215} & \bootstrapCell{0.100}{0.093, 0.106} & \bootstrapCell{0.619}{0.586, 0.653} & \bootstrapCell{0.651}{0.601, 0.702} & \bootstrapCell{0.620}{0.579, 0.661} & \bootstrapCell{0.613}{0.565, 0.664} & \bootstrapCell{0.538}{0.514, 0.563} \\*
LUNA & \bootstrapCell{0.260}{0.248, 0.270} & \bootstrapCell{0.102}{0.098, 0.106} & \bootstrapCell{0.540}{0.513, 0.572} & \bootstrapCell{0.540}{0.516, 0.569} & \bootstrapCell{0.511}{0.491, 0.538} & \bootstrapCell{0.533}{0.509, 0.568} & \bootstrapCell{0.468}{0.453, 0.487} \\*
ATM & - & - & - & - & - & - & - \\*
ENIGMA & - & - & - & - & - & - & - \\*
AVDE & - & - & - & - & - & - & - \\*
ATM-Enc. & \bootstrapCell{0.267}{0.260, 0.275} & \bootstrapCell{0.114}{0.110, 0.117} & \bootstrapCell{0.568}{0.543, 0.595} & \bootstrapCell{0.566}{0.544, 0.590} & \bootstrapCell{0.539}{0.523, 0.558} & \bootstrapCell{0.566}{0.544, 0.588} & \bootstrapCell{0.432}{0.426, 0.438} \\*
ENIGMA-Enc. & \bootstrapCell{0.276}{0.266, 0.286} & \bootstrapCell{0.112}{0.103, 0.121} & \bootstrapCell{0.559}{0.539, 0.578} & \bootstrapCell{0.552}{0.532, 0.572} & \bootstrapCell{0.529}{0.509, 0.550} & \bootstrapCell{0.551}{0.533, 0.571} & \bootstrapCell{0.445}{0.433, 0.457} \\
\hline
\SetCell[c=8]{l} \textbf{Grootswagers2025} & & & & & & & \\*
LaBraM & \bootstrapCell{0.236}{0.234, 0.239} & \bootstrapCell{0.104}{0.103, 0.105} & \bootstrapCell{0.500}{0.497, 0.504} & \bootstrapCell{0.501}{0.499, 0.504} & \bootstrapCell{0.499}{0.497, 0.502} & \bootstrapCell{0.500}{0.498, 0.502} & \bootstrapCell{0.453}{0.450, 0.457} \\*
REVE & \bootstrapCell{0.241}{0.238, 0.243} & \bootstrapCell{0.103}{0.102, 0.104} & \bootstrapCell{0.499}{0.497, 0.501} & \bootstrapCell{0.499}{0.498, 0.501} & \bootstrapCell{0.498}{0.496, 0.500} & \bootstrapCell{0.499}{0.497, 0.501} & \bootstrapCell{0.455}{0.453, 0.458} \\*
LUNA & \bootstrapCell{0.245}{0.243, 0.247} & \bootstrapCell{0.102}{0.101, 0.103} & \bootstrapCell{0.500}{0.500, 0.500} & \bootstrapCell{0.500}{0.500, 0.500} & \bootstrapCell{0.500}{0.500, 0.500} & \bootstrapCell{0.500}{0.500, 0.500} & \bootstrapCell{0.457}{0.454, 0.460} \\*
ATM & - & - & - & - & - & - & - \\*
ENIGMA & - & - & - & - & - & - & - \\*
AVDE & - & - & - & - & - & - & - \\*
ATM-Enc. & \bootstrapCell{0.238}{0.232, 0.242} & \bootstrapCell{0.102}{0.101, 0.103} & \bootstrapCell{0.500}{0.498, 0.503} & \bootstrapCell{0.499}{0.497, 0.501} & \bootstrapCell{0.500}{0.497, 0.503} & \bootstrapCell{0.501}{0.498, 0.503} & \bootstrapCell{0.456}{0.451, 0.462} \\*
ENIGMA-Enc. & \bootstrapCell{0.137}{0.124, 0.150} & \bootstrapCell{0.094}{0.092, 0.095} & \bootstrapCell{0.502}{0.498, 0.507} & \bootstrapCell{0.503}{0.497, 0.508} & \bootstrapCell{0.499}{0.495, 0.504} & \bootstrapCell{0.501}{0.498, 0.504} & \bootstrapCell{0.548}{0.537, 0.559} \\
\end{longtblr}

\begin{longtblr}[
  caption = {\textbf{Subject-level bootstrap results for video reconstruction across all seven metrics.} Each cell reports the mean [95\% percentile CI] over 10,000 subject-level bootstrap resamples (seed 2000). Values are clean-input results. A dash denotes an unavailable result, including baselines with one subject, missing bootstrap output, or missing metric.},
  label = {tab:bootstrap_video},
]{
  width = \textwidth,
  colspec = {Q[l,wd=2.0cm] *{7}{X[c]}},
  colsep = 0.6pt,
  rowhead = 1,
  rows = {font=\scriptsize},
  row{1} = {font=\tiny\bfseries, halign=c, valign=m, abovesep=0.6pt, belowsep=0.6pt},
  column{1} = {valign=m},
  hline{1,Z} = {0.08em},
  hline{2} = {0.05em},
  rowsep = 0pt,
  stretch = 0.88,
}
Baseline & Video 2-way $\uparrow$ & Video 40-way $\uparrow$ & Frame 2-way $\uparrow$ & Frame 40-way $\uparrow$ & SSIM $\uparrow$ & PSNR $\uparrow$ & Hue-pcc $\uparrow$ \\
\SetCell[c=8]{l} \textbf{SEED-DV} & & & & & & & \\*
LaBraM & \bootstrapCell{0.769}{0.764, 0.774} & \bootstrapCell{0.089}{0.084, 0.093} & \bootstrapCell{0.698}{0.692, 0.705} & \bootstrapCell{0.085}{0.080, 0.090} & \bootstrapCell{0.260}{0.258, 0.263} & \bootstrapCell{8.209}{8.184, 8.230} & \bootstrapCell{0.737}{0.734, 0.740} \\*
REVE & \bootstrapCell{0.769}{0.763, 0.775} & \bootstrapCell{0.092}{0.085, 0.099} & \bootstrapCell{0.711}{0.706, 0.717} & \bootstrapCell{0.093}{0.089, 0.097} & \bootstrapCell{0.260}{0.257, 0.262} & \bootstrapCell{8.214}{8.195, 8.233} & \bootstrapCell{0.742}{0.739, 0.745} \\*
LUNA & \bootstrapCell{0.766}{0.760, 0.772} & \bootstrapCell{0.087}{0.082, 0.093} & \bootstrapCell{0.714}{0.709, 0.718} & \bootstrapCell{0.094}{0.088, 0.100} & \bootstrapCell{0.258}{0.256, 0.259} & \bootstrapCell{8.226}{8.214, 8.240} & \bootstrapCell{0.734}{0.732, 0.736} \\*
EEG2Video & - & - & - & - & - & - & - \\*
EEGVid & - & - & - & - & - & - & - \\*
EEG2Video-Enc. & \bootstrapCell{0.763}{0.759, 0.768} & \bootstrapCell{0.097}{0.093, 0.101} & \bootstrapCell{0.723}{0.719, 0.727} & \bootstrapCell{0.102}{0.098, 0.106} & \bootstrapCell{0.261}{0.259, 0.262} & \bootstrapCell{8.277}{8.268, 8.286} & \bootstrapCell{0.740}{0.737, 0.743} \\*
EEGVid-Enc. & \bootstrapCell{0.774}{0.769, 0.779} & \bootstrapCell{0.102}{0.095, 0.109} & \bootstrapCell{0.712}{0.706, 0.717} & \bootstrapCell{0.095}{0.090, 0.100} & \bootstrapCell{0.253}{0.252, 0.255} & \bootstrapCell{8.208}{8.192, 8.224} & \bootstrapCell{0.731}{0.729, 0.733} \\
\hline
\SetCell[c=8]{l} \textbf{Smit2025} & & & & & & & \\*
LaBraM & \bootstrapCell{0.812}{0.810, 0.814} & \bootstrapCell{0.230}{0.227, 0.233} & \bootstrapCell{0.906}{0.905, 0.907} & \bootstrapCell{0.270}{0.267, 0.273} & \bootstrapCell{0.229}{0.229, 0.229} & \bootstrapCell{4.896}{4.896, 4.896} & \bootstrapCell{0.528}{0.528, 0.529} \\*
REVE & \bootstrapCell{0.822}{0.814, 0.830} & \bootstrapCell{0.206}{0.195, 0.217} & \bootstrapCell{0.904}{0.901, 0.907} & \bootstrapCell{0.278}{0.270, 0.286} & \bootstrapCell{0.221}{0.219, 0.223} & \bootstrapCell{4.895}{4.889, 4.900} & \bootstrapCell{0.541}{0.539, 0.544} \\*
LUNA & \bootstrapCell{0.815}{0.806, 0.823} & \bootstrapCell{0.192}{0.182, 0.203} & \bootstrapCell{0.901}{0.897, 0.906} & \bootstrapCell{0.273}{0.261, 0.284} & \bootstrapCell{0.224}{0.222, 0.226} & \bootstrapCell{4.880}{4.875, 4.884} & \bootstrapCell{0.527}{0.525, 0.529} \\*
EEG2Video & - & - & - & - & - & - & - \\*
EEGVid & - & - & - & - & - & - & - \\*
EEG2Video-Enc. & \bootstrapCell{0.798}{0.790, 0.806} & \bootstrapCell{0.172}{0.163, 0.181} & \bootstrapCell{0.898}{0.895, 0.901} & \bootstrapCell{0.258}{0.251, 0.266} & \bootstrapCell{0.221}{0.219, 0.223} & \bootstrapCell{4.911}{4.905, 4.916} & \bootstrapCell{0.539}{0.537, 0.541} \\*
EEGVid-Enc. & \bootstrapCell{0.806}{0.799, 0.814} & \bootstrapCell{0.177}{0.166, 0.188} & \bootstrapCell{0.899}{0.897, 0.902} & \bootstrapCell{0.264}{0.255, 0.273} & \bootstrapCell{0.221}{0.220, 0.222} & \bootstrapCell{4.902}{4.897, 4.908} & \bootstrapCell{0.530}{0.528, 0.531} \\
\hline
\SetCell[c=8]{l} \textbf{EMD} & & & & & & & \\*
LaBraM & \bootstrapCell{0.749}{0.732, 0.766} & \bootstrapCell{0.087}{0.079, 0.094} & \bootstrapCell{0.795}{0.787, 0.802} & \bootstrapCell{0.130}{0.122, 0.138} & \bootstrapCell{0.174}{0.173, 0.176} & \bootstrapCell{5.366}{5.355, 5.376} & \bootstrapCell{0.585}{0.584, 0.587} \\*
REVE & \bootstrapCell{0.747}{0.722, 0.772} & \bootstrapCell{0.093}{0.074, 0.108} & \bootstrapCell{0.782}{0.768, 0.800} & \bootstrapCell{0.131}{0.116, 0.152} & \bootstrapCell{0.175}{0.173, 0.177} & \bootstrapCell{5.412}{5.400, 5.430} & \bootstrapCell{0.608}{0.601, 0.613} \\*
LUNA & \bootstrapCell{0.752}{0.743, 0.762} & \bootstrapCell{0.084}{0.079, 0.089} & \bootstrapCell{0.780}{0.772, 0.786} & \bootstrapCell{0.126}{0.122, 0.131} & \bootstrapCell{0.172}{0.170, 0.175} & \bootstrapCell{5.367}{5.351, 5.381} & \bootstrapCell{0.588}{0.582, 0.595} \\*
EEG2Video & - & - & - & - & - & - & - \\*
EEGVid & \bootstrapCell{0.788}{0.779, 0.797} & \bootstrapCell{0.124}{0.111, 0.138} & \bootstrapCell{0.784}{0.782, 0.786} & \bootstrapCell{0.133}{0.133, 0.134} & \bootstrapCell{0.168}{0.167, 0.168} & \bootstrapCell{6.427}{6.425, 6.428} & \bootstrapCell{0.629}{0.626, 0.631} \\*
EEG2Video-Enc. & \bootstrapCell{0.765}{0.749, 0.782} & \bootstrapCell{0.094}{0.078, 0.111} & \bootstrapCell{0.776}{0.752, 0.790} & \bootstrapCell{0.116}{0.104, 0.126} & \bootstrapCell{0.165}{0.142, 0.177} & \bootstrapCell{5.343}{5.267, 5.389} & \bootstrapCell{0.587}{0.571, 0.596} \\*
EEGVid-Enc. & \bootstrapCell{0.765}{0.748, 0.782} & \bootstrapCell{0.096}{0.082, 0.116} & \bootstrapCell{0.794}{0.782, 0.810} & \bootstrapCell{0.143}{0.123, 0.163} & \bootstrapCell{0.176}{0.174, 0.178} & \bootstrapCell{5.368}{5.349, 5.386} & \bootstrapCell{0.590}{0.588, 0.593} \\
\end{longtblr}

\begin{longtblr}[
  caption = {\textbf{Subject-level bootstrap results for text reconstruction across all seven metrics.} Each cell reports the mean [95\% percentile CI] over 10,000 subject-level bootstrap resamples (seed 2000). Values are clean-input results. A dash denotes an unavailable result, including baselines with one subject, missing bootstrap output, or missing metric.},
  label = {tab:bootstrap_text_lexical},
]{
  width = \textwidth,
  colspec = {Q[l,wd=2.0cm] *{7}{X[c]}},
  colsep = 0.6pt,
  rowhead = 2,
  rows = {font=\scriptsize},
  row{1,2} = {font=\tiny\bfseries, halign=c, valign=m, abovesep=0.6pt, belowsep=0.6pt},
  column{1} = {valign=m},
  hline{1,Z} = {0.08em},
  hline{3} = {0.05em},
  rowsep = 0pt,
  stretch = 0.88,
}
\SetCell[r=2]{c} Baseline
& \SetCell[c=2]{c} Lexical Overlap
&
& \SetCell[c=5]{c} N-way / Recall
&
&
&
& \\
&
\mbox{BLEU-1 $\uparrow$}
& \mbox{BLEU-2 $\uparrow$}
& \mbox{2-way $\uparrow$}
& \mbox{4-way $\uparrow$}
& \mbox{10-way $\uparrow$}
& \mbox{24-way $\uparrow$}
& \mbox{C.RECALL $\uparrow$} \\
\SetCell[c=8]{l} \textbf{ZuCo 1} & & & & & & & \\*
LaBraM & \bootstrapCell{0.228}{0.220, 0.236} & \bootstrapCell{0.071}{0.062, 0.080} & \bootstrapCell{0.549}{0.528, 0.571} & \bootstrapCell{0.293}{0.274, 0.314} & \bootstrapCell{0.121}{0.107, 0.137} & \bootstrapCell{0.051}{0.042, 0.061} & \bootstrapCell{0.009}{0.007, 0.010} \\*
REVE & \bootstrapCell{0.305}{0.300, 0.310} & \bootstrapCell{0.122}{0.116, 0.128} & \bootstrapCell{0.509}{0.504, 0.515} & \bootstrapCell{0.260}{0.254, 0.267} & \bootstrapCell{0.109}{0.101, 0.116} & \bootstrapCell{0.049}{0.044, 0.055} & \bootstrapCell{0.012}{0.011, 0.013} \\*
LUNA & \bootstrapCell{0.257}{0.250, 0.263} & \bootstrapCell{0.094}{0.087, 0.101} & \bootstrapCell{0.603}{0.586, 0.619} & \bootstrapCell{0.345}{0.329, 0.360} & \bootstrapCell{0.157}{0.148, 0.167} & \bootstrapCell{0.072}{0.066, 0.079} & \bootstrapCell{0.012}{0.009, 0.014} \\*
EEG2Text & \bootstrapCell{0.150}{0.144, 0.155} & \bootstrapCell{0.016}{0.014, 0.019} & \bootstrapCell{0.503}{0.494, 0.512} & \bootstrapCell{0.252}{0.241, 0.261} & \bootstrapCell{0.099}{0.090, 0.107} & \bootstrapCell{0.039}{0.033, 0.046} & \bootstrapCell{0.004}{0.003, 0.005} \\*
GLIM & \bootstrapCell{0.154}{0.146, 0.162} & \bootstrapCell{0.035}{0.032, 0.039} & \bootstrapCell{0.555}{0.536, 0.574} & \bootstrapCell{0.306}{0.288, 0.325} & \bootstrapCell{0.132}{0.117, 0.147} & \bootstrapCell{0.055}{0.043, 0.067} & \bootstrapCell{0.007}{0.005, 0.010} \\*
R-EEG2Text & \bootstrapCell{0.127}{0.123, 0.132} & \bootstrapCell{0.024}{0.021, 0.026} & \bootstrapCell{0.667}{0.654, 0.680} & \bootstrapCell{0.409}{0.397, 0.421} & \bootstrapCell{0.192}{0.181, 0.203} & \bootstrapCell{0.089}{0.080, 0.098} & \bootstrapCell{0.022}{0.018, 0.027} \\*
EEG2Text-Enc. & \bootstrapCell{0.066}{0.058, 0.073} & \bootstrapCell{0.017}{0.014, 0.020} & \bootstrapCell{0.509}{0.504, 0.514} & \bootstrapCell{0.263}{0.258, 0.268} & \bootstrapCell{0.115}{0.108, 0.121} & \bootstrapCell{0.056}{0.050, 0.062} & \bootstrapCell{0.003}{0.002, 0.004} \\*
GLIM-Enc. & \bootstrapCell{0.298}{0.290, 0.306} & \bootstrapCell{0.141}{0.133, 0.149} & \bootstrapCell{0.711}{0.695, 0.726} & \bootstrapCell{0.459}{0.442, 0.477} & \bootstrapCell{0.218}{0.202, 0.234} & \bootstrapCell{0.098}{0.096, 0.109} & \bootstrapCell{0.017}{0.016, 0.019} \\
\hline
\SetCell[c=8]{l} \textbf{ZuCo 2} & & & & & & & \\*
LaBraM & \bootstrapCell{0.265}{0.259, 0.271} & \bootstrapCell{0.092}{0.087, 0.097} & \bootstrapCell{0.505}{0.497, 0.511} & \bootstrapCell{0.253}{0.244, 0.263} & \bootstrapCell{0.105}{0.095, 0.115} & \bootstrapCell{0.047}{0.039, 0.055} & \bootstrapCell{0.004}{0.003, 0.005} \\*
REVE & \bootstrapCell{0.323}{0.318, 0.328} & \bootstrapCell{0.130}{0.125, 0.135} & \bootstrapCell{0.495}{0.490, 0.501} & \bootstrapCell{0.247}{0.242, 0.253} & \bootstrapCell{0.100}{0.096, 0.104} & \bootstrapCell{0.041}{0.039, 0.044} & \bootstrapCell{0.002}{0.001, 0.003} \\*
LUNA & \bootstrapCell{0.294}{0.288, 0.298} & \bootstrapCell{0.118}{0.114, 0.121} & \bootstrapCell{0.516}{0.509, 0.523} & \bootstrapCell{0.265}{0.256, 0.275} & \bootstrapCell{0.110}{0.101, 0.120} & \bootstrapCell{0.047}{0.042, 0.054} & \bootstrapCell{0.006}{0.005, 0.007} \\*
EEG2Text & \bootstrapCell{0.229}{0.213, 0.245} & \bootstrapCell{0.064}{0.057, 0.072} & \bootstrapCell{0.503}{0.492, 0.515} & \bootstrapCell{0.251}{0.239, 0.264} & \bootstrapCell{0.098}{0.088, 0.108} & \bootstrapCell{0.040}{0.033, 0.047} & \bootstrapCell{0.008}{0.007, 0.010} \\*
GLIM & \bootstrapCell{0.310}{0.303, 0.318} & \bootstrapCell{0.134}{0.126, 0.142} & \bootstrapCell{0.579}{0.564, 0.593} & \bootstrapCell{0.334}{0.317, 0.354} & \bootstrapCell{0.160}{0.146, 0.175} & \bootstrapCell{0.074}{0.065, 0.084} & \bootstrapCell{0.025}{0.021, 0.028} \\*
R-EEG2Text & \bootstrapCell{0.130}{0.126, 0.133} & \bootstrapCell{0.029}{0.026, 0.031} & \bootstrapCell{0.590}{0.575, 0.607} & \bootstrapCell{0.358}{0.340, 0.376} & \bootstrapCell{0.188}{0.169, 0.207} & \bootstrapCell{0.101}{0.082, 0.119} & \bootstrapCell{0.033}{0.028, 0.038} \\*
EEG2Text-Enc. & \bootstrapCell{0.078}{0.074, 0.082} & \bootstrapCell{0.009}{0.007, 0.011} & \bootstrapCell{0.498}{0.480, 0.515} & \bootstrapCell{0.252}{0.235, 0.270} & \bootstrapCell{0.104}{0.092, 0.116} & \bootstrapCell{0.047}{0.039, 0.056} & \bootstrapCell{0.003}{0.001, 0.004} \\*
GLIM-Enc. & \bootstrapCell{0.246}{0.238, 0.254} & \bootstrapCell{0.094}{0.088, 0.100} & \bootstrapCell{0.569}{0.555, 0.583} & \bootstrapCell{0.337}{0.318, 0.356} & \bootstrapCell{0.166}{0.149, 0.182} & \bootstrapCell{0.080}{0.070, 0.091} & \bootstrapCell{0.013}{0.011, 0.014} \\
\hline
\SetCell[c=8]{l} \textbf{Chisco} & & & & & & & \\*
LaBraM & \bootstrapCell{0.197}{0.196, 0.197} & \bootstrapCell{0.013}{0.013, 0.014} & \bootstrapCell{0.500}{0.500, 0.500} & \bootstrapCell{0.250}{0.250, 0.250} & \bootstrapCell{0.100}{0.100, 0.101} & \bootstrapCell{0.042}{0.042, 0.042} & \bootstrapCell{0.020}{0.020, 0.021} \\*
REVE & \bootstrapCell{0.087}{0.085, 0.089} & \bootstrapCell{0.022}{0.020, 0.024} & \bootstrapCell{0.502}{0.499, 0.504} & \bootstrapCell{0.253}{0.248, 0.258} & \bootstrapCell{0.101}{0.094, 0.108} & \bootstrapCell{0.042}{0.037, 0.047} & \bootstrapCell{0.013}{0.012, 0.013} \\*
LUNA & \bootstrapCell{0.065}{0.061, 0.068} & \bootstrapCell{0.004}{0.004, 0.005} & \bootstrapCell{0.500}{0.498, 0.502} & \bootstrapCell{0.249}{0.248, 0.250} & \bootstrapCell{0.099}{0.098, 0.101} & \bootstrapCell{0.041}{0.041, 0.042} & \bootstrapCell{0.011}{0.010, 0.011} \\*
EEG2Text & - & - & - & - & - & - & - \\*
GLIM & - & - & - & - & - & - & - \\*
R-EEG2Text & - & - & - & - & - & - & - \\*
EEG2Text-Enc. & - & - & - & - & - & - & - \\*
GLIM-Enc. & \bootstrapCell{0.067}{0.065, 0.068} & \bootstrapCell{0.014}{0.014, 0.015} & \bootstrapCell{0.500}{0.499, 0.501} & \bootstrapCell{0.250}{0.250, 0.251} & \bootstrapCell{0.099}{0.099, 0.100} & \bootstrapCell{0.040}{0.039, 0.041} & \bootstrapCell{0.022}{0.021, 0.022} \\
\hline
\SetCell[c=8]{l} \textbf{TMNRED} & & & & & & & \\*
LaBraM & \bootstrapCell{0.202}{0.200, 0.203} & \bootstrapCell{0.028}{0.027, 0.029} & \bootstrapCell{0.501}{0.499, 0.502} & \bootstrapCell{0.251}{0.249, 0.254} & \bootstrapCell{0.101}{0.099, 0.104} & \bootstrapCell{0.043}{0.040, 0.045} & \bootstrapCell{0.077}{0.076, 0.078} \\*
REVE & \bootstrapCell{0.139}{0.134, 0.143} & \bootstrapCell{0.035}{0.032, 0.038} & \bootstrapCell{0.509}{0.501, 0.517} & \bootstrapCell{0.260}{0.248, 0.270} & \bootstrapCell{0.105}{0.095, 0.115} & \bootstrapCell{0.045}{0.037, 0.054} & \bootstrapCell{0.094}{0.090, 0.098} \\*
LUNA & \bootstrapCell{0.126}{0.125, 0.126} & \bootstrapCell{0.030}{0.030, 0.031} & \bootstrapCell{0.500}{0.500, 0.500} & \bootstrapCell{0.250}{0.250, 0.250} & \bootstrapCell{0.100}{0.100, 0.100} & \bootstrapCell{0.042}{0.042, 0.042} & \bootstrapCell{0.064}{0.063, 0.065} \\*
EEG2Text & - & - & - & - & - & - & - \\*
GLIM & - & - & - & - & - & - & - \\*
R-EEG2Text & - & - & - & - & - & - & - \\*
EEG2Text-Enc. & - & - & - & - & - & - & - \\*
GLIM-Enc. & \bootstrapCell{0.073}{0.072, 0.074} & \bootstrapCell{0.016}{0.016, 0.016} & \bootstrapCell{0.501}{0.500, 0.502} & \bootstrapCell{0.250}{0.249, 0.253} & \bootstrapCell{0.100}{0.098, 0.102} & \bootstrapCell{0.042}{0.040, 0.044} & \bootstrapCell{0.040}{0.039, 0.041} \\
\end{longtblr}

\subsection{Shuffled-EEG Control}
\label{subsec:shuffled_eeg_control}
To test whether the models use the correct EEG--stimulus pairing, we
permute test EEG trials within each subject while preserving the EEG
distribution and target set; all trained models remain fixed. Compared
with the clean-input results in Tables~\ref{tab:raw_retrieval}--\ref{tab:raw_text_recon},
retrieval Top@1 falls sharply on datasets with strong clean-input decoding.
On Things EEG, ENIGMA-Enc. drops from $62.000\%$ to $0.470\%$. On ZuCo~2,
GLIM-Enc. drops from $8.180\%$ to $0.850\%$. In image
reconstruction, the AlexNet-2, AlexNet-5, Inception, and CLIP 2-way
scores of the \emph{unified} encoders cluster near the $0.5$ chance level
after shuffling. Across the four image datasets, these scores range from
$0.481$ to $0.511$. On Things EEG, LaBraM's AlexNet-5 score drops from
$0.795$ to $0.500$, and its CLIP score drops from $0.725$ to $0.499$. Text $N$-way
identification also approaches chance while lexical overlap can
persist: on ZuCo~1, GLIM-Enc. drops from $0.711$ to $0.508$ in 2-way
identification, but BLEU-1 changes from $0.298$ to $0.220$. Video
identification changes much less in most cases. Of the 84
model--dataset--metric scores, 77 differ from their clean-input values by
at most $0.020$. For the complete EEGVid system on Smit2025, Video
2-way changes from $0.962$ to $0.961$, and Video 40-way changes from $0.569$
to $0.568$. These comparisons show that correct trial-level pairing
matters for the strong retrieval and image/text identification scores
in these examples, while lexical overlap and some video scores persist
after shuffling.

\begin{longtblr}[
caption = {\textbf{Shuffled-EEG control for retrieval.}
We randomly permute the test EEG trials within each subject,
re-pairing EEG trials with targets and thereby disrupting
the correct EEG--target correspondence while preserving
the target set, the number of trials, and each subject's
EEG statistics. Every trial is used exactly once, the
permutation is drawn independently for each subject, and
all models are kept frozen.},
label = {tab:raw_retrieval_shuffled},
]{
  width = \textwidth,
  colspec = {Q[l,wd=2.5cm] Q[l,wd=3.6cm] *{2}{X[c]}},
  colsep = 2pt,
  rowhead = 1,
  rows = {font=\scriptsize},
  row{1} = {font=\scriptsize\bfseries, halign=c, valign=m, abovesep=0.8pt, belowsep=0.8pt},
  column{1,2} = {valign=m},
  hline{1,Z} = {0.08em},
  hline{2} = {0.05em},
  rowsep = 0pt,
  stretch = 0.90,
}
Dataset & Baseline & \mbox{Top@1 $\uparrow$} & \mbox{Top@5 $\uparrow$} \\

\SetCell[r=15]{l} Things EEG & LaBraM (FM) & 0.450 & 2.420 \\*
 & REVE (FM) & 0.320 & 2.320 \\*
 & LUNA (FM) & 0.700 & 2.570 \\*
 & ShallowFBCSPNet & 0.520 & 2.180 \\*
 & Deep4Net & 0.570 & 2.400 \\*
 & EEGNet & 0.480 & 2.600 \\*
 & BDTCN & 0.500 & 2.170 \\*
 & ATCNet & 0.570 & 2.500 \\*
 & EEGConformer & 0.480 & 2.380 \\*
 & SimpleConvTimeAgg & 0.480 & 2.330 \\*
 & CTNet & 0.480 & 2.250 \\*
 & ATM-Enc. & 0.470 & 2.420 \\*
 & ENIGMA-Enc. & 0.470 & 2.450 \\*
 & GLIM-Enc. & 0.350 & 2.280 \\*
 & EEGVid-Enc. & 0.520 & 2.420 \\

\hline

\SetCell[r=15]{l} NOD-EEG & LaBraM (FM) & 0.000 & 0.030 \\*
 & REVE (FM) & 0.010 & 0.070 \\*
 & LUNA (FM) & 0.020 & 0.050 \\*
 & ShallowFBCSPNet & 0.020 & 0.070 \\*
 & Deep4Net & 0.000 & 0.030 \\*
 & EEGNet & 0.000 & 0.020 \\*
 & BDTCN & 0.020 & 0.050 \\*
 & ATCNet & 0.010 & 0.030 \\*
 & EEGConformer & 0.010 & 0.060 \\*
 & SimpleConvTimeAgg & 0.000 & 0.040 \\*
 & CTNet & 0.010 & 0.030 \\*
 & ATM-Enc. & 0.010 & 0.040 \\*
 & ENIGMA-Enc. & 0.010 & 0.040 \\*
 & GLIM-Enc. & 0.000 & 0.050 \\*
 & EEGVid-Enc. & 0.010 & 0.060 \\

\hline

\SetCell[r=15]{l} Grootswagers2019 & LaBraM (FM) & 2.345 & 12.060 \\*
 & REVE (FM) & 2.605 & 12.765 \\*
 & LUNA (FM) & 2.450 & 11.925 \\*
 & ShallowFBCSPNet & 2.660 & 12.080 \\*
 & Deep4Net & 2.035 & 12.760 \\*
 & EEGNet & 2.290 & 12.265 \\*
 & BDTCN & 2.450 & 12.735 \\*
 & ATCNet & 2.315 & 12.265 \\*
 & EEGConformer & 2.655 & 11.430 \\*
 & SimpleConvTimeAgg & 2.320 & 12.500 \\*
 & CTNet & 2.735 & 12.605 \\*
 & ATM-Enc. & 1.925 & 11.590 \\*
 & ENIGMA-Enc. & 2.005 & 11.850 \\*
 & GLIM-Enc. & 2.270 & 12.760 \\*
 & EEGVid-Enc. & 2.450 & 11.980 \\

\hline

\SetCell[r=15]{l} Grootswagers2025 & LaBraM (FM) & 2.390 & 12.650 \\*
 & REVE (FM) & 2.320 & 12.780 \\*
 & LUNA (FM) & 2.670 & 12.850 \\*
 & ShallowFBCSPNet & 2.440 & 12.160 \\*
 & Deep4Net & 2.550 & 12.900 \\*
 & EEGNet & 2.660 & 12.850 \\*
 & BDTCN & 2.630 & 12.550 \\*
 & ATCNet & 2.520 & 12.500 \\*
 & EEGConformer & 2.270 & 12.870 \\*
 & SimpleConvTimeAgg & 2.670 & 12.870 \\*
 & CTNet & 2.560 & 12.240 \\*
 & ATM-Enc. & 2.320 & 11.860 \\*
 & ENIGMA-Enc. & 2.570 & 13.050 \\*
 & GLIM-Enc. & 2.260 & 11.950 \\*
 & EEGVid-Enc. & 2.360 & 12.860 \\

\hline

\SetCell[r=15]{l} SEED-DV & LaBraM (FM) & 0.330 & 1.600 \\*
 & REVE (FM) & 0.430 & 1.900 \\*
 & LUNA (FM) & 0.400 & 1.890 \\*
 & ShallowFBCSPNet & 0.360 & 1.950 \\*
 & Deep4Net & 0.390 & 1.900 \\*
 & EEGNet & 0.380 & 1.850 \\*
 & BDTCN & 0.300 & 1.810 \\*
 & ATCNet & 0.360 & 1.830 \\*
 & EEGConformer & 0.320 & 1.790 \\*
 & SimpleConvTimeAgg & 0.340 & 1.780 \\*
 & CTNet & 0.270 & 1.800 \\*
 & ATM-Enc. & 0.300 & 1.820 \\*
 & ENIGMA-Enc. & 0.330 & 1.840 \\*
 & GLIM-Enc. & 0.330 & 1.770 \\*
 & EEGVid-Enc. & 0.290 & 1.820 \\

\hline

\SetCell[r=15]{l} Smit2025 & LaBraM (FM) & 1.370 & 6.830 \\*
 & REVE (FM) & 1.300 & 7.010 \\*
 & LUNA (FM) & 1.270 & 6.780 \\*
 & ShallowFBCSPNet & 1.290 & 6.900 \\*
 & Deep4Net & 1.450 & 6.770 \\*
 & EEGNet & 1.350 & 7.080 \\*
 & BDTCN & 1.410 & 7.330 \\*
 & ATCNet & 1.360 & 6.740 \\*
 & EEGConformer & 1.410 & 7.120 \\*
 & SimpleConvTimeAgg & 1.610 & 7.340 \\*
 & CTNet & 1.300 & 6.950 \\*
 & ATM-Enc. & 1.390 & 6.640 \\*
 & ENIGMA-Enc. & 1.300 & 6.990 \\*
 & GLIM-Enc. & 1.420 & 7.090 \\*
 & EEGVid-Enc. & 1.530 & 6.860 \\

\hline

\SetCell[r=15]{l} EMD & LaBraM (FM) & 0.440 & 4.190 \\*
 & REVE (FM) & 0.540 & 4.030 \\*
 & LUNA (FM) & 0.820 & 4.580 \\*
 & ShallowFBCSPNet & 0.710 & 4.410 \\*
 & Deep4Net & 1.360 & 6.050 \\*
 & EEGNet & 1.200 & 5.940 \\*
 & BDTCN & 0.650 & 4.410 \\*
 & ATCNet & 0.930 & 5.070 \\*
 & EEGConformer & 1.140 & 5.770 \\*
 & SimpleConvTimeAgg & 1.090 & 4.470 \\*
 & CTNet & 0.930 & 4.630 \\*
 & ATM-Enc. & 0.540 & 4.520 \\*
 & ENIGMA-Enc. & 1.090 & 5.560 \\*
 & GLIM-Enc. & 1.090 & 5.010 \\*
 & EEGVid-Enc. & 1.090 & 4.250 \\

\hline

\SetCell[r=15]{l} ZuCo 1 & LaBraM (FM) & 0.480 & 2.210 \\*
 & REVE (FM) & 0.370 & 2.410 \\*
 & LUNA (FM) & 0.440 & 2.510 \\*
 & ShallowFBCSPNet & 0.400 & 2.160 \\*
 & Deep4Net & 0.620 & 2.800 \\*
 & EEGNet & 0.410 & 2.370 \\*
 & BDTCN & 0.390 & 2.320 \\*
 & ATCNet & 0.530 & 2.680 \\*
 & EEGConformer & 0.660 & 2.330 \\*
 & SimpleConvTimeAgg & 0.590 & 2.460 \\*
 & CTNet & 0.520 & 2.420 \\*
 & ATM-Enc. & 0.500 & 2.340 \\*
 & ENIGMA-Enc. & 0.490 & 2.250 \\*
 & GLIM-Enc. & 0.360 & 2.250 \\*
 & EEGVid-Enc. & 0.430 & 2.380 \\

\hline

\SetCell[r=15]{l} ZuCo 2 & LaBraM (FM) & 0.990 & 4.500 \\*
 & REVE (FM) & 0.850 & 3.950 \\*
 & LUNA (FM) & 0.810 & 4.180 \\*
 & ShallowFBCSPNet & 0.850 & 4.490 \\*
 & Deep4Net & 0.780 & 4.220 \\*
 & EEGNet & 0.410 & 3.560 \\*
 & BDTCN & 0.710 & 3.860 \\*
 & ATCNet & 0.660 & 3.590 \\*
 & EEGConformer & 0.550 & 2.880 \\*
 & SimpleConvTimeAgg & 1.100 & 4.250 \\*
 & CTNet & 0.810 & 3.870 \\*
 & ATM-Enc. & 0.580 & 3.920 \\*
 & ENIGMA-Enc. & 0.890 & 3.860 \\*
 & GLIM-Enc. & 0.850 & 4.190 \\*
 & EEGVid-Enc. & 0.740 & 4.060 \\

\hline

\SetCell[r=15]{l} Chisco & LaBraM (FM) & 0.110 & 0.450 \\*
 & REVE (FM) & 0.070 & 0.450 \\*
 & LUNA (FM) & 0.070 & 0.380 \\*
 & ShallowFBCSPNet & 0.120 & 0.420 \\*
 & Deep4Net & 0.060 & 0.340 \\*
 & EEGNet & 0.060 & 0.370 \\*
 & BDTCN & 0.100 & 0.480 \\*
 & ATCNet & 0.080 & 0.420 \\*
 & EEGConformer & 0.060 & 0.380 \\*
 & SimpleConvTimeAgg & 0.060 & 0.380 \\*
 & CTNet & 0.060 & 0.320 \\*
 & ATM-Enc. & 0.070 & 0.390 \\*
 & ENIGMA-Enc. & 0.060 & 0.360 \\*
 & GLIM-Enc. & 0.070 & 0.380 \\*
 & EEGVid-Enc. & 0.080 & 0.430 \\

\hline

\SetCell[r=15]{l} TMNRED & LaBraM (FM) & 1.890 & 10.190 \\*
 & REVE (FM) & 2.340 & 9.860 \\*
 & LUNA (FM) & 1.910 & 9.680 \\*
 & ShallowFBCSPNet & 1.950 & 9.600 \\*
 & Deep4Net & 1.580 & 9.280 \\*
 & EEGNet & 1.540 & 9.530 \\*
 & BDTCN & 1.760 & 9.610 \\*
 & ATCNet & 2.100 & 9.510 \\*
 & EEGConformer & 1.670 & 9.060 \\*
 & SimpleConvTimeAgg & 1.690 & 9.620 \\*
 & CTNet & 1.820 & 9.320 \\*
 & ATM-Enc. & 1.520 & 9.250 \\*
 & ENIGMA-Enc. & 2.080 & 9.490 \\*
 & GLIM-Enc. & 1.990 & 10.090 \\*
 & EEGVid-Enc. & 1.650 & 9.880 \\
\end{longtblr}

\begin{longtblr}[
caption = {\textbf{Shuffled-EEG control for image reconstruction.}
We randomly permute the test EEG trials within each subject,
re-pairing EEG trials with images and thereby disrupting
the correct EEG--image correspondence while preserving
the target images, the number of trials, and each subject's
EEG statistics. Every trial is used exactly once, the
permutation is drawn independently for each subject, and
all trained encoders, adapters, and generators are kept frozen.},
label = {tab:raw_image_recon_shuffled},
]{
  width = \textwidth,
  colspec = {Q[l,wd=2.2cm] Q[l,wd=2.2cm] *{7}{X[c]}},
  colsep = 2pt,
  rowhead = 2,
  rows = {font=\scriptsize},
  row{1,2} = {font=\tiny\bfseries, halign=c, valign=m, abovesep=0.8pt, belowsep=0.8pt},
  column{1,2} = {valign=m},
  hline{1,Z} = {0.08em},
  hline{3} = {0.05em},
  rowsep = 0pt,
  stretch = 0.90,
}
\SetCell[r=2]{c} Dataset & \SetCell[r=2]{c} Baseline & \SetCell[r=2]{c} \mbox{PixCorr $\uparrow$} & \SetCell[r=2]{c} \mbox{SSIM $\uparrow$} & \SetCell[c=4]{c} \mbox{2-way Identification $\uparrow$} & & & & \SetCell[r=2]{c} \mbox{SwAV $\downarrow$} \\ & & & & AlexNet-2 & AlexNet-5 & Inception & CLIP & \\
\SetCell[r=8]{l} Things EEG & LaBraM & -0.008 & 0.186 & 0.505 & 0.500 & 0.497 & 0.499 & 0.694 \\*
 & REVE & -0.008 & 0.190 & 0.503 & 0.511 & 0.508 & 0.504 & 0.699 \\*
 & LUNA & -0.001 & 0.212 & 0.493 & 0.494 & 0.504 & 0.498 & 0.662 \\*
 & ATM & 0.045 & 0.356 & 0.490 & 0.480 & 0.487 & 0.502 & 0.669 \\*
 & ENIGMA & 0.000 & 0.213 & 0.523 & 0.504 & 0.480 & 0.512 & 0.696 \\*
 & AVDE & 0.025 & 0.127 & 0.514 & 0.510 & 0.484 & 0.505 & 0.716 \\*
 & ATM-Enc. & -0.009 & 0.193 & 0.504 & 0.506 & 0.503 & 0.504 & 0.677 \\*
 & ENIGMA-Enc. & -0.005 & 0.202 & 0.505 & 0.500 & 0.508 & 0.503 & 0.668 \\
\hline

\SetCell[r=8]{l} NOD-EEG & LaBraM & -0.023 & 0.145 & 0.500 & 0.500 & 0.499 & 0.502 & 0.658 \\*
 & REVE & -0.021 & 0.144 & 0.499 & 0.500 & 0.498 & 0.500 & 0.660 \\*
 & LUNA & -0.021 & 0.147 & 0.500 & 0.500 & 0.499 & 0.500 & 0.653 \\*
 & ATM & 0.016 & 0.334 & 0.504 & 0.498 & 0.491 & 0.495 & 0.668 \\*
 & ENIGMA & -0.001 & 0.148 & 0.483 & 0.495 & 0.521 & 0.477 & 0.707 \\*
 & AVDE & 0.005 & 0.153 & 0.518 & 0.504 & 0.519 & 0.523 & 0.683 \\*
 & ATM-Enc. & -0.023 & 0.137 & 0.503 & 0.499 & 0.493 & 0.499 & 0.670 \\*
 & ENIGMA-Enc. & -0.018 & 0.143 & 0.503 & 0.508 & 0.497 & 0.501 & 0.673 \\
\hline

\SetCell[r=8]{l} Grootswagers2019 & LaBraM & 0.107 & 0.087 & 0.482 & 0.483 & 0.483 & 0.505 & 0.597 \\*
 & REVE & 0.147 & 0.094 & 0.491 & 0.488 & 0.492 & 0.496 & 0.587 \\*
 & LUNA & 0.254 & 0.100 & 0.491 & 0.500 & 0.499 & 0.497 & 0.477 \\*
 & ATM & 0.439 & 0.148 & 0.537 & 0.508 & 0.632 & 0.532 & 0.654 \\*
 & ENIGMA & 0.083 & 0.087 & 0.595 & 0.532 & 0.513 & 0.589 & 0.660 \\*
 & AVDE & 0.164 & 0.302 & 0.513 & 0.471 & 0.576 & 0.537 & 0.514 \\*
 & ATM-Enc. & 0.254 & 0.109 & 0.481 & 0.484 & 0.489 & 0.503 & 0.458 \\*
 & ENIGMA-Enc. & 0.265 & 0.109 & 0.498 & 0.495 & 0.501 & 0.502 & 0.463 \\
\hline

\SetCell[r=8]{l} Grootswagers2025 & LaBraM & 0.236 & 0.104 & 0.502 & 0.502 & 0.499 & 0.498 & 0.453 \\*
 & REVE & 0.240 & 0.103 & 0.498 & 0.499 & 0.499 & 0.501 & 0.455 \\*
 & LUNA & 0.245 & 0.102 & 0.500 & 0.500 & 0.500 & 0.500 & 0.457 \\*
 & ATM & 0.416 & 0.120 & 0.495 & 0.495 & 0.506 & 0.497 & 0.655 \\*
 & ENIGMA & 0.050 & 0.061 & 0.487 & 0.510 & 0.508 & 0.513 & 0.742 \\*
 & AVDE & 0.153 & 0.337 & 0.484 & 0.487 & 0.467 & 0.510 & 0.505 \\*
 & ATM-Enc. & 0.237 & 0.102 & 0.500 & 0.501 & 0.497 & 0.499 & 0.456 \\*
 & ENIGMA-Enc. & 0.136 & 0.094 & 0.500 & 0.497 & 0.497 & 0.499 & 0.549 \\
\end{longtblr}

\begin{longtblr}[
caption = {\textbf{Shuffled-EEG control for video reconstruction.}
We randomly permute the test EEG trials within each subject,
re-pairing EEG trials with videos and thereby disrupting
the correct EEG--video correspondence while preserving
the target videos, the number of trials, and each subject's
EEG statistics. Every trial is used exactly once, the
permutation is drawn independently for each subject, and
all trained models are kept frozen.},
label = {tab:raw_video_recon_shuffled},
]{
  width = \textwidth,
  colspec = {Q[l,wd=1.9cm] Q[l,wd=2.5cm] *{7}{X[c]}},
  colsep = 2pt,
  rowhead = 1,
  rows = {font=\scriptsize},
  row{1} = {font=\tiny\bfseries, halign=c, valign=m, abovesep=0.8pt, belowsep=0.8pt},
  column{1,2} = {valign=m},
  hline{1,Z} = {0.08em},
  hline{2} = {0.05em},
  rowsep = 0pt,
  stretch = 0.90,
}
Dataset & Baseline
& \shortstack{Video\\2-way $\uparrow$}
& \shortstack{Video\\40-way $\uparrow$}
& \shortstack{Frame\\2-way $\uparrow$}
& \shortstack{Frame\\40-way $\uparrow$}
& \mbox{SSIM $\uparrow$}
& \mbox{PSNR $\uparrow$}
& \mbox{Hue-pcc $\uparrow$} \\
\SetCell[r=7]{l} SEED-DV & LaBraM & 0.759 & 0.085 & 0.701 & 0.083 & 0.259 & 8.204 & 0.737 \\*
 & REVE & 0.765 & 0.091 & 0.705 & 0.085 & 0.260 & 8.210 & 0.743 \\*
 & LUNA & 0.766 & 0.093 & 0.714 & 0.096 & 0.258 & 8.218 & 0.734 \\*
 & EEG2Video & 0.770 & 0.120 & 0.683 & 0.069 & 0.231 & 7.955 & 0.532 \\*
 & EEGVid & 0.792 & 0.142 & 0.707 & 0.092 & 0.243 & 8.628 & 0.727 \\*
 & EEG2Video-Enc. & 0.765 & 0.096 & 0.722 & 0.100 & 0.259 & 8.279 & 0.740 \\*
 & EEGVid-Enc. & 0.774 & 0.102 & 0.705 & 0.092 & 0.253 & 8.215 & 0.729 \\
\hline

\SetCell[r=7]{l} Smit2025 & LaBraM & 0.813 & 0.232 & 0.906 & 0.269 & 0.229 & 4.896 & 0.528 \\*
 & REVE & 0.822 & 0.200 & 0.903 & 0.276 & 0.222 & 4.896 & 0.539 \\*
 & LUNA & 0.817 & 0.206 & 0.904 & 0.282 & 0.224 & 4.879 & 0.528 \\*
 & EEG2Video & 0.895 & 0.335 & 0.898 & 0.312 & 0.146 & 12.591 & 0.564 \\*
 & EEGVid & 0.961 & 0.568 & 0.977 & 0.643 & 0.699 & 14.409 & 0.627 \\*
 & EEG2Video-Enc. & 0.795 & 0.175 & 0.900 & 0.260 & 0.220 & 4.910 & 0.538 \\*
 & EEGVid-Enc. & 0.795 & 0.168 & 0.896 & 0.256 & 0.220 & 4.904 & 0.531 \\
\hline

\SetCell[r=7]{l} EMD & LaBraM & 0.762 & 0.094 & 0.782 & 0.130 & 0.174 & 5.361 & 0.583 \\*
 & REVE & 0.747 & 0.077 & 0.782 & 0.129 & 0.177 & 5.402 & 0.603 \\*
 & LUNA & 0.764 & 0.085 & 0.780 & 0.135 & 0.172 & 5.361 & 0.584 \\*
 & EEG2Video & 0.723 & 0.076 & 0.799 & 0.121 & 0.227 & 4.030 & 0.646 \\*
 & EEGVid & 0.797 & 0.137 & 0.786 & 0.133 & 0.167 & 6.428 & 0.626 \\*
 & EEG2Video-Enc. & 0.744 & 0.082 & 0.773 & 0.118 & 0.166 & 5.343 & 0.585 \\*
 & EEGVid-Enc. & 0.774 & 0.088 & 0.781 & 0.130 & 0.175 & 5.367 & 0.588 \\
\end{longtblr}

\begin{longtblr}[
caption = {\textbf{Shuffled-EEG control for text reconstruction.}
We randomly permute the test EEG trials within each subject,
re-pairing EEG trials with sentences and thereby disrupting
the correct EEG--sentence correspondence while preserving
the target sentences, the number of trials, and each subject's
EEG statistics. Every trial is used exactly once, the
permutation is drawn independently for each subject, and
all trained models are kept frozen.},
label = {tab:raw_text_recon_shuffled},
]{
  width = \textwidth,
  colspec = {Q[l,wd=1.25cm] Q[l,wd=1.85cm] *{6}{X[c]} X[1.4,c] *{4}{X[c]}},
  colsep = 0pt,
  rowhead = 2,
  rows = {font=\tiny},
  row{1,2} = {font=\tiny\bfseries, halign=c, valign=m, abovesep=0.6pt, belowsep=0.6pt},
  column{1,2} = {valign=m},
  hline{1,Z} = {0.08em},
  hline{3} = {0.05em},
  rowsep = 0pt,
  stretch = 0.84,
}
\SetCell[r=2]{c} Dataset
& \SetCell[r=2]{c} Baseline
& \SetCell[c=2]{c} Lexical Overlap
&
& \SetCell[c=5]{c} N-way / Recall
&
&
&
&
& \SetCell[c=3]{c} Diversity
&
&
& \SetCell[c=1]{c} Dist. \\
&
&
\mbox{BLEU-1 $\uparrow$}
& \mbox{BLEU-2 $\uparrow$}
& \mbox{2-way $\uparrow$}
& \mbox{4-way $\uparrow$}
& \mbox{10-way $\uparrow$}
& \mbox{24-way $\uparrow$}
& \mbox{C.RECALL $\uparrow$}
& \mbox{DIST-1 $\uparrow$}
& \mbox{DIST-2 $\uparrow$}
& \mbox{H.ENT $\uparrow$}
& \mbox{FD $\downarrow$} \\
\SetCell[r=8]{l} ZuCo 1 & LaBraM & 0.219 & 0.061 & 0.503 & 0.252 & 0.096 & 0.036 & 0.007 & 0.118 & 0.356 & 4.248 & 4.879 \\*
 & REVE & 0.299 & 0.121 & 0.504 & 0.258 & 0.110 & 0.047 & 0.012 & 0.012 & 0.027 & 0.406 & 10.989 \\*
 & LUNA & 0.229 & 0.071 & 0.519 & 0.262 & 0.101 & 0.037 & 0.010 & 0.113 & 0.334 & 4.178 & 4.958 \\*
 & EEG2Text & 0.151 & 0.017 & 0.506 & 0.256 & 0.107 & 0.044 & 0.003 & 0.007 & 0.017 & 0.010 & 11.146 \\*
 & GLIM & 0.145 & 0.026 & 0.489 & 0.240 & 0.092 & 0.038 & 0.005 & 0.092 & 0.249 & 6.685 & 5.509 \\*
 & R-EEG2Text & 0.115 & 0.018 & 0.510 & 0.259 & 0.103 & 0.043 & 0.015 & 0.061 & 0.183 & 7.118 & 5.274 \\*
 & EEG2Text-Enc. & 0.055 & 0.014 & 0.497 & 0.252 & 0.099 & 0.042 & 0.001 & 0.010 & 0.029 & 1.932 & 11.894 \\*
 & GLIM-Enc. & 0.220 & 0.069 & 0.508 & 0.257 & 0.106 & 0.045 & 0.007 & 0.096 & 0.273 & 5.269 & 4.883 \\
\hline

\SetCell[r=8]{l} ZuCo 2 & LaBraM & 0.242 & 0.081 & 0.502 & 0.246 & 0.093 & 0.037 & 0.003 & 0.006 & 0.018 & 0.255 & 11.324 \\*
 & REVE & 0.325 & 0.129 & 0.501 & 0.247 & 0.096 & 0.040 & 0.001 & 0.006 & 0.014 & 0.272 & 13.582 \\*
 & LUNA & 0.294 & 0.116 & 0.502 & 0.257 & 0.104 & 0.045 & 0.007 & 0.004 & 0.007 & 0.275 & 12.670 \\*
 & EEG2Text & 0.224 & 0.063 & 0.489 & 0.246 & 0.100 & 0.042 & 0.008 & 0.014 & 0.038 & 0.948 & 11.662 \\*
 & GLIM & 0.273 & 0.096 & 0.513 & 0.262 & 0.105 & 0.045 & 0.010 & 0.023 & 0.069 & 2.241 & 8.135 \\*
 & R-EEG2Text & 0.118 & 0.020 & 0.509 & 0.258 & 0.102 & 0.044 & 0.018 & 0.055 & 0.178 & 7.180 & 5.675 \\*
 & EEG2Text-Enc. & 0.076 & 0.008 & 0.510 & 0.254 & 0.098 & 0.041 & 0.002 & 0.045 & 0.156 & 3.648 & 9.925 \\*
 & GLIM-Enc. & 0.253 & 0.092 & 0.504 & 0.253 & 0.101 & 0.041 & 0.006 & 0.009 & 0.034 & 1.175 & 8.630 \\
\hline

\SetCell[r=8]{l} TMNRED & LaBraM & 0.202 & 0.027 & 0.499 & 0.250 & 0.100 & 0.041 & 0.076 & 0.003 & 0.006 & 0.000 & 8.589 \\*
 & REVE & 0.137 & 0.032 & 0.499 & 0.250 & 0.101 & 0.041 & 0.093 & 0.012 & 0.035 & 1.329 & 6.318 \\*
 & LUNA & 0.126 & 0.030 & 0.500 & 0.250 & 0.100 & 0.042 & 0.064 & 0.000 & 0.001 & 0.000 & 10.202 \\*
 & EEG2Text & - & - & - & - & - & - & - & - & - & - & - \\*
 & GLIM & - & - & - & - & - & - & - & - & - & - & - \\*
 & R-EEG2Text & - & - & - & - & - & - & - & - & - & - & - \\*
 & EEG2Text-Enc. & - & - & - & - & - & - & - & - & - & - & - \\*
 & GLIM-Enc. & 0.074 & 0.016 & 0.500 & 0.251 & 0.101 & 0.042 & 0.040 & 0.004 & 0.009 & 0.000 & 7.684 \\
\hline

\SetCell[r=8]{l} Chisco & LaBraM & 0.197 & 0.013 & 0.501 & 0.250 & 0.100 & 0.042 & 0.020 & 0.001 & 0.001 & 0.172 & 9.761 \\*
 & REVE & 0.090 & 0.023 & 0.505 & 0.254 & 0.099 & 0.041 & 0.013 & 0.006 & 0.014 & 1.879 & 6.672 \\*
 & LUNA & 0.064 & 0.004 & 0.500 & 0.249 & 0.100 & 0.041 & 0.010 & 0.000 & 0.000 & 0.011 & 10.693 \\*
 & EEG2Text & - & - & - & - & - & - & - & - & - & - & - \\*
 & GLIM & - & - & - & - & - & - & - & - & - & - & - \\*
 & R-EEG2Text & - & - & - & - & - & - & - & - & - & - & - \\*
 & EEG2Text-Enc. & - & - & - & - & - & - & - & - & - & - & - \\*
 & GLIM-Enc. & 0.066 & 0.015 & 0.499 & 0.248 & 0.100 & 0.042 & 0.022 & 0.001 & 0.001 & 0.234 & 11.425 \\
\end{longtblr}

\subsection{Video Stage~I Contrastive-Loss Ablation}
\label{subsec:video_cmc_ablation}
This ablation compares the clean-input scores in
Table~\ref{tab:raw_video_recon} obtained with Stage~I trained using only
$\mathcal{L}_{\mathrm{MSE}}$ against otherwise matched \emph{unified} runs
trained with $\mathcal{L}_{\mathrm{MSE}}+\mathcal{L}_{\mathrm{CMC}}$.
Across five encoders and four identification metrics, changes on SEED-DV are
small, with an absolute difference of at most $0.013$; EMD shows similarly
small but mixed changes, with an absolute difference of at most $0.014$.
The clearest effect occurs on Smit2025: EEG2Video-Enc. drops from $0.172$
to $0.097$ in Video 40-way, and EEGVid-Enc. from $0.177$ to $0.115$;
both also decline in Video 2-way and Frame 40-way. For these two encoders,
however, PSNR rises by $0.027$ and $0.037$~dB and Hue-pcc rises slightly,
while SSIM falls, so identification and low-level quality do not move in
lockstep. Thus, the equal-weight $\mathcal{L}_{\mathrm{CMC}}$ term provides no consistent benefit
under this protocol, with the largest identification losses concentrated
in the two task-specific encoders on Smit2025.

\begin{longtblr}[
caption = {\textbf{Video reconstruction with a contrastive Stage I loss.}
Stage I of \emph{unified} image reconstruction uses both
$\mathcal{L}_{\mathrm{MSE}}$ and $\mathcal{L}_{\mathrm{CMC}}$, and
\emph{unified} text reconstruction combines the in-batch
$\mathcal{L}_{\mathrm{CMC}}$ with $\mathcal{L}_{\mathrm{CE}}$; in
contrast, Stage I of \emph{unified} video reconstruction uses only
$\mathcal{L}_{\mathrm{MSE}}$. To test whether video reconstruction
benefits from the same type of contrastive objective, we add
$\mathcal{L}_{\mathrm{CMC}}$ to Stage I and train with the equal-weight
sum $\mathcal{L}_{\mathrm{MSE}}+\mathcal{L}_{\mathrm{CMC}}$; all other
settings follow Table~\ref{tab:raw_video_recon}. Each cell shows
the score obtained with only $\mathcal{L}_{\mathrm{MSE}}$ followed by that
obtained with $\mathcal{L}_{\mathrm{MSE}}+\mathcal{L}_{\mathrm{CMC}}$ on clean EEG
for five encoders across SEED-DV, Smit2025, and EMD; the first score is also reported in
Table~\ref{tab:raw_video_recon}.},
label = {tab:raw_video_cmc},
]{
  width = \textwidth,
  colspec = {Q[l,wd=1.6cm] Q[l,wd=1.9cm] *{7}{X[c]}},
  colsep = 0pt,
  rowhead = 1,
  rows = {font=\tiny},
  row{1} = {font=\tiny\bfseries, halign=c, valign=m, abovesep=0.8pt, belowsep=0.8pt},
  column{1,2} = {valign=m},
  hline{1,Z} = {0.08em},
  hline{2} = {0.05em},
  rowsep = 0pt,
  stretch = 0.88,
}
Dataset & Encoder
& \shortstack{Video\\2-way $\uparrow$}
& \shortstack{Video\\40-way $\uparrow$}
& \shortstack{Frame\\2-way $\uparrow$}
& \shortstack{Frame\\40-way $\uparrow$}
& \mbox{SSIM $\uparrow$}
& \mbox{PSNR $\uparrow$}
& \mbox{Hue-pcc $\uparrow$} \\
\SetCell[r=5]{l} SEED-DV & LaBraM & 0.769/0.762 & 0.089/0.090 & 0.699/0.704 & 0.085/0.083 & 0.261/0.242 & 8.209/8.156 & 0.737/0.725 \\*
 & REVE & 0.769/0.764 & 0.092/0.085 & 0.711/0.710 & 0.093/0.085 & 0.260/0.251 & 8.214/8.168 & 0.742/0.737 \\*
 & LUNA & 0.766/0.762 & 0.088/0.091 & 0.714/0.721 & 0.094/0.098 & 0.258/0.259 & 8.226/8.258 & 0.734/0.737 \\*
 & EEG2Video-Enc. & 0.763/0.763 & 0.097/0.091 & 0.723/0.720 & 0.102/0.095 & 0.261/0.253 & 8.277/8.252 & 0.740/0.738 \\*
 & EEGVid-Enc. & 0.774/0.764 & 0.102/0.089 & 0.712/0.723 & 0.095/0.096 & 0.253/0.258 & 8.208/8.272 & 0.731/0.736 \\
\hline

\SetCell[r=5]{l} Smit2025 & LaBraM & 0.812/0.812 & 0.230/0.234 & 0.906/0.905 & 0.270/0.269 & 0.229/0.229 & 4.896/4.896 & 0.528/0.528 \\*
 & REVE & 0.822/0.808 & 0.206/0.187 & 0.904/0.895 & 0.278/0.261 & 0.221/0.215 & 4.895/4.905 & 0.541/0.545 \\*
 & LUNA & 0.815/0.811 & 0.192/0.196 & 0.902/0.903 & 0.273/0.278 & 0.224/0.224 & 4.880/4.905 & 0.527/0.537 \\*
 & EEG2Video-Enc. & 0.798/0.744 & 0.172/0.097 & 0.898/0.859 & 0.259/0.193 & 0.221/0.182 & 4.911/4.938 & 0.539/0.552 \\*
 & EEGVid-Enc. & 0.806/0.747 & 0.177/0.115 & 0.899/0.882 & 0.264/0.234 & 0.221/0.201 & 4.903/4.940 & 0.530/0.540 \\
\hline

\SetCell[r=5]{l} EMD & LaBraM & 0.749/0.758 & 0.087/0.101 & 0.795/0.789 & 0.130/0.137 & 0.174/0.170 & 5.366/5.348 & 0.585/0.586 \\*
 & REVE & 0.747/0.757 & 0.093/0.083 & 0.782/0.776 & 0.131/0.124 & 0.176/0.167 & 5.412/5.348 & 0.608/0.587 \\*
 & LUNA & 0.752/0.756 & 0.085/0.084 & 0.780/0.785 & 0.126/0.128 & 0.172/0.177 & 5.367/5.374 & 0.588/0.595 \\*
 & EEG2Video-Enc. & 0.765/0.753 & 0.094/0.095 & 0.776/0.783 & 0.116/0.126 & 0.165/0.177 & 5.344/5.368 & 0.587/0.595 \\*
 & EEGVid-Enc. & 0.765/0.764 & 0.096/0.084 & 0.794/0.793 & 0.143/0.134 & 0.176/0.176 & 5.368/5.369 & 0.591/0.591 \\
\end{longtblr}

\end{document}